\documentclass[12pt]{article}
\usepackage[letterpaper,margin=1in]{geometry}
\usepackage{fontspec}
\usepackage{amsmath}
\usepackage{unicode-math}
\usepackage{graphicx}
\usepackage{setspace}
\usepackage{longtable,booktabs,array,calc}
\usepackage{caption}
\usepackage{fvextra}
\fvset{baselinestretch=1}
\usepackage{seqsplit}
\let\sourceTexttt\texttt
\renewcommand{\texttt}[1]{\sourceTexttt{\seqsplit{#1}}}
\usepackage{microtype}
\usepackage{afterpage,placeins}
\usepackage{scicite}
\usepackage{xurl}
\usepackage[hidelinks,bookmarksnumbered]{hyperref}
\hypersetup{pdftitle={Finding scientific opportunities for artificial intelligence}}
\AddToHook{env/longtable/begin}{\singlespacing}
\providecommand{\tightlist}{\setlength{\itemsep}{0pt}\setlength{\parskip}{0pt}}

\newcommand{\panelref}[2]{\hyperref[#1]{\ref*{#1}#2}}
\newcommand{\figureanchor}[1]{\refstepcounter{figure}\label{#1}\nobreak}

\newcommand{\sciencefigure}[3]{%
  \par\afterpage{\scienceplace{#1}{#2}{#3}}%
}

\newcommand{\supplementfigure}[4][\linewidth]{%
  \begin{figure}[!tp]\setstretch{1}\small
  \figureanchor{#3}%
  \noindent\makebox[\linewidth]{\includegraphics[width=#1,keepaspectratio]{#2}}\par
  \smallskip\noindent#4\par
  \end{figure}%
}

\title{\bfseries\boldmath Finding scientific opportunities for artificial intelligence}
\newcommand{\scienceauthorblock}{%
  \begingroup
  \renewcommand{\arraystretch}{0.89}%
  \begin{tabular}{@{}c@{}}
    \normalsize Zhongxiang Sun\textsuperscript{1}*, Jiahao Zhao\textsuperscript{1}, Haolang Lu\textsuperscript{2}, Jiayuan Ding\textsuperscript{3},\\
    \normalsize Qi Li\textsuperscript{4}, Liang Pang\textsuperscript{5}, Kun Wang\textsuperscript{2}*, Jun Xu\textsuperscript{1}*, Ji-Rong Wen\textsuperscript{1}\\[3pt]
    \small \textsuperscript{1}Renmin University of China, Beijing, China\\
    \small \textsuperscript{2}Nanyang Technological University, Singapore\\
    \small \textsuperscript{3}Stanford University, Stanford, CA, USA\\
    \small \textsuperscript{4}Institute of Automation, Chinese Academy of Sciences, Beijing, China\\
    \small \textsuperscript{5}Institute of Computing Technology, Chinese Academy of Sciences, Beijing, China\\[3pt]
    \footnotesize *Correspondence: \href{mailto:sunzhongxiang@ruc.edu.cn}{sunzhongxiang@ruc.edu.cn} (ZS), \href{mailto:wk520529wjh@gmail.com}{wk520529wjh@gmail.com} (KW), \href{mailto:junxu@ruc.edu.cn}{junxu@ruc.edu.cn} (JX)
  \end{tabular}%
  \endgroup
}
\hypersetup{pdfauthor={Zhongxiang Sun, Jiahao Zhao, Haolang Lu, Jiayuan Ding, Qi Li, Liang Pang, Kun Wang, Jun Xu, Ji-Rong Wen}}
\author{\scienceauthorblock}
\date{}
\begin{document}
\maketitle
\begin{abstract}\bfseries\boldmath
Artificial intelligence (AI) has advanced science largely by addressing predefined tasks, yet identifying where AI could further advance scientific knowledge remains challenging. We developed AI Science Navigator to identify research opportunities in the scientific literature. Across 24,349 question records in 24 fields, most research plans prioritized establishing conditions for learning and validation. Among 5,261 records that met our AI readiness criteria and showed limited AI progress, 47.2\% showed substantial progress when all scientific methods were considered. Most literature-supported proposals for AI addressed specific scientific subgoals. Task-specific evidence assembled by AI Science Navigator improved ratings of model-generated research plans. Studies of four questions selected from its candidate list yielded measurable performance gains. Our approach makes scientific target selection a systematic, evidence-informed step in AI-driven discovery.
\end{abstract}
\begingroup\brokenpenalty=10000
\section*{Introduction}\label{introduction}

Artificial intelligence (AI) is expanding the frontiers of scientific research. AlphaFold has advanced protein structure prediction, GraphCast has improved global weather forecasting, GNoME has expanded the search for stable crystal structures, and AlphaTensor and FunSearch have demonstrated AI\textquotesingle s ability to discover efficient algorithms and mathematical constructions \cite{jumper2021,lam2023,merchant2023,fawzi2022,romera2024}. However, most of these successes have been achieved on scientific tasks explicitly defined by domain researchers. As AI capabilities advance, choosing which scientific questions to pursue with AI becomes increasingly important. Identifying such opportunities requires complementary expertise. Domain scientists understand which questions remain unresolved and why they matter, while AI researchers can assess what current methods require and what they might achieve. The challenge is to bring these perspectives together to turn a broad scientific need into a specific question that AI could help answer (Fig.~\panelref{fig:navigator}{A}). Previous research has found that AI adoption is associated with a concentration of scientific research on data-rich topics \cite{hao2026}, and that the choice of scientific questions and experiments itself can shape the direction of scientific discovery \cite{rzhetsky2015,sourati2023}. The selection of scientific targets therefore affects not only whether AI can solve specific tasks but also the directions in which AI can advance scientific knowledge.

Selecting a scientific target for AI requires determining whether a question is amenable to AI research, what remains unresolved, and what specific contribution AI could make. Drawing on the successes of AlphaGo and AlphaFold, Hassabis identified three conditions particularly favorable to AI: a large combinatorial search space, a well-defined objective, and sufficient data or an accurate and efficient simulator \cite{hassabis2024nobel}. A large search space creates opportunities for AI to prioritize promising candidates when exhaustive search is impractical \cite{agrawal2024}. A well-defined objective establishes what constitutes a better solution, while data or simulations enable models to learn where to search \cite{klimesch2026,hassabis2024nobel}. Scientific applications further require reliable feedback, through observations, simulations, or automated tests, to support learning and validate model outputs \cite{romera2024,wang2023}. However, satisfying these computational conditions does not necessarily imply that a scientific opportunity exists. Questions that have received little attention from AI researchers may already have been substantially addressed through theory, experiment, or conventional computation, whereas important open questions may lack the conditions needed for direct investigation with AI. Identifying scientific opportunities thus requires examining progress across scientific approaches and specifying what AI could contribute to the remaining research targets. Although systems such as AI Scientist are increasingly capable of generating research ideas, planning studies, and conducting experiments \cite{lu2024,boiko2023,gottweis2025,miao2026,si2024,ghareeb2026}, they typically operate within predefined research directions. These systems therefore stand to benefit from a systematic way to identify scientifically meaningful and testable research targets.

We developed AI Science Navigator to identify specific research targets that AI could help advance within broader scientific questions raised in the literature (Fig.~\ref{fig:navigator}). The system assesses three core conditions for AI research—the size of the search space, the clarity of the objective, and the availability of feedback—along with the potential advantage of using AI and the quality of the supporting evidence. It combines this readiness assessment with evidence of prior AI progress to recommend a starting point and an initial milestone. To determine what the proposed work could add, we draw on a separate review of experimental, theoretical, and computational studies to identify which parts of the original question remain unresolved. We then assess whether and how a proposed model output could help address these remaining scientific targets (Fig.~\panelref{fig:navigator}{C}). Researchers can trace both the recommended starting point and the proposed scientific contribution to their supporting evidence.

We examined key components of this framework through large-scale analysis, blinded assessments, research planning experiments, and empirical studies. Across 24,349 question records, nearly 70\% of research plans prioritized establishing missing research conditions, highlighting the importance of dataset construction, objective formalization, and benchmark design as research objectives in their own right. A blinded assessment in Earth science and neuroscience provided initial support for using the system to screen questions for AI research readiness (Fig.~\ref{fig:readiness}). Among 5,261 records that met our readiness criteria, showed limited prior AI progress, and had both progress ratings available, 47.2\% concerned questions that had already seen major progress or been broadly resolved when all scientific methods were considered. Most literature-supported proposals addressed specific subgoals, highlighting the need to define precisely what AI could contribute to the remaining scientific question. A separate blinded assessment provided preliminary support for using the framework to prioritize targets for pilot studies (Fig.~\ref{fig:targets}). To examine how such targets could guide research planning, we compared plans generated with and without task-specific evidence from AI Science Navigator. Plans informed by this evidence were rated as more feasible and actionable, and models’ decisions about how to begin aligned more closely with independent human judgments (Fig.~\ref{fig:planning}). To test selected research directions in practice, we conducted studies of four questions drawn from the system’s candidate list, obtaining measurable gains in prediction and data representation (Fig.~\ref{fig:execution}). The \href{https://aisciencenavigator.top/}{AI Science Navigator question library} makes individual questions, assessments, and research plans publicly searchable and allows researchers to trace the evidence behind each judgment. Together, these analyses and experiments show how researchers can identify where AI could advance scientific knowledge, define what it could contribute, and test those contributions in practice.

\section*{\resizebox{\linewidth}{!}{AI Science Navigator identifies research targets and starting points}}\label{system-overview-from-scientific-questions-to-research-starting-points-fig.-1}

\begingroup\setstretch{1.27}
AI Science Navigator assigns one agent to each of five functions: identifying scientific questions in the literature, collecting evidence, assessing readiness for AI research, reviewing prior AI progress, and planning a research route (Fig.~\ref{fig:navigator}). Recording AI research readiness and prior AI progress separately lets researchers trace the recommended first step back to the evidence behind each judgment. We retrieved 224,171 records from OpenAlex \cite{priem2022} for highly cited studies, recent studies, and reviews, corresponding to 170,425 distinct publications. Within each subfield, the Question Discovery Agent extracts the main scientific question addressed by each study from its title and abstract. A publication can therefore contribute question records to more than one subfield. After consolidating similar questions within topics, we obtained 221,824 question records across 26 scientific fields and 238 field--subfield combinations (Fig.~\panelref{fig:navigator}{B}). The initial assessment considered novelty, importance, tractability, gaps in the evidence, and support across papers. The initial screen required scores on all five dimensions and applied thresholds to tractability, the evidence gap, and the total score. We also used prespecified wording rules to exclude questions that merely summarized existing practices or the consensus in the literature. We then removed cross-source duplicates by exact matching of normalized question text. The final analysis included 24,349 question records across 24 fields, each with documented evidence, assessments, and a research plan (sections~\ref{s1.1-literature-sources-screening-procedure-and-analysis-set} and~\ref{s1.2-question-extraction-and-preliminary-screening-for-ai-applicability}).

\sciencefigure{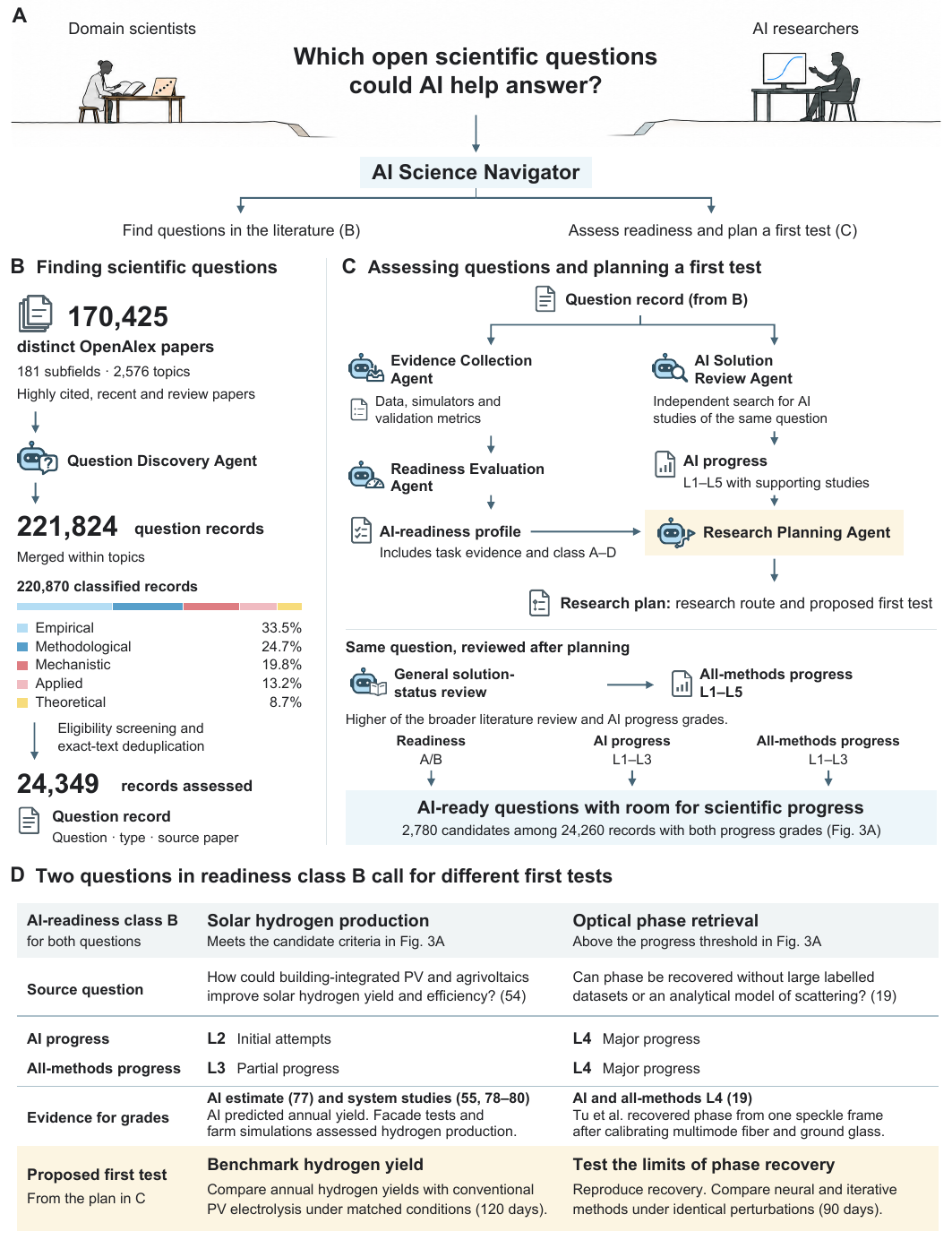}{fig:navigator}{%
\textbf{Fig.~\thefigure. AI Science Navigator connects scientific questions, research conditions, and remaining scientific targets.}
\par\smallskip\noindent \textbf{(A) Connecting open questions to AI research.} The system helps domain scientists and AI researchers identify which part of an open question AI could address.
\par\smallskip\noindent \textbf{(B) From publications to question records.} Questions from 170,425 distinct OpenAlex publications yielded 221,824 records after consolidation within topics. The stacked bar shows five question types among 220,870 records with valid type labels. After screening, deduplication, and assessment, 24,349 records entered the analysis.
\par\smallskip\noindent \textbf{(C) Research planning and candidate screening.} Readiness and prior AI progress inform the research plan. A separate review then examines progress across scientific methods. Of 24,260 records with both progress ratings, 2,780 met the candidate criteria (readiness class A or B and L1--L3 for both AI and overall scientific progress).
\par\smallskip\noindent \textbf{(D) Different first tests for questions in readiness class B.} The solar hydrogen question qualifies (AI L2, overall L3). Its proposed test compares simulated annual hydrogen yields from building-integrated photovoltaics and agrivoltaics with those from conventional photovoltaic electrolysis under matched conditions. Optical phase retrieval exceeds the threshold (L4 on both scales). Its proposed test would reproduce phase recovery and compare neural and iterative methods under identical perturbations (\ref{s2.3-evidence-and-assessment-rationale-for-the-two-cases-in-fig.-1d}).
}

For questions that pass the initial screen, the Evidence Collection Agent retrieves relevant studies and resources and links each piece of task-specific evidence to its source. Using this evidence, the Readiness Evaluation Agent scores the three core conditions---search space size, objective clarity, and feedback availability---along with the potential advantage of using AI and the quality of the evidence. Readiness ranges from A (highest) to D (lowest), with classes A and B meeting the prespecified readiness threshold (Fig.~\panelref{fig:navigator}{C}, section~\ref{s1.3-task-specific-evidence-and-ai-research-conditions}, and table~\ref{tab:readiness-classes}). In parallel, the AI Solution Review Agent independently searches for AI studies of the same question and records the level of progress and the findings that support it. The Research Planning Agent combines these assessments to recommend a research route. Even when a question meets the readiness threshold, the proposed study may first require additional data or a way to validate model outputs. For each route, the agent specifies an initial milestone with a research task, evaluation metrics, and criteria for success. Sections \ref{prompt-1}--\ref{prompt-5} give the inputs, outputs, and prompt excerpts for all five agents.

To determine what AI might still contribute, we independently reviewed progress across scientific methods, including theory, experiment, conventional computation, and AI. After the research plan was formulated, we combined the evidence from this review with the evidence for prior AI progress (Fig.~\panelref{fig:navigator}{C}). We rated prior AI progress and overall scientific progress on separate five-level scales (L1--L5), with higher levels indicating greater progress toward answering the original question. The~overall rating reflected the highest level supported by evidence from either review, including verified AI results (section~\ref{s1.4-review-of-research-progress-achieved-through-ai-and-all-scientific-methods}). Comparing the two ratings helps distinguish limited progress with AI from limited progress on the scientific question itself. As the two examples in Fig.~\panelref{fig:navigator}{D} illustrate, questions in the same readiness class can differ substantially in what remains for AI to contribute.
\par\endgroup

\section*{Results}\label{results}

\subsection*{AI research conditions and research starting points}\label{ai-research-conditions-and-research-starting-points-fig.-2rq1}

We first asked which scientific questions were ready for AI research and which resources were still needed. Of 24,349 question records, 5,642 (23.2\%) met the criteria for class A or B readiness. The remaining records were class C (16,614) or class D (2,093) (Fig.~\panelref{fig:readiness}{A}). Across all records, 12,579 (51.7\%) scored below 3 on feedback availability, the highest proportion among the three core conditions. For these questions, a practical starting point is to identify which observations, simulations, or automated tests could reliably evaluate a model’s output. The share of questions meeting the A/B threshold was highest for methodological questions (35.8\%) and about half as high for mechanistic questions (18.3\%) (Fig.~\panelref{fig:readiness}{B}). This pattern may reflect a strength of current AI models: learning predictive relationships from observations can aid method development even when the processes that give rise to those observations remain unclear. For mechanistic questions, a further challenge is to use those predictive relationships to formulate hypotheses that can be tested independently.

\sciencefigure{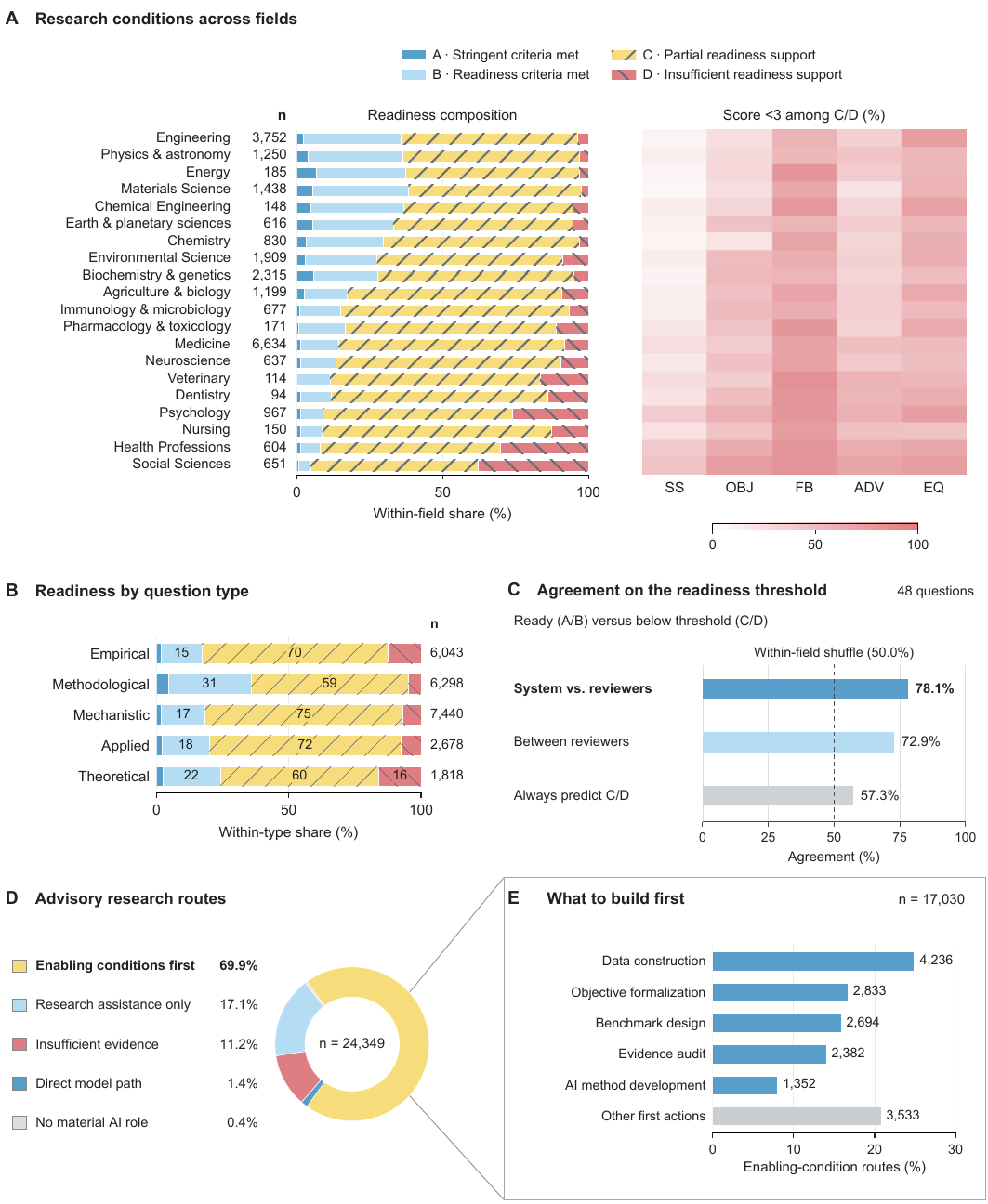}{fig:readiness}{%
\textbf{Fig.~\thefigure. AI research readiness and recommended starting points for scientific questions.}
\par\smallskip\noindent \textbf{(A) Research conditions across fields.} Stacked bars show readiness classes for 24,341 records in 20 fields. The heatmap shows within-field percentages of C/D records scoring below 3 on search space size (SS), objective clarity (OBJ), feedback availability (FB), potential AI advantage (ADV), and evidence quality (EQ).
\par\smallskip\noindent \textbf{(B) Readiness by question type.} Bars show within-type percentages for 24,277 records with type labels. Classes A/B meet the readiness threshold and C/D fall below it.
\par\smallskip\noindent \textbf{(C) Agreement on the readiness threshold.} In Earth science and neuroscience, two doctoral reviewers per field independently scored the same 24 questions without seeing system scores. Identical rules classified all ratings. Comparing the system with each reviewer yielded 75 agreements in 96 comparisons (78.1\%, two per question). The two reviewers agreed on 35 of 48 questions (72.9\%, one comparison per question). Gray shows agreement when every question is assigned C/D. The dashed line shows expected agreement after within-field shuffling of system labels.
\par\smallskip\noindent \textbf{(D) Recommended research routes.} Of 24,349 plans, 17,030 (69.9\%) prioritized establishing missing research conditions.
\par\smallskip\noindent \textbf{(E) Recommended first actions.} Bars show percentages of those 17,030 plans and labels give counts. Six less frequent actions are pooled (Fig.~\ref{fig:first-actions}).
}

We next asked how closely the system and domain researchers agreed on which questions met the threshold for AI research readiness. In Earth science and neuroscience, two doctoral students per field independently scored the same 24 questions in their field without seeing the system’s scores (Fig.~\panelref{fig:readiness}{C} and section~\ref{s1.6-blinded-assessments-by-domain-researchers}). When the same readiness criteria were applied to both sets of scores, the system agreed with individual reviewers in 78.1\% of comparisons in the 48-question sample. Classifying every question as below threshold would have yielded 57.3\% agreement, while the two reviewers in each field agreed on 72.9\% of questions. These results support using the system for initial screening of AI research readiness in the two fields examined. On each of the five individual dimensions, however, reviewers agreed more often with each other than with the system (table~\ref{tab:readiness-agreement}), suggesting that domain expertise remains important for identifying which research conditions are missing.

We then examined the research routes the system recommended across all 24,349 question records (Fig.~\panelref{fig:readiness}{D}). The plans fell into five categories, including 348 that recommended proceeding directly to model development and 17,030 (69.9\%) that recommended first establishing missing research conditions. In these 17,030 plans, the most common first steps were building datasets, formalizing scientific objectives, and designing evaluation benchmarks (Fig.~\panelref{fig:readiness}{E} and Fig.~\ref{fig:first-actions}). Even among the 5,642 question records that met the AI readiness criteria, the system recommended establishing missing research conditions before model development for 5,237 (92.8\%). For questions that already lend themselves to AI research, defining what a model should learn and establishing how to test its predictions can themselves be important research objectives. Other plans recommended that domain experts lead the next step, for example by collecting follow-up data to assess the effects of a clinical intervention or by working with affected communities to agree on criteria for evaluating ecological plans. Such work can advance the study of the original question and help identify which parts of it lend themselves to modeling (section~\ref{s2.4-limits-of-ai-modeling-and-tasks-for-domain-experts}).

\subsection*{Remaining scientific targets and potential AI contributions}\label{remaining-scientific-targets-and-potential-ai-contributions-fig.-3rq2}

Even when a question meets the criteria for AI research, we still need to know what earlier studies have left unresolved. We therefore compared two ratings for each question, one for prior AI progress and one for overall scientific progress across AI, experimental, theoretical, and conventional computational methods (see Fig.~\ref{fig:progress} for comparisons by question type). Of the 24,260 question records with valid ratings for both types of progress, 5,261 met the AI readiness criteria and had limited prior AI progress. When progress across all scientific methods was considered, the original questions corresponding to 2,481 of these records (47.16\%) had already seen major progress or been broadly resolved (Fig.~\panelref{fig:targets}{A}). We retained the remaining 2,780 question records with limited overall scientific progress as candidates for identifying remaining scientific targets and potential AI contributions.

\sciencefigure{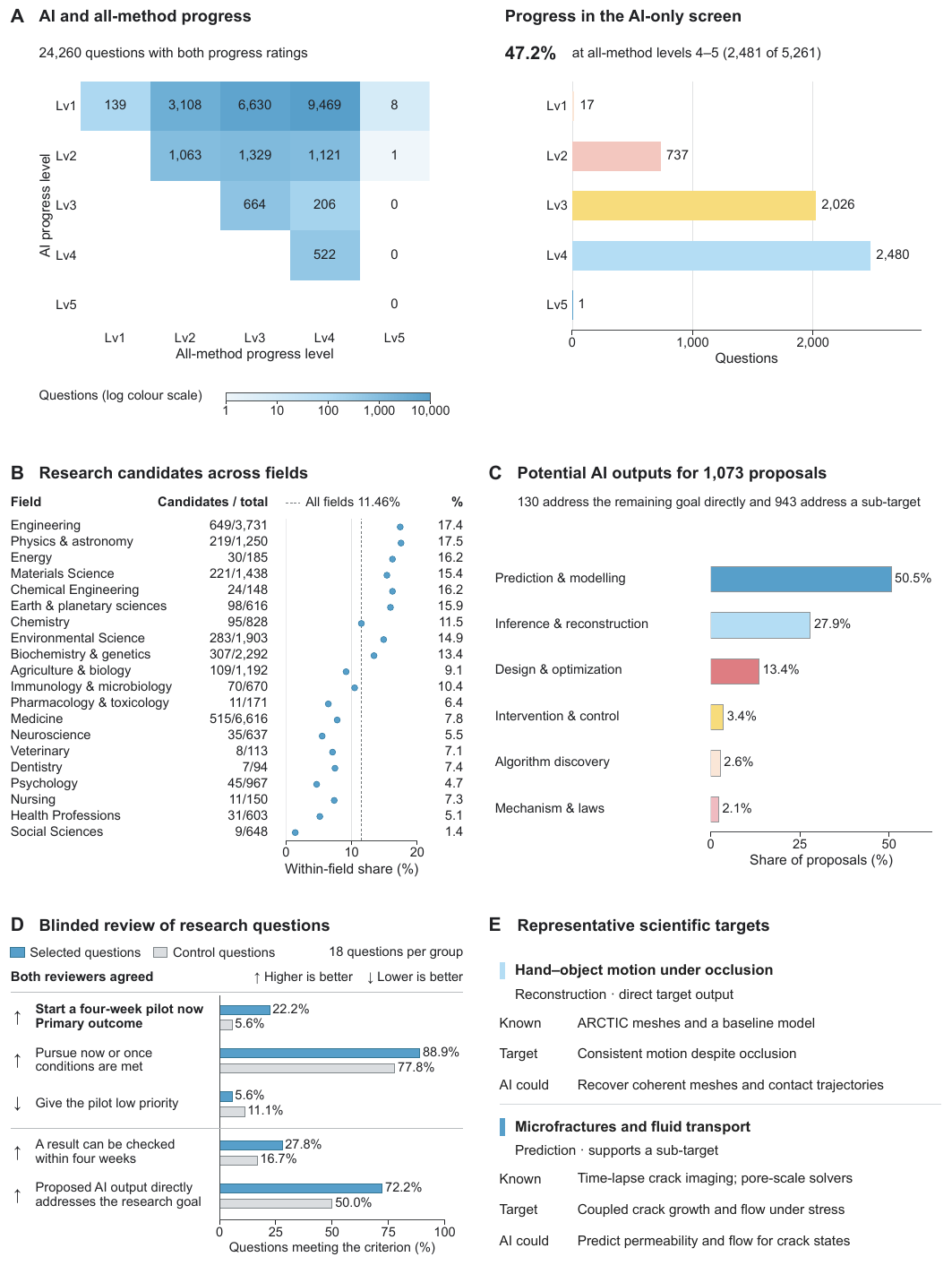}{fig:targets}{%
\textbf{Fig.~\thefigure. Identifying remaining scientific targets and potential AI contributions by accounting for prior scientific progress.}
\par\smallskip\noindent \textbf{(A) AI and overall scientific progress.} The matrix compares both ratings for 24,260 records. Of 5,261 AI-ready records with limited AI progress, 2,780 qualified as candidates because overall progress remained limited.
\par\smallskip\noindent \textbf{(B) Candidates across fields.} Dots show within-field candidate proportions (20 fields). The dashed line marks 11.46\% overall (2,780/24,260).
\par\smallskip\noindent \textbf{(C) Potential AI outputs.} The literature linked a proposed model output to a remaining scientific target for 1,073 of 2,623 assessable candidates (40.9\%). Bars show the distribution of these 1,073 proposals across six primary output types (one per proposal). The proposed outputs would directly address the target in 130 cases and support a subgoal in 943.
\par\smallskip\noindent \textbf{(D) Blinded assessment of targets for pilot validation.} Overall progress was L1--L3 for screened questions and L4 for controls. Two doctoral students per field (Earth science and neuroscience) independently reviewed questions, blinded to group. Bars show the percentage of each group's 18 questions meeting the criterion in both reviews. The prespecified primary outcome required both reviewers to recommend an immediate four-week pilot. Row two allows different recommendations on starting now or after prerequisites are met. Lower percentages are favorable only when both reviewers assign low priority.
\par\smallskip\noindent \textbf{(E) Direct and partial contributions.} Recovering meshes and contact trajectories could directly address hand--object motion reconstruction under occlusion \cite{fan2023}. Predicting permeability and flow from fracture geometry could address the transport subgoal, leaving fracture growth under load unresolved \cite{renard2018,song2019}.
}

Among these candidate questions, engineering had the largest number, accounting for 17.39\% of the evaluated questions in the field (649/3,731, Fig.~\panelref{fig:targets}{B}). Medicine also had a relatively large number of candidates, but its within-field proportion was only 7.78\% (515/6,616), below the overall candidate proportion across evaluated questions in all fields (11.46\%). Among the 20 fields shown, physics and astronomy had the highest candidate proportion, at 17.52\% (219/1,250).

Of the 2,780 candidate records, 2,623 (94.4\%) could be assessed for a potential AI contribution (section~\ref{s1.5-research-routes-candidate-screening-and-potential-contribution-annotation}). For 1,550 of these records (59.1\%), the available literature was insufficient to establish how a specific model output could advance the remaining scientific target. Among the 1,073 proposals with such evidence (40.9\%), 130 would directly address the target, whereas 943 (87.9\%) would address a specific subgoal (Fig.~\panelref{fig:targets}{C}). In the hand--object interaction example (Fig.~\panelref{fig:targets}{E}), a model that reconstructs hand and object meshes and their contact trajectories under occlusion would directly address the target of reconstructing motion in three dimensions \cite{fan2023}. In the rock microfracture example, predicting permeability and flow fields from fracture geometry would address the transport component of a broader question that also asks how fractures form and grow under load \cite{renard2018,song2019}. Predicting scientific variables and simulating system behavior, inferring unknown states and reconstructing objects of study, and searching for and optimizing candidate designs together accounted for 91.8\% (985 of 1,073) of the literature-supported proposals. Intervention and control, algorithm discovery, and discovery of mechanisms and laws were less common. Domain scientists can contribute to these tasks by designing experiments to measure intervention effects, evaluating new algorithms against the requirements of a specific scientific task, and testing mechanistic hypotheses against independent evidence (see section~\ref{s2.4-limits-of-ai-modeling-and-tasks-for-domain-experts} for cases in which domain experts should lead the next step).

Having identified potential AI contributions to specific scientific targets, we next asked whether domain researchers would prioritize these targets for pilot studies. We conducted a second blinded assessment in Earth science and neuroscience to compare targets selected by the framework with control targets (Fig.~\panelref{fig:targets}{D} and section~\ref{s1.6-blinded-assessments-by-domain-researchers}). For the present assessment, two doctoral students in each field independently reviewed each question in their field without knowing its group assignment. The original questions in both groups met the AI readiness criteria and had seen limited prior AI progress. For the screened group, we selected 18 literature-supported proposals (Fig.~\panelref{fig:targets}{C}). Overall scientific progress on the original questions remained limited. We selected 18 control questions for which overall scientific progress was already substantial. For every question in both groups, reviewers were given a remaining scientific target and a proposed AI output. The assessment results favored the screened group on all five measures. For the prespecified primary outcome, both reviewers recommended starting a four-week pilot study immediately for 4 of 18 screened questions and 1 of 18 control questions. Both reviewers judged that the proposed AI output could directly address the target for 13 of 18 screened questions and 9 of 18 controls. This blinded assessment provides preliminary support for using the framework to identify research targets worth prioritizing for validation.

Our approach considers both the conditions for AI research and prior progress across scientific methods to identify remaining scientific targets, then draws on the literature to link proposed AI outputs to those targets. This helps researchers assess, before investing in validation, which part of the original question a proposed AI output could help answer if the model performs as expected. We next examined whether task-specific evidence helped models develop research plans that specified how to begin a study and test the proposed output (Fig.~\ref{fig:planning}).

\subsection*{Task-specific evidence supports research planning}\label{task-specific-evidence-supports-research-planning-fig.-4rq3}

A remaining scientific goal and a potential AI contribution specify what a study might achieve. To start the work, researchers also need to establish which resources and methods they can use and how they will test the result. To examine whether evidence assembled by AI Science Navigator could guide these decisions, we compared the quality of models' research plans and their recommendations for how to begin a study when given the question alone or the same question with task-matched evidence (Fig.~\panelref{fig:planning}{A, B}). We then compared plan executability scores for evidence drawn from the same question or a different one, and for the same information presented in structured fields or as continuous text (Fig.~\panelref{fig:planning}{C}). Table~\ref{tab:planning-design} lists the input conditions and question sets. Sections \ref{prompt-7} and \ref{prompt-8} give the prompts used to generate and assess plans, respectively.

\sciencefigure{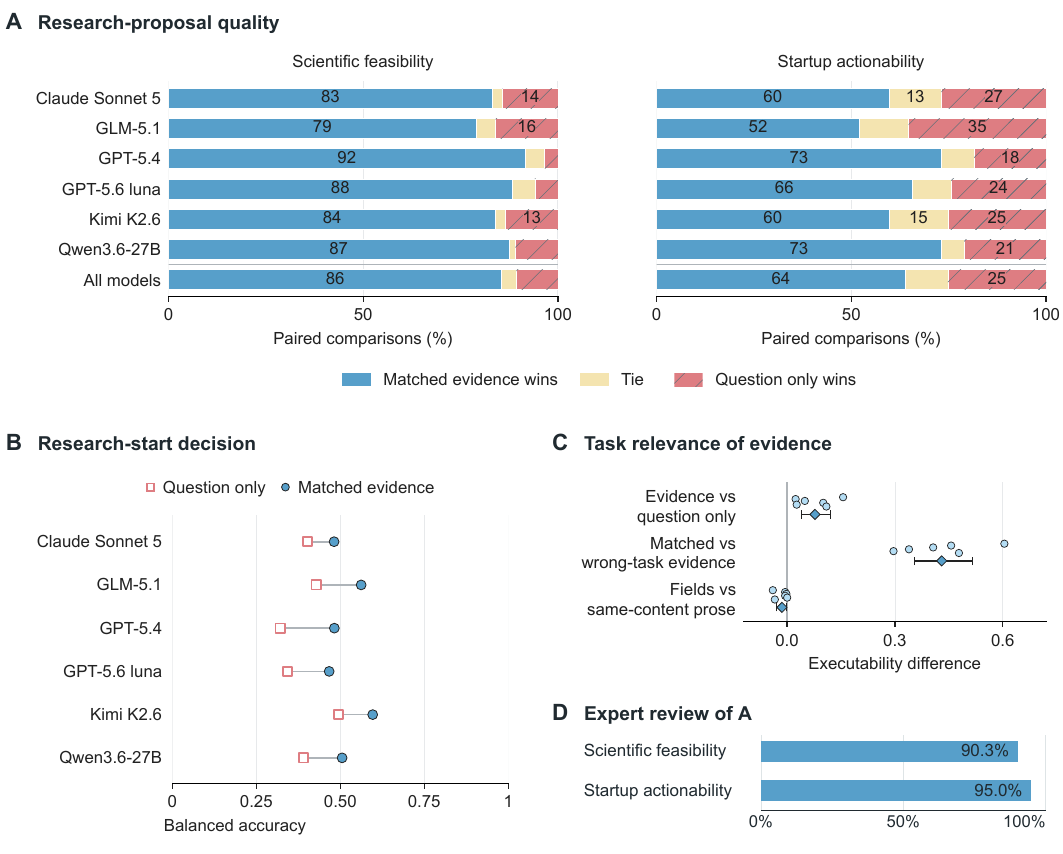}{fig:planning}{%
\textbf{Fig.~\thefigure. Effects of task-specific evidence on written research plan scores and research initiation judgments.}
\par\smallskip\noindent \textbf{(A) Effects of task-matched evidence on research plan quality.} Six models generated plans with and without matched evidence for 119 questions. Bars show win, tie, and loss rates for matched evidence across 714 pairs on scientific feasibility and first-experiment actionability.
\par\smallskip\noindent \textbf{(B) Agreement with human judgments on how to begin a study.} For 71 questions labeled by one assessor, balanced accuracy averages recall across three decisions (start methodological research, establish missing conditions, or judge evidence insufficient). Lines connect each model's scores (Holm-adjusted \(P = 0.0625\)).
\par\smallskip\noindent \textbf{(C) Effects of evidence matching and presentation on plan executability.} Two model assessors scored first-experiment specificity (0--1) across 72 question families. Positive differences favor matched structured evidence over question-only input, mismatched evidence, or identical evidence in prose (Holm-adjusted \(P = 0.09375\), 0.09375, and 0.21875, respectively). Dots show within-model mean paired differences, diamonds their equally weighted mean, and bars stratified 95\% bootstrap confidence intervals.
\par\smallskip\noindent \textbf{(D) Expert review of model judgments on plan quality.} Across 362 pairs, expert and aggregated model judgments agreed on feasibility (90.3\%) and actionability (95.0\%). The expert saw model judgments but was blinded to input conditions and generator identities.
}

We first examined whether task-specific evidence could improve the quality of complete research plans. For this post-development comparison, we drew 119 scientific questions from a previously used question set. Each of six generative models produced two plans for each question, one from the question alone and one from the same question with task-matched evidence, yielding 714 paired comparisons (Fig.~\panelref{fig:planning}{A} and section~\ref{s1.7-research-planning-comparisons-and-reference-judgments}). Scientific feasibility assessed how well the proposed approach fit the scientific context, existing evidence, and research constraints. Research initiation actionability assessed whether the plan specified the inputs, procedures, and evaluation criteria for the first experiment. We calculated paired preference by subtracting losses from wins for the evidence-informed plans and dividing by all 714 pairs, including ties. For scientific feasibility, these plans recorded 611 wins, 27 ties, and 76 losses, yielding a paired preference score of 0.7493 (95\% CI, 0.6653--0.8291). For research initiation actionability, they recorded 456 wins, 78 ties, and 180 losses, yielding a score of 0.3866 (95\% CI, 0.2647--0.5014). Plans informed by task-matched evidence were more often preferred both for how well the proposed approach fit the scientific question and for how clearly the plan specified the first experiment.

We next tested whether task-specific evidence helped models choose how to begin a study. For 71 questions with independent human reference judgments, the choices were to start methodological research, first establish the missing research conditions, or judge the evidence insufficient for a decision (Fig.~\panelref{fig:planning}{B}). Adding task-matched evidence to the question improved balanced accuracy in all six models, with a mean gain of 0.1190 (95\% CI, 0.0610--0.1733). In a follow-up assessment of the same 71 questions, task-specific evidence also helped models identify which research conditions were missing and which bottlenecks to address first (Fig.~\panelref{fig:planning-diagnostics}{B, C}).

We next asked whether matching evidence to the scientific question helped models specify the first experiment and whether the format of that evidence mattered. Across 72 question families, six generative models produced plans under four input conditions (Fig.~\panelref{fig:planning}{C}). Models received the question alone, the question with task-matched evidence presented either in structured fields or as continuous text, or the question with evidence drawn from another scientific question. Two model assessors scored the resulting 1,728 plans on a 0--1 scale measuring how specifically each plan described the first experiment. Plans generated with task-matched structured evidence scored 0.0777 points higher on average than plans generated from the question alone (95\% CI, 0.0407--0.1194). The mean difference was 0.4299 points when the comparison was with plans based on evidence from other questions (95\% CI, 0.3550--0.5144). We found no evidence that presenting the same task-matched information in structured fields improved scores over continuous text. Across all six models, plans generated with evidence from another question received lower mean executability scores than those generated from the question alone (overall means, 0.391 and 0.743, respectively). These findings highlight the importance of matching evidence to the specific scientific question when planning the first experiment.

To assess the reliability of research plan quality evaluations, we conducted an expert-assisted review of the complete-plan comparisons (Fig.~\panelref{fig:planning}{D}). The review covered all 244 plan pairs on which the model assessors disagreed, together with a stratified sample of 118 pairs on which they agreed. Among the 362 reviewed plan pairs, agreement between expert judgments and the original model judgments was 90.3\% for scientific feasibility (Cohen\textquotesingle s κ = 0.743) and 95.0\% for research initiation actionability (κ = 0.915). The expert could consult the model assessors\textquotesingle{} rationales and excerpts from the plans but was unaware of the input conditions and the identities of the generative models. These results provide an expert-assisted reliability check for the plan comparisons described above.

Together, these results show that the evidence assembled by AI Science Navigator helped models determine how to begin a study and design a more feasible and actionable first experiment. Whether the identified research directions could yield measurable gains remained an open question (Fig.~\ref{fig:execution}).

\subsection*{Testing four research directions identified by AI Science Navigator}\label{testing-research-contributions-in-real-world-scientific-tasks-fig.-5rq4}

To test these research directions in practice, we asked the general-purpose agent Codex \cite{openai2025codex} to select four questions across fields from the candidates identified by AI Science Navigator. We chose a method for each task and implemented it with assistance from Codex. We drew on our review of the latest methods in each field to define a baseline for each task and tested whether our method improved on it. The four tasks were to predict load--settlement curves for piled raft foundations, estimate the deformation of underground salt caverns, predict river bedload transport rates, and identify the regions where acoustic emission events originated (Fig.~\ref{fig:execution} and section \ref{s2.2-mechanisms-robustness-and-transfer-limitations-of-the-research-execution-cases}). Each study used metrics and validation procedures appropriate to the field.

\sciencefigure{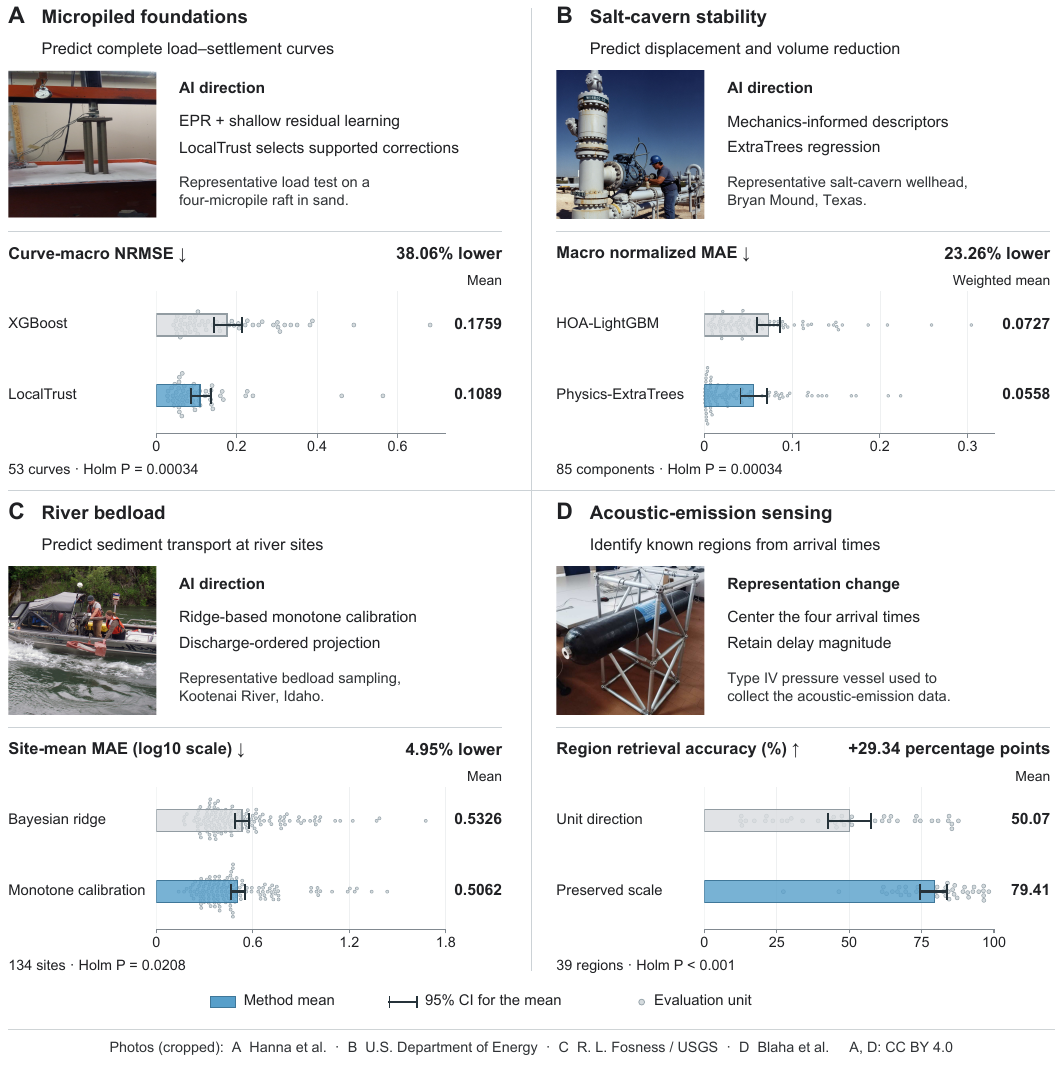}{fig:execution}{%
\textbf{Fig.~\thefigure. Experimental tests of four research directions identified by AI Science Navigator.} At our request, Codex selected the questions from the system’s candidates. We chose the methods and used Codex to help implement them \cite{openai2025codex}.
\par\smallskip\noindent \textbf{(A) Load--settlement prediction for piled raft foundations.} Across 53 curves, LocalTrust combined an empirical relationship \cite{micropile_epr2025} with residual learning, reducing normalized root mean square error by 38.06\% relative to XGBoost \cite{micropile_xgb2025,chen2016xgboost}.
\par\smallskip\noindent \textbf{(B) Underground salt cavern stability.} Physics-ExtraTrees reduced normalized mean absolute error by 23.26\% relative to HOA-LightGBM \cite{wang2026salt}, with maximum displacement and volume reduction weighted equally. Each dot shows the mean for one of 85 groups of similar observations. The bars give equal weight to all 419 observations.
\par\smallskip\noindent \textbf{(C) River bedload transport prediction.} In fivefold cross-validation grouped by site, calibration reduced mean absolute error in \(\log_{10}\) transport rate by 4.95\% relative to Bayesian ridge regression \cite{le2024bedload}, with all 134 sites weighted equally.
\par\smallskip\noindent \textbf{(D) Acoustic emission source-region identification.} Across 39 known regions in one pressure vessel \cite{BlahaData2025}, nearest-neighbor accuracy rose from 50.07\% with unit-direction vectors to 79.41\% with time-delay magnitude preserved, a gain of 29.34 percentage points.
\par\smallskip\noindent Pale dots represent individual curves, groups, sites, or regions. Bars show method means, and black lines show their 95\% bootstrap confidence intervals with predictions held fixed. \(P\) values are from post hoc two-sided paired sign-flip tests with Holm correction across five comparisons.
\par\smallskip\noindent Photographs in (A) to (C) show representative settings. (D) shows the vessel used to collect the acoustic emission data. All photographs were cropped. Photo credits: (A) \href{https://doi.org/10.3390/geotechnics4040054}{Hanna et al.} and (D) \href{https://doi.org/10.21203/rs.3.rs-7704768/v1}{Blaha et al.}, under \href{https://creativecommons.org/licenses/by/4.0/}{CC~BY~4.0}. (B) \href{https://www.energy.gov/ceser/photos/strategic-petroleum-reserve}{U.S. Department of Energy}. (C) \href{https://www.usgs.gov/media/images/bedload-sampling-kootenai-river-idaho}{Ryan L. Fosness, USGS}.
}

First, we investigated the prediction of complete load--settlement curves from foundation geometry and soil conditions. We developed LocalTrust, which combines a published evolutionary polynomial regression (EPR) relationship \cite{micropile_epr2025} with data-driven residuals and applies the correction only when the training data support it. Among the 13 baseline model families evaluated using splits grouped by curve, XGBoost \cite{chen2016xgboost} had the lowest error. Across five repeated grouped evaluations of 53 complete curves comprising 487 observations from three experimental batches, LocalTrust reduced the curve-macro-averaged normalized root mean square error (NRMSE) from 0.17588 for XGBoost to 0.10894, a relative reduction of 38.06\% (paired difference, −0.06694, 95\% CI, −0.10259 to −0.03464, Holm-adjusted \(P = 0.00034\), Fig.~\panelref{fig:execution}{A}). Improvements were observed for 37 curves (Fig.~\panelref{fig:transfer}{A}). Residual correction improved predictive accuracy in the grouped evaluation (section~\ref{s2.2-mechanisms-robustness-and-transfer-limitations-of-the-research-execution-cases}). In leave-one-source-out tests and on an independent field curve \cite{han2006}, LocalTrust reverted to the fixed EPR equation (Fig.~\panelref{fig:transfer}{B}).

Second, we examined whether geomechanical knowledge could improve stability predictions for underground energy storage salt caverns. We developed Physics-ExtraTrees to predict maximum displacement and volume reduction by supplementing geometric, material, and operational inputs with features describing stress, creep, and mechanical properties. In the original data split \cite{wang2026salt}, 81 of the 84 test records had input values nearly identical to those of training records. We therefore grouped the 419 records by input similarity and kept each of the resulting 85 groups intact when splitting the data for evaluation. Under grouped evaluation, Physics-ExtraTrees reduced the normalized mean absolute error (MAE) from 0.07267 for HOA-LightGBM, the best-performing HOA method under the same optimization budget, to 0.05576. This corresponded to a relative reduction of 23.26\% (paired absolute reduction, 0.01690, 95\% CI, 0.00785 to 0.02655, Holm-adjusted \(P = 0.00034\), Fig.~\panelref{fig:execution}{B}). Error was also 20.41\% lower than for a separately tuned random forest. When we grouped the 25 source studies into five folds for cross-validation, the 95\% confidence interval for the error reduction relative to that random forest included zero (Fig.~\panelref{fig:transfer}{C}). With the ExtraTrees model held fixed, adding geomechanical features reduced normalized MAE from 0.06199 to 0.05576 under grouped evaluation.

Third, we tested whether data-driven calibration could improve predictions of river bedload transport rates. We calibrated regression estimates based on discharge, channel geometry, and sediment grain size and constrained the calibrated estimates to be nondecreasing with discharge. Using a public dataset of 8,117 observations from 134 sites \cite{hosseiny2023bedload,hosseiny2023bedloaddata}, we divided the sites into five folds. In each round, we trained and tuned the models on four folds and evaluated their predictions at the sites in the remaining fold. We compared six published regression method families \cite{le2024bedload} by cross-validation on the training sites. Bayesian ridge regression had the lowest validation error averaged across sites in all five rounds and therefore served as the baseline. Compared with this baseline, calibration reduced the mean absolute error in \(\log_{10}\) transport rate, averaged equally across sites, from 0.53258 to 0.50624, a relative reduction of 4.95\% (Fig.~\panelref{fig:execution}{C}). The mean paired reduction in error across sites was 0.02634 (95\% CI, 0.00683 to 0.04773, Holm-adjusted \(P = 0.02083\)). Errors decreased at 74 of the 134 sites, and mean errors decreased in four of the five outer folds (Fig.~\panelref{fig:transfer}{D}).

Finally, the acoustic emission study revealed an opportunity to improve the data representation itself. The COMP/BIMA impact localization method proposed by Xiao et al. in 2025 normalizes each input time-delay vector to a unit direction \cite{Xiao2025}. We examined whether the magnitude discarded by this strategy still contained location-related information. Using a prespecified publicly available composite pressure vessel dataset \cite{BlahaData2025}, we compared unit directions of centered time delays with magnitude-preserving centered time delays, using identical four-channel arrival times, labeled reference events, and nearest-neighbor retrieval rules. Preserving magnitude increased macro-averaged identification accuracy across 39 known regions from 50.07\% to 79.41\%, a gain of 29.34 percentage points (conditional 95\% interval, 23.73--35.24, Holm-adjusted \(P < 0.001\), Fig.~\panelref{fig:execution}{D}). All 39 regions showed improvements. Shuffling time-delay magnitudes across events reduced identification accuracy to 37.66\%, whereas retaining magnitude alone yielded an accuracy of 16.50\% (Fig.~\ref{fig:acoustic}). These controls suggest that the correspondence between the direction and magnitude of each time-delay vector carries information about the source region. Preserving this information improved localization across known regions within a single vessel without fitting a new model.

The four studies illustrate how identifying a specific scientific target can reveal different opportunities for improvement. These included incorporating domain knowledge into prediction \cite{raissi2019,karniadakis2021}, calibrating existing models, and recovering information lost during preprocessing. Defining the intended contribution also made it possible to determine how to test it, from predicting sediment transport at previously unseen sites to identifying known source regions within a single pressure vessel. Together, these studies demonstrate that research directions identified by AI Science Navigator can lead to testable contributions and clarify the conditions under which the observed gains hold.

\section*{Discussion}\label{discussion}

Our findings suggest that a useful target for AI is often narrower than the scientific question that motivates the research. In our analysis of 24,349 question records across 24 fields, limited progress with AI often coexisted with substantial progress on the same question through other scientific methods. Even when the literature supported a specific role for AI, most proposed model outputs addressed a subgoal. For example, predicting fluid flow through fractures of known geometry could help quantify transport while leaving open how the fractures form and grow under load (Fig.~\panelref{fig:targets}{E}). By linking proposed model outputs to unresolved parts of scientific questions, AI Science Navigator gives domain scientists and AI researchers a common basis for judging what a successful model would add to existing knowledge.

Identifying a scientific target can also change what researchers consider a worthwhile first step. Previous work has linked AI adoption to a greater concentration of research on data-rich topics \cite{hao2026}. Starting from an unresolved scientific question allows researchers to ask which data would be worth collecting in the first place. Even among questions that met our AI readiness criteria, most research plans prioritized establishing missing conditions before model development. Building a dataset, defining a measurable objective, or designing a benchmark can therefore be a research objective in its own right. In our planning experiments, models given evidence specific to the question produced plans rated as more scientifically feasible and actionable. Across all six models, plans based on evidence from a different question received lower mean scores for first-experiment specificity than plans based on the question alone. For systems such as the AI Scientist and related research agents that generate ideas, plan studies, and conduct experiments \cite{lu2024,boiko2023,gottweis2025,miao2026,si2024,liu2026}, AI Science Navigator could supply both scientific targets and the evidence needed to decide how to pursue them.

Whether a scientific target warrants sustained investment depends on its importance to the field and its potential long-term impact, both of which require judgment from domain experts and the broader scientific community. Our blinded assessments in Earth science and neuroscience provided preliminary support for using the framework to screen questions for AI research readiness and prioritize targets for pilot studies. The extent to which these findings generalize across disciplines remains to be established. Studies of four selected questions yielded measurable gains in prediction and data representation under the conditions tested. Determining whether the framework consistently leads to greater scientific advances than alternative approaches to target selection will require larger, prospective controlled studies. As scientific knowledge and AI capabilities evolve, we plan to update the openly accessible AI Science Navigator with new literature, research findings, and community feedback to support the continued identification and reassessment of scientific targets.

As AI systems take on more of the work of planning and conducting experiments, the choice of what to investigate deserves the same scrutiny as the methods used to investigate it. By documenting the evidence for a proposed target and what a successful study is expected to establish, AI Science Navigator makes scientific target selection itself open to empirical investigation. Researchers can then compare what they expected to learn with what the study revealed and use that comparison to refine the selection of future research targets.
\endgroup

\begingroup\small\singlespacing
\makeatletter
\renewcommand{\@openbib@code}{\setlength{\itemsep}{4pt}\setlength{\parsep}{0pt}}
\makeatother

\endgroup

\begingroup\singlespacing
\section*{Acknowledgments and declarations}\label{acknowledgments-and-declarations}

\textbf{Funding.} This work was funded by the New Generation Artificial Intelligence-National Science and Technology Major Project (2026ZD0127901), the National Key R\&D Program of China (2023YFA1008704), and the National Natural Science Foundation of China (62472426).

\textbf{Author contributions.} Zhongxiang Sun led study planning, designed the experiments, and wrote the original draft. Jiahao Zhao contributed to experimental planning and conducted experiments. Jiayuan Ding provided technical guidance for part of the study. Haolang Lu, Qi Li, Liang Pang, Kun Wang, Jun Xu, and Ji-Rong Wen contributed to discussions of the research ideas and experimental design and advised on the writing of the manuscript.

\textbf{Competing interests.} The authors declare no competing interests.

\textbf{Data, code, and materials availability.} The AI Science Navigator website (\url{https://aisciencenavigator.top/}) provides the question library, supporting evidence, and tools to \href{https://aisciencenavigator.top/discover}{discover and assess scientific questions}. The source code used in this study is available on GitHub (\href{https://github.com/Jeryi-Sun/ai-science-navigator/releases/tag/v1.2.0}{v1.2.0}, \url{https://github.com/Jeryi-Sun/ai-science-navigator}, \href{https://github.com/Jeryi-Sun/ai-science-navigator/releases/download/v1.2.0/ai-science-navigator-v1.2.0.zip}{code~ZIP}), and the reproduction data are archived on \href{https://doi.org/10.5281/zenodo.25184794}{Zenodo} (v1.2.0, \href{https://zenodo.org/records/25184794/files/ai-science-navigator-data-v1.2.0.zip?download=1}{data ZIP}, \href{https://aisciencenavigator.top/paper/download/data}{website mirror}). The \href{https://aisciencenavigator.top/paper/download/guide}{data guide} and \href{https://aisciencenavigator.top/paper/download/index}{figure and table index} document archived data underlying Figs.~\ref{fig:navigator}--\ref{fig:execution}, figs.~\ref{fig:first-actions}--\ref{fig:ai-role-boundaries}, and tables~\ref{tab:readiness-classes}--\ref{tab:acoustic-retrieval}, including anonymized categorical ratings from the blinded review, research-plan evaluations, and paired results for the four execution studies. Table~\ref{tab:readiness-agreement} reports the human agreement results for Fig.~\panelref{fig:readiness}{C}. The original software is licensed under MIT and the original analysis data under CC BY 4.0. Third-party publications and datasets retain their original terms.

\textbf{AI assistance.} We used AI tools, including ChatGPT (OpenAI), to assist with literature searches and with drafting, translating, and editing portions of the manuscript. We used generative AI to create illustrative icons for Fig.~\ref{fig:navigator}. The authors take responsibility for the final manuscript.

\subsection*{Supplementary materials}\label{supplementary-materials}

\nameref{s1-materials-and-methods}, \nameref{s2-supplementary-text}, agent prompts and evaluation instructions (\ref{s3-agent-prompts-and-evaluation-instructions}), Figs.~\ref{fig:first-actions} to \ref{fig:ai-role-boundaries}, and Tables~\ref{tab:readiness-classes} to \ref{tab:acoustic-retrieval}. References are listed together in the main text.
\endgroup

\clearpage
\setcounter{page}{1}
\setcounter{figure}{0}
\renewcommand{\thefigure}{S\arabic{figure}}
\setcounter{table}{0}
\renewcommand{\thetable}{S\arabic{table}}
\renewcommand{\theHtable}{supp.\arabic{table}}
\renewcommand{\theHfigure}{supp.\arabic{figure}}
\setcounter{section}{0}
\setcounter{secnumdepth}{2}
\renewcommand{\thesection}{S\arabic{section}}
\renewcommand{\theHsection}{supp.\arabic{section}}
\makeatletter
\renewcommand*\@seccntformat[1]{\csname the#1\endcsname\enspace}
\renewcommand*\l@subsection{\@dottedtocline{2}{1.5em}{3.1em}}
\makeatother
\renewcommand{\thepage}{S\arabic{page}}
\begingroup\singlespacing
\section*{Appendix: Supplementary materials}\label{appendix-supplementary-materials}

\textbf{Finding scientific opportunities for artificial intelligence}

\begin{center}
\scienceauthorblock
\end{center}

\noindent\textbf{Contents.} \hyperref[s1-materials-and-methods]{Methods}, \hyperref[s2-supplementary-text]{supplementary text}, \hyperref[s3-agent-prompts-and-evaluation-instructions]{prompts and instructions}, Figs.~\ref{fig:first-actions}--\ref{fig:ai-role-boundaries}, Tables~\ref{tab:readiness-classes}--\ref{tab:acoustic-retrieval}.
\renewcommand{\contentsname}{Supplementary contents}
\footnotesize\setlength{\parskip}{0pt}\tableofcontents\clearpage
\endgroup
\captionsetup[table]{position=top,labelfont=bf,labelsep=period,justification=raggedright,singlelinecheck=false,font=small}
\AddToHook{cmd/section/before}{\FloatBarrier}
\let\sciencefigure\supplementfigure
\section{Materials and Methods}\label{s1-materials-and-methods}

\ref{prompt-10} indexes prompt excerpts and input and output requirements by agent and research planning task.

\subsection{Literature sources, screening procedure, and analysis set}\label{s1.1-literature-sources-screening-procedure-and-analysis-set}

We identified research questions from scientific publications indexed by OpenAlex \cite{priem2022}. The search covered 2,576 topics across 181 subfields. We used OpenAlex topic identifiers \cite{openalexTopics} to retrieve publications with abstracts. Within each topic, we ranked publications by citation count in descending order and selected up to 10 highly cited publications regardless of year, up to 20 publications from each year ranked separately, and up to 10 publications classified by OpenAlex as \textit{review}. All 181 subfields had year-stratified records for 2023--2026, and 13 also had records for 2020--2022. We retrieved the publications in May and June 2026, so coverage for 2026 extends only to works indexed at the time of retrieval. We retrieved publications and extracted questions separately for each subfield. A publication could therefore be retrieved and used for question extraction in more than one subfield.

Question discovery yielded 224,171 literature retrieval records, corresponding to 170,425 publications after global deduplication by OpenAlex publication identifier. By retrieval category, there were 15,062 highly cited records, 196,976 year-stratified records, and 12,133 review records. Of the year-stratified records, 191,969 were from 2023--2026.

Abstracts were required to contain at least 80 characters after whitespace normalization. A total of 222,617 literature records met this requirement, and 1,554 were excluded. Question extraction and within-source question text deduplication yielded 222,402 candidate question records, after which consolidation of similar formulations within the same topic produced 221,824 initial question records. Preliminary screening retained 25,115 records. Exact matching of standardized question text across sources removed 268 duplicate records, leaving 24,847 question records. Of these, 24,349 had completed evidence collection, research condition assessment, prior AI progress review, and research planning, and were linked to the results of progress reviews across all scientific methods. These records were included in the study, while the remaining 498 were excluded from the complete analysis set.

\begin{table}[!tp]
\small\singlespacing\centering
\caption*{\textbf{Literature coverage and question records at each stage of screening.} Items counted at each stage are defined in the last column.}
\begin{tabular}{@{}
  >{\raggedright\arraybackslash}p{(\linewidth - 4\tabcolsep) * \real{0.3500}}
  >{\raggedleft\arraybackslash}p{(\linewidth - 4\tabcolsep) * \real{0.1300}}
  >{\raggedright\arraybackslash}p{(\linewidth - 4\tabcolsep) * \real{0.5200}}@{}}
\toprule
\begin{minipage}[b]{\linewidth}\raggedright
Processing stage
\end{minipage} & \begin{minipage}[b]{\linewidth}\raggedleft
Count
\end{minipage} & \begin{minipage}[b]{\linewidth}\raggedright
Counting definition
\end{minipage} \\
\midrule\noalign{}
Literature retrieval & 224,171 & Literature records retrieved by subfield, including duplicates across subfields \\
Literature coverage & 170,425 & Publications globally deduplicated by OpenAlex publication identifier \\
Question extraction and within-topic consolidation & 221,824 & Question records produced by extraction by subfield and consolidation within topics \\
Preliminary screening for AI applicability & 25,115 & Question records meeting the preliminary screening criteria \\
Cross-source exact-text deduplication & 24,847 & Question records retained after deduplication across sources based on standardized question text \\
Inclusion in the complete analysis & 24,349 & Question records with complete evidence, research condition assessments, both types of progress reviews, and research planning records \\
\bottomrule
\end{tabular}
\end{table}

The initial question records were mapped to 26 fields and 238 field--subfield combinations according to the topic catalog, while the final analysis set covered 24 fields. In the initial set, 220,870 records had valid question type labels, 943 had missing labels, and 11 had invalid labels; the corresponding counts in the final set were 24,277, 70, and two. Panels stratified by question type use only valid labels. Question statements, literature links, extraction results, and subsequent evidence records are linked through a common question identifier.

Figure~\panelref{fig:readiness}{A} shows AI research readiness for 24,341 records across the 20 fields with at least 50 records each. For each of the same 20 fields in Fig.~\panelref{fig:targets}{B}, we divided the number of candidates by the number of records in that field with ratings for both AI progress and overall scientific progress. Across these fields, 2,777 of the 24,252 records with both ratings were candidates. The dashed line shows the overall candidate proportion across all 24 fields (2,780/24,260, 11.46\%), including the eight records from the four fields omitted from the plots.

\subsection{Question extraction and preliminary screening for AI applicability}\label{s1.2-question-extraction-and-preliminary-screening-for-ai-applicability}

The Question Discovery Agent takes publication titles and abstracts as input and uses GLM-5.2 \cite{glm5team2026,zai2026glm52} to extract the scientific question directly addressed by each study, the question type, research motivation, unresolved goals, and future directions. Each extraction generates one candidate record based on the main question, with remaining goals and future directions stored as fields within that record. The five question types are mechanistic, methodological, empirical, theoretical, and applied. Question texts are first normalized and deduplicated within each source, after which similar formulations are consolidated within each topic while retaining the source publications and original wording. After initial screening, records across sources are deduplicated by exact matching of normalized question text.

We assigned scores from 0 to 3 for novelty, importance, tractability, evidence gap, and cross-paper support. The initial screen retained questions with a tractability score of at least 2, an evidence gap score of 3, and a total score of at least 12 across the five dimensions. We applied prespecified wording rules to exclude questions that merely summarized existing practices or the consensus in the literature. Under these rules, 25,115 of the 221,824 initial question records passed screening. The prompts for extracting questions from individual publications and the definitions of each score on the initial assessment scales are provided in \ref{prompt-1}. Questions passing initial screening then proceeded to evidence collection and assessment of research conditions. Initial screening focuses on scientific value, tractability, and remaining opportunities for research, whereas the subsequent five-dimensional readiness assessment uses additional literature retrieval to evaluate the conditions required for specific AI research tasks (\ref{s1.3-task-specific-evidence-and-ai-research-conditions}).

\subsection{Task-specific evidence and AI research conditions}\label{s1.3-task-specific-evidence-and-ai-research-conditions}

The Evidence Collection Agent conducts multiple rounds of targeted searches for each scientific task. The protocol allows up to approximately ten search rounds, focusing on evidence concerning search space size, computable objectives, available feedback, and limitations of existing methods. Searches cover scientific publications, datasets, and webpages. The agent extracts the introduction, methods, and results when these sections are accessible. Structured extraction then groups the evidence by search space, objectives, feedback, and bottlenecks. It also retains previous AI attempts, validation procedures, missing information, and references. Search and extraction instructions for the four evidence categories are provided in \ref{prompt-2}. The tools actually used, publication excerpts, and source links are recorded in the retrieval traces. This evidence informs subsequent assessment and planning, much as retrieval-augmented generation uses externally retrieved information to support generation \cite{lewis2020}.

Based on task-specific evidence, the Readiness Evaluation Agent assigns integer scores from 1 to 5 to five research conditions and provides a rationale for each score. Search space size (SS) measures the scale and complexity of the problem to be searched or approximated through learning. Objective clarity (OBJ) assesses whether usable metrics, benchmarks, or computational criteria exist. Feedback availability (FB) assesses whether candidate outputs can be evaluated using data, simulators, or automated verifiers \cite{romera2024,klimesch2026}. These three dimensions constitute the core structural dimensions \cite{hassabis2024nobel}. Potential AI advantage (ADV) rates the scope for AI to improve on existing non-AI methods given their documented limitations in cost, speed, accuracy, or scale. Evidence quality (EQ) measures the reliability and specificity of the supporting sources.

The five scores are mapped sequentially to mutually exclusive readiness classes A, B, C, and D, with the specific thresholds provided in table~\ref{tab:readiness-classes}. Throughout this study, classes A and B are considered to meet the prespecified readiness conditions. The prompts and output fields for the five scores are provided in \ref{prompt-3}, and the scoring anchors and scale configurations are retained with the records. Readiness assessment primarily uses GLM-5.2 \cite{glm5team2026,zai2026glm52}. Readiness classes and confidence estimates have not been calibrated against actual research success rates.

\begin{table}[!tp]
\small\singlespacing\centering
\caption{\textbf{AI readiness classes defined by fixed rules.} Rules are applied sequentially from A to D, stopping when the criteria for a class are satisfied. SS, OBJ, and FB are the core dimensions, ADV denotes potential AI advantage, and EQ denotes evidence quality; each dimension is scored on a 1--5 scale, as defined in \ref{s1.3-task-specific-evidence-and-ai-research-conditions}. This classification describes the degree of support for the conditions required to conduct AI research.}\label{tab:readiness-classes}
\begin{tabular}{@{}
  >{\raggedright\arraybackslash}p{(\linewidth - 4\tabcolsep) * \real{0.1300}}
  >{\raggedright\arraybackslash}p{(\linewidth - 4\tabcolsep) * \real{0.4300}}
  >{\raggedright\arraybackslash}p{(\linewidth - 4\tabcolsep) * \real{0.4400}}@{}}
\toprule
\begin{minipage}[b]{\linewidth}\raggedright
Class
\end{minipage} & \begin{minipage}[b]{\linewidth}\raggedright
Rule after excluding preceding classes
\end{minipage} & \begin{minipage}[b]{\linewidth}\raggedright
Interpretation
\end{minipage} \\
\midrule\noalign{}
A & SS, OBJ, FB, ADV, and EQ all \(\geq4\) & Meets the stringent readiness criteria. \\
B & All five dimensions \(\geq3\); at least two of SS, OBJ, and FB \(\geq4\) & Meets the readiness criteria. \\
C & At least one of SS, OBJ, and FB \(\geq3\); EQ \(\geq2\) & Research conditions are partially supported but do not yet meet the criteria for class A or B. \\
D & All remaining records & Insufficient support for AI readiness. \\
\bottomrule
\end{tabular}
\end{table}

Section~\ref{s1.6-blinded-assessments-by-domain-researchers} compares the system’s readiness judgments with those of blinded domain reviewers.

\sciencefigure[.96\linewidth]{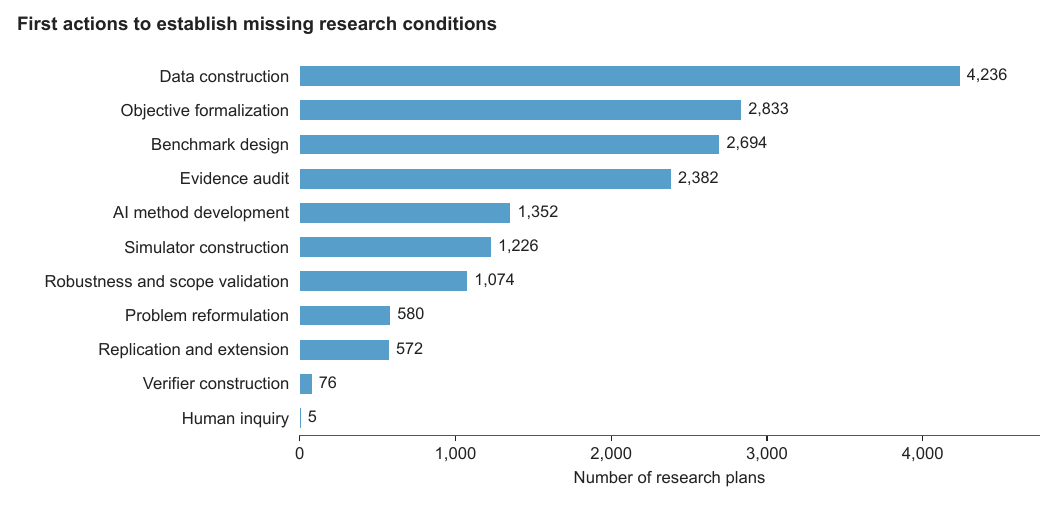}{fig:first-actions}{%
\textbf{Fig.~\thefigure. First actions recommended by the system in 17,030 plans that prioritized establishing missing research conditions.} We assigned each plan to one prespecified category based on its first recommended action. Fig.~\panelref{fig:readiness}{E} shows the five most frequent categories individually and groups the remaining six as “Other first actions.” Here, all 11 observed categories are shown in descending order by number of plans. No plan began with either of the two remaining prespecified actions, checking whether the question had already been resolved or continuing to monitor it.
}

\subsection{Review of research progress achieved through AI and all scientific methods}\label{s1.4-review-of-research-progress-achieved-through-ai-and-all-scientific-methods}

We separately review prior AI progress and research progress across all scientific methods to compare the advancement of AI methods with the remaining scope for pursuing scientific targets. Lv and Level in the figures both denote progress levels and should be interpreted according to the corresponding scale for AI methods or all scientific methods.

\textbf{Progress levels of AI methods.} The AI Solution Review Agent searches for relevant work addressing the same normalized question formulation and applies a five-level scale based on publication venues, reported performance, research scope, and validation. The five levels correspond to no credible AI method identified within the search scope (1), preliminary attempts (2), active frontier research without a dominant solution (3), substantial progress (4), and resolution of the question with an established position as a benchmark in the field (5). Confidence in the assessment is reduced when full texts are unavailable, and the search time boundaries and evidence packages for each source are retained. The prompts for screening relevant publications and rating prior AI progress are provided in \ref{prompt-4}.

\textbf{Progress levels across scientific approaches.} Overall scientific progress encompasses experimental, theoretical, computational, engineering, AI, and hybrid approaches. GLM-5.2 \cite{glm5team2026,zai2026glm52} independently searches the literature using four basic pieces of information from the normalized question, selecting up to five publications each for the original question and the core subquestions. The evidence cutoff date was September 4, 2026. Instructions for literature retrieval and progress rating across scientific approaches are provided in \ref{prompt-6}.

Overall progress is assigned the highest level supported by the evidence from either review, including verified AI results. When the AI review indicates a higher level, we check the findings against the cited studies before assigning the rating. Records with unresolved evidence conflicts receive no overall rating. L1 indicates that, as of the assessment date, no direct research evidence addressing the original question or its core subproblems was identified in the literature reviewed. Records containing only research ideas or results from related tasks are classified as L1. Credible direct research attempts are sufficient for L2, including negative results that provide direct evidence. L3 indicates credible partial results on core subproblems; L4 indicates verified major results addressing the primary objective or a key bottleneck; and L5 indicates that a complete solution to the question is supported by multiple original studies and independent validation.

The review of overall scientific progress covered 24,847 question records, of which 24,349 belonged to the analysis set for this study. For 3,789 records across the five question types for which the retrieved literature provided no direct research evidence, we consulted the source publications from which the questions had been extracted. These publications were merged with the retrieved candidate publications and deduplicated by DOI or OpenAlex identifier. Abstracts were available for all 3,630 distinct source publications, with full texts or excerpts additionally available for 1,118. Using GPT-6.2 sol \cite{openaiapimodels} with medium reasoning effort, we reviewed each question to verify the objects of study, actual findings, and their scope before the same cutoff date, tracing cited original studies when necessary. Results involving AI were assessed according to the AI progress scale and the search time range for each record.

Of the 24,349 records, 89 lacked usable question-level progress judgments, leaving 24,260 records for progress comparisons. Overall progress levels L1 through L5 accounted for 139, 4,171, 8,623, 11,318, and 9 records, respectively (see Fig.~\ref{fig:progress} for comparisons by question type). Of the 24,260 records, 23,266 can be looked up by question ID in the \href{https://aisciencenavigator.top/paper/download/records}{public ratings table} or on the paper resource pages (\href{https://aisciencenavigator.top/paper?lang=en}{English}, \href{https://aisciencenavigator.top/paper?lang=zh}{Chinese}). The remaining records in the comparison are included in the totals as anonymous counts. Of the 89 excluded records, 18 belonged to readiness class A or B. Even if both progress ratings for all 18 records were L1--L3, the candidate count would increase only from 2,780 to 2,798.

Section \ref{s2.3-evidence-and-assessment-rationale-for-the-two-cases-in-fig.-1d} documents the two cases in Fig.~\panelref{fig:navigator}{D}. Compression tests and finite element analyses showed how displacing the central node of a body-centered cubic lattice affected its mechanical properties \cite{zhao2025latticeoffsets}. We assigned this question readiness class B, prior AI progress L1, and overall scientific progress L4. The remaining question is whether a surrogate model can use node positions to predict stiffness, strength, and energy absorption in previously unseen configurations.

The proposed 120-day validation plan calls for expanding the finite element dataset to at least 500 configurations and checking that the mesh convergence error is no greater than 5\%. The plan would then train a surrogate model and test its predictions on at least 100 held-out configurations. The proposed acceptance criterion is \(R^2 \geq 0.85\) for each of the three properties.

We also rated prior AI progress L1 and overall progress L4 for the question on compositional mixing in lead halide perovskites. The three studies considered for independent validation examined phase transitions at different cation compositions and shared a first author \cite{simenas2020transitions,simenas2021phase,simenas2022mixology}. We therefore did not count them as validation by independent teams.

\sciencefigure{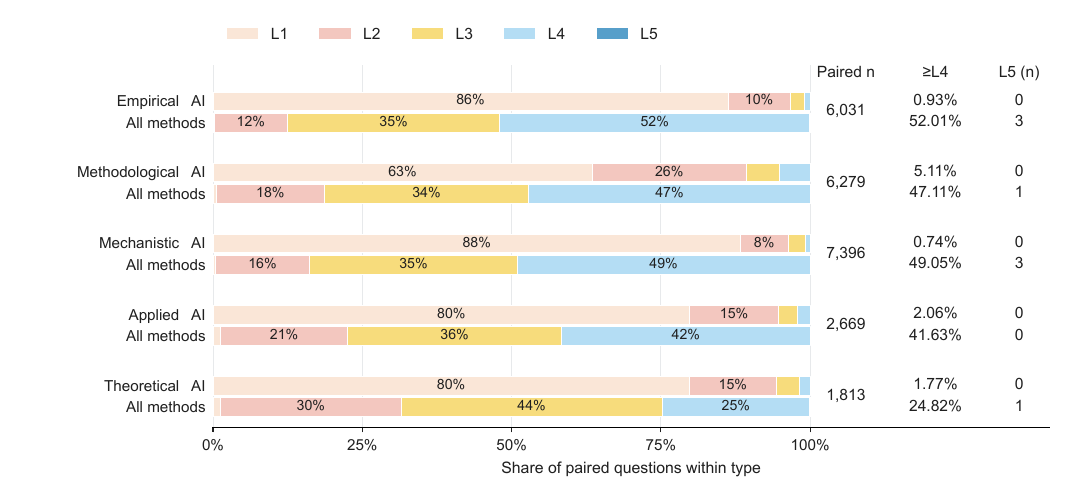}{fig:progress}{%
\textbf{Fig.~\thefigure. Prior research progress achieved through AI methods and all scientific methods across five types of scientific questions.} Of the 24,349 records, 24,277 had valid question type labels, 70 had missing labels, and 2 had invalid labels. The figure includes 24,188 records with valid type labels and both progress ratings verifiable. The two horizontal bars for each question type use the same denominator, with the upper bar representing AI methods and the lower bar representing all scientific methods, including AI. Bar segments are labeled for progress levels accounting for at least 7\%, and the right-hand side lists the paired record count, the proportion reaching L4--L5, and the number of L5 records for each question type. For AI methods, L3 and L5 represent active frontier research and solved problems with solutions that have attained benchmark status in the field, respectively; for all scientific methods, L3 and L5 represent partial progress and broad resolution, respectively. Definitions of all progress levels are provided in \ref{s1.4-review-of-research-progress-achieved-through-ai-and-all-scientific-methods}.
}

\subsection{Research routes, candidate screening, and potential contribution annotation}\label{s1.5-research-routes-candidate-screening-and-potential-contribution-annotation}

The Research Planning Agent uses task-specific evidence, research conditions, and prior AI progress to assign one of five recommended research routes (Fig.~\panelref{fig:readiness}{D}). These are direct model research, establishing missing research conditions first, AI assistance with the research process, insufficient evidence to assign a research route, and no substantive role for AI at present. Proposed research plans and readiness classes are recorded separately. We counted the plans that prioritized establishing missing research conditions within each readiness class. These accounted for 527 of 617 class A records and 4,710 of 5,025 class B records, or 92.8\% (5,237 of 5,642) of all records meeting the readiness threshold. The planning prompts require verifiable outputs and acceptance criteria for the initial milestone (\ref{prompt-5}). For plans that prioritize establishing missing research conditions, the first recommended action falls into one of 13 prespecified categories, 11 of which occurred (Fig.~\ref{fig:first-actions}). Fig.~\panelref{fig:readiness}{E} shows the five most frequent categories individually and groups the remaining six as “Other first actions.”

Among records with paired ratings, 5,261 belonged to readiness class A or B and had prior AI progress at L1--L3. Of these, 2,481 had overall scientific progress at L4--L5 (47.16\%), and 2,780 met the joint candidate criteria. Restricting the prior AI progress criterion to L1--L2 retained 2,472 records. Within-field candidate proportions use the number of records with paired ratings in the corresponding field as the denominator.

The 2,780 candidate records define the scope of the potential contribution assessment. Using the literature associated with each question, GPT sol-series models \cite{openaiapimodels} identify the remaining scientific target and assess whether the available data or means of validation support a proposed AI output that could advance it. We excluded 157 candidates from the contribution analysis: 153 because of safety or scope restrictions (including 33 without individual judgments after batch processing stopped), three because the question was incomplete, and one because the contribution judgment could not be verified. Of the remaining 2,623 assessable records, 1,550 were classified as having insufficient supporting evidence. All 1,550 records met the AI readiness threshold and showed limited overall scientific progress. They therefore remain candidates for AI research. For these questions, the available literature was insufficient to establish which remaining scientific target the proposed AI output could advance.

A direct contribution would address the remaining scientific target in full. A partial contribution would address one of its subgoals. Figure~\panelref{fig:targets}{C} groups the literature-supported proposals into six categories by primary output, assigning each proposal to one category. The denominator for each percentage is the 1,073 literature-supported proposals. Section~\ref{prompt-6} defines the output categories and annotation criteria.

\subsection{Blinded assessments by domain researchers}\label{s1.6-blinded-assessments-by-domain-researchers}

We selected Earth science and neuroscience for the two blinded assessments because our academic collaborations in both fields enabled us to recruit doctoral students with relevant research experience. For each assessment, two doctoral students in each field independently reviewed questions in their field. The reviewers contributed their assessments as research collaborators and were aware that the findings would be published and that de-identified assessment data would be made publicly available.

\subsubsection*{\texorpdfstring{Agreement with domain reviewers on AI research readiness (Fig.~\panelref{fig:readiness}{C})}{Agreement with domain reviewers on AI research readiness (Fig.~\getrefnumber{fig:readiness}C)}}

This assessment used a single round of scoring. We sampled 24 questions in Earth science and 24 in neuroscience, stratifying by field and system-assigned readiness class (A--D). In each field, the two reviewers independently scored the same 12 questions that the system classified as meeting the threshold (A/B) and 12 that it classified as falling below it (C/D). Blinded to the system's scores, they used each question and its accompanying literature to rate search space size, objective clarity, feedback availability, potential AI advantage, and evidence quality on a scale of 1 to 5. After the reviews were returned, we applied the rules in table~\ref{tab:readiness-classes} to each set of five scores to obtain a readiness class.

Each question contributed two system--reviewer comparisons, one per reviewer, and one comparison between the two independent reviewers. Overall judgments agreed if both classified the question as meeting the readiness threshold (class A or B) or both classified it as falling short (class C or D). For each of the five dimensions, scores agreed if both fell in the same range (1--2 or 3--5).

Figure~\panelref{fig:readiness}{C} shows unweighted results for the 48 sampled questions. At the overall threshold, the system agreed with reviewers in 75 of 96 comparisons (78.1\%), similar to agreement between the two reviewers (35 of 48 questions, 72.9\%). Assigning every question to C/D agreed with reviewers in 55 of 96 comparisons (57.3\%). Randomly reassigning system judgments among questions within each field gave an expected agreement of 50.0\%. These results support using the system for an initial readiness screen in these two fields. On each of the five individual dimensions, reviewers agreed more often with each other than with the system (table~\ref{tab:readiness-agreement}).

\begin{table}[!htp]
\small\singlespacing\centering
\caption{\textbf{Agreement on the overall readiness threshold and the five assessment dimensions.} Values are counts of agreements out of all comparisons, with unweighted percentages in parentheses. Each question contributed two system--reviewer comparisons and one comparison between reviewers. For the weighted estimate, we obtained the 95\% interval by resampling whole questions with replacement within field and system-assigned readiness class, keeping both reviews of each question together.}\label{tab:readiness-agreement}
\begin{tabular}{@{}p{.35\linewidth}@{\hspace{.02\linewidth}}>{\raggedleft\arraybackslash}p{.29\linewidth}@{\hspace{.02\linewidth}}>{\raggedleft\arraybackslash}p{.32\linewidth}@{}}
\toprule
Measure & System--reviewer agreement & Agreement between reviewers \\
\midrule
\textbf{Overall readiness (A/B vs. C/D)} & \textbf{75/96 (78.1\%)} & \textbf{35/48 (72.9\%)} \\
Search space size & 81/96 (84.4\%) & 47/48 (97.9\%) \\
Objective clarity & 70/96 (72.9\%) & 42/48 (87.5\%) \\
Feedback availability & 76/96 (79.2\%) & 42/48 (87.5\%) \\
Potential AI advantage & 68/96 (70.8\%) & 40/48 (83.3\%) \\
Evidence quality & 77/96 (80.2\%) & 39/48 (81.2\%) \\
\bottomrule
\end{tabular}
\end{table}

The prespecified primary estimate was agreement between the system and a reviewer on whether a question met the threshold, averaged over all 195 eligible questions in the two fields. We calculated agreement within each field and system-assigned readiness class, then weighted each stratum by its share of the 195 questions. The resulting estimate was 80.8\% (95\% interval, 71.2\% to 89.8\%).

\FloatBarrier
\subsubsection*{\texorpdfstring{Domain reviewers’ recommendations on targets for pilot validation (Fig.~\panelref{fig:targets}{D})}{Domain reviewers’ recommendations on targets for pilot validation (Fig.~\getrefnumber{fig:targets}D)}}\label{blinded-assessment-of-scientific-questions-fig.-3d}

This assessment examined the research conditions for the remaining scientific targets. The readiness rating of the original question was retained as background information.

\textbf{Question selection and grouping.} The screened and control groups each comprised 18 questions, nine in Earth science and nine in neuroscience. We selected the questions without matching them across groups. The original questions in both groups belonged to readiness class A or B and had prior AI progress at L1--L3. The 18 questions in the screened group were drawn from the literature-supported proposals in Fig.~\panelref{fig:targets}{C}, with overall scientific progress of the original questions at L1--L3. All 18 questions in the control group had overall scientific progress of the original questions at L4; 4 were drawn from the original contribution annotation sample, and materials for the remaining 14 were prepared using existing research plans from the larger question repository. We used the same rules for both groups to select supporting evidence, define the remaining scientific target, and describe the proposed AI output and how it could be tested.

\textbf{Assessors and blinding.} The Earth science questions concerned hydrology, hydrometeorology, or hydrological remote sensing, whereas the neuroscience questions concerned human brain neuroimaging and cognitive or behavioral research. Each assessor independently evaluated all 18 questions in their field, with group assignments visible only to the study coordinator. Each block of six questions contained three questions from each group, and the two assessors within each field completed the questions in reverse orders. Assessors confirmed their eligibility for each question and recused themselves according to the protocol when a question fell outside their expertise or involved a direct conflict of interest.

\textbf{Two rounds of assessment.} Assessments were based on publicly available evidence as of September 4, 2026. In the first round, assessors received the remaining scientific targets, existing research, and references and were asked to judge the extent to which each target had already been addressed and what additional understanding further research might provide. After submitting their first-round responses to all 18 questions, each assessor received the proposed AI outputs, information on data and potential resources, and validation methods for the same questions. The second round assumed that one researcher would work for four weeks using resources typically available in the field, with the time required to obtain data, secure permissions, and verify results included in the budget. Assessors judged whether the proposed output could directly address the target and whether verifiable preliminary results could be obtained within four weeks. They then selected one of four options---"recommend immediate initiation," "proceed after establishing missing conditions," "do not recommend prioritizing investment," or "insufficient information to make a judgment"---and explained their reasoning in 1--3 sentences. All 36 questions were assessed in both rounds by two assessors from the corresponding field, yielding 72 question-level judgments per round.

\textbf{Outcomes and statistical analysis.} The question was the unit of analysis (18 per group). For each outcome, we counted a question only if both reviewers independently met the corresponding criterion. The table gives the original proportions and the screened-minus-control difference.

\begin{table}[!tp]
\small\singlespacing\centering
\caption*{\textbf{Blinded assessments of research targets in the screened and control groups.} Each group contained 18 questions. Differences are the screened proportion minus the control proportion, in percentage points.}
\begin{tabular}{@{}
  >{\raggedright\arraybackslash}p{(\linewidth - 8\tabcolsep) * \real{0.1800}}
  >{\raggedright\arraybackslash}p{(\linewidth - 8\tabcolsep) * \real{0.3400}}
  >{\raggedleft\arraybackslash}p{(\linewidth - 8\tabcolsep) * \real{0.1500}}
  >{\raggedleft\arraybackslash}p{(\linewidth - 8\tabcolsep) * \real{0.1500}}
  >{\raggedleft\arraybackslash}p{(\linewidth - 8\tabcolsep) * \real{0.1800}}@{}}
\toprule
\begin{minipage}[b]{\linewidth}\raggedright
Outcome
\end{minipage} & \begin{minipage}[b]{\linewidth}\raggedright
Criterion to be met independently by both assessors for the same question
\end{minipage} & \begin{minipage}[b]{\linewidth}\raggedleft
Screened group
\end{minipage} & \begin{minipage}[b]{\linewidth}\raggedleft
Control group
\end{minipage} & \begin{minipage}[b]{\linewidth}\raggedleft
Difference (percentage points)
\end{minipage} \\
\midrule\noalign{}
Immediate initiation (primary outcome) & Recommend that one researcher immediately initiate a four-week pilot study & 4/18 & 1/18 & +16.67 \\
Worth pursuing further & Each selects immediate initiation or proceeding after establishing missing conditions; different selections are permitted & 16/18 & 14/18 & +11.11 \\
Not a priority for investment & Explicitly select the option not recommending prioritization of investment & 1/18 & 2/18 & -5.56 \\
Verifiable within four weeks & Judge that preliminary results can be obtained and independently verified within four weeks under the specified conditions & 5/18 & 3/18 & +11.11 \\
Output directly addresses the target & Judge that the proposed AI output can directly address the remaining scientific target of the question & 13/18 & 9/18 & +22.22 \\
\bottomrule
\end{tabular}
\end{table}

\textbf{Direction of the five outcomes.} We used a post hoc, exploratory, one-sided exact permutation test stratified by field to assess whether differences consistently favored the screened group. The statistic \(T\) counted the outcomes that strictly favored that group. A lower proportion of questions for which both reviewers explicitly recommended against giving the question priority was favorable. For the other four outcomes, a higher proportion was favorable. A tie did not contribute to the count. Under the null hypothesis that group labels were exchangeable within fields, we permuted labels for whole questions, retaining 9 questions per group in each field and preserving the dependence among the five judgments on the same question \cite{winkler2014permutation}. We enumerated all assignments across the two fields. The \emph{P} value was the proportion for which the statistic was at least as large as observed. All five differences favored the screened group (\(T=5\), one-sided \emph{P} = 0.035).

\subsection{Research planning comparisons and reference judgments}\label{s1.7-research-planning-comparisons-and-reference-judgments}

The research planning experiments separately examined the effects of task-specific evidence on complete research plan quality, research initiation decisions, and plan executability. The input conditions and their designations, E0--E3, are defined in table~\panelref{tab:planning-design}{a}, and the question sets and evaluation endpoints for each study are provided in table~\hyperref[tab:planning-outcomes]{\ref*{tab:planning-design}b}. The six generative models included Anthropic\textquotesingle s Claude Sonnet 5 \cite{anthropicModelCards}, Z.ai\textquotesingle s GLM-5.1 \cite{zai2026glm51}, OpenAI\textquotesingle s GPT-5.4 and GPT-5.6 luna \cite{openaiapimodels}, Moonshot AI\textquotesingle s Kimi K2.6 \cite{moonshot2026kimi26}, and the Qwen team\textquotesingle s Qwen3.6-27B \cite{qwen2026qwen3627b}. Each protocol fixed the input packages, output requirements, and condition assignments. The input intervention manipulated external task-specific evidence, while the pretrained knowledge of each generative model remained the same across conditions.

Human assessors contributed reference judgments and reviewed research plans as research collaborators. They were aware of the intended publication of the results and public release of de-identified assessment data.

\begin{table}[!hbp]
\small\singlespacing\centering
\caption{\textbf{Input conditions, question sets, endpoints, and sources of judgments for the research planning studies.} \textbf{a, Input conditions.} All four conditions included the scientific question. E1--E3 also included task evidence. For the comparison of complete plans, E2 organized the evidence by six research conditions. For the four-condition planning experiment, E2 used five evidence fields. Both generation templates appear in \ref{prompt-7}.}\label{tab:planning-design}
\begin{tabular}{@{}
  >{\raggedright\arraybackslash}p{(\linewidth - 4\tabcolsep) * \real{0.1200}}
  >{\raggedright\arraybackslash}p{(\linewidth - 4\tabcolsep) * \real{0.2900}}
  >{\raggedright\arraybackslash}p{(\linewidth - 4\tabcolsep) * \real{0.5900}}@{}}
\toprule
\begin{minipage}[b]{\linewidth}\raggedright
Identifier
\end{minipage} & \begin{minipage}[b]{\linewidth}\raggedright
Condition name
\end{minipage} & \begin{minipage}[b]{\linewidth}\raggedright
Information provided
\end{minipage} \\
\midrule\noalign{}
E0 & Question-only input & Only the statement of the question to be investigated. \\
E1 & Continuous text containing identical information & The same task-specific evidence as E2, presented as continuous text. \\
E2 & Task-matched structured evidence & In the four-condition experiment, the five fields cover the search space, objective or benchmark, feedback for learning or search, bottlenecks in existing methods, and sources and limitations of the evidence for the question. \\
E3 & Mismatched evidence from another question & An evidence package from another question family; the donor and current questions are matched by field, maturity category, and evidence length, but concern different specific tasks. \\
\bottomrule
\end{tabular}
\end{table}

E2--E0, E2--E1, and E2--E3 denote the paired differences between the task-matched structured evidence condition and the question-only, identical-information continuous-text, and mismatched evidence conditions, respectively, and are used to examine the effects of evidence content, presentation format, and task matching.

\begin{table}[!hbp]
\small\singlespacing\centering
\caption*{\textbf{Table~\ref{tab:planning-design}b. Question sets and evaluation endpoints.} Higher values are preferable for preference scores, balanced accuracy, executability, and F1, whereas lower values are preferable for binary Brier loss. Assessment procedures and units of inference are described in this section.}\phantomsection\label{tab:planning-outcomes}
\begin{tabular}{@{}
  >{\raggedright\arraybackslash}p{(\linewidth - 4\tabcolsep) * \real{0.2600}}
  >{\raggedright\arraybackslash}p{(\linewidth - 4\tabcolsep) * \real{0.2100}}
  >{\raggedright\arraybackslash}p{(\linewidth - 4\tabcolsep) * \real{0.5300}}@{}}
\toprule
\begin{minipage}[b]{\linewidth}\raggedright
Question set
\end{minipage} & \begin{minipage}[b]{\linewidth}\raggedright
Plans or plan pairs
\end{minipage} & \begin{minipage}[b]{\linewidth}\raggedright
Endpoints and sources of judgments
\end{minipage} \\
\midrule\noalign{}
119 reused questions & 714 E0/E2 plan pairs & Scientific feasibility and research initiation actionability; 362 pairs received expert-assisted judgments, with agreement rates of 90.3\% and 95.0\% for the two outcomes, respectively; the remaining 352 pairs used consensus judgments from the two model assessors. \\
71 questions with definitive reference judgments & Six models per condition & An independent assessor evaluated six conditions to establish the reference decision. We used balanced accuracy for the three-way decision and binary Brier loss for the model's reported confidence in its choice. \\
72 question families & 1,728 plans; 3,456 ratings & Executability under E0/E1/E2/E3, used to distinguish the effects of evidence content and format; scored by two fixed model assessors. \\
71 questions with definitive reference judgments & 1,278 diagnoses & Instance-level F1 for missing conditions and priority bottlenecks under E0/E2/E3; subsequent focused diagnostic assessment based on the same human reference judgments. \\
60 nonoverlapping questions & 360 E0/E2 plan pairs & Retrospective comparison using known successful cases; all judgments were made by humans, and the confidence interval for the endpoint after recall screening included zero. \\
\bottomrule
\end{tabular}
\end{table}

\textbf{Complete research plan quality and expert-assisted review.} This experiment compared E0 and E2 plans from six generative models across 120 reused questions. Because of the service provider\textquotesingle s content restrictions, Claude Sonnet 5 failed to generate an E0 plan for one biological design question. Under the prespecified common-sample rule, this question was excluded across all models and conditions before assessment results and between-condition differences were examined. The analysis included 119 questions, 1,428 plans, and 714 paired comparisons, with scientific feasibility as the primary endpoint and research initiation actionability as the secondary endpoint (Fig.~\panelref{fig:planning}{A}).

Two fixed model assessors, Claude Opus 4.8 and Claude Opus 5 \cite{anthropicModelCards}, had access to task-matched evidence and compared anonymized plans in opposite presentation orders. One expert reviewed all 244 plan pairs for which the two assessors disagreed on either endpoint, along with 118 pairs with agreement selected through stratified sampling before human assessment. The expert could inspect the models\textquotesingle{} judgments, rationales, and decisive excerpts and revise the prefilled judgments. Input conditions, generative model identities, and publication identities were concealed. Each judgment required choosing one plan or declaring a tie, explaining the rationale, and quoting original sentences from both plans. Instructions for model-based assessment of anonymized plans are provided in \ref{prompt-8}. Expert judgments were used for the 362 reviewed plan pairs, whereas the remaining 352 pairs retained the consensus judgments of the two model assessors (Fig.~\panelref{fig:planning}{D}).

Review agreement measures the extent to which the expert judgments agree with the initial model assessment results, which were obtained by aggregating model scores to determine the preferred plan or a tie. Before calculation, anonymized plans were mapped back to their respective input conditions, and Cohen\textquotesingle s \(\kappa\) was used to measure agreement beyond that expected by chance \cite{cohen1960}. Agreement was 327/362 (90.3\%; \(\kappa=0.743\)) for scientific feasibility and 344/362 (95.0\%; \(\kappa=0.915\)) for actionability. Among the 118 agreement pairs, the expert overturned zero and one judgments for the respective endpoints, corresponding to overturn rates of 0\% and 0.85\%. Both endpoints met the prespecified review criteria: an agreement rate of at least 70\%, \(\kappa\geq0.40\), and an overturn rate of no more than 20\% among agreement pairs.

Plan preference is defined as \((W-L)/N\), where \(W\) and \(L\) denote the numbers of wins and losses for E2, respectively, and \(N\) includes ties. Confidence intervals were obtained using a model/question-stratified bootstrap \cite{efron1979bootstrap} with 10,000 resamples and a random seed of 20260809. The subsets of 42, 41, and 36 questions classified as ready for direct methodological research, requiring missing research conditions to be established first, and having insufficient evidence, respectively, were used only for post hoc descriptive breakdowns (Fig.~\panelref{fig:planning-diagnostics}{A}). This reused question set was used for post-development plan comparisons.

\textbf{Research initiation decisions and human reference judgments.} Each plan assigned the question to one of three categories. It recommended proceeding directly to methodological research, recommended establishing missing research conditions first, or judged the evidence insufficient for a decision. One unassisted human assessor evaluated the conditions for initiating research on 72 questions. For one question, insufficient evidence precluded assignment of a definitive reference label. This question was excluded before effect estimation, and the accuracy analysis in Fig.~\panelref{fig:planning}{B} included the remaining 71 questions.

The planning-specific rubric evaluates six research initiation conditions, with the following requirements for a rating of "sufficient": feedback resources are accessible, task-matched, and sufficient in scale; objectives or benchmarks explicitly specify inputs and outputs, computable metrics, scientific targets, success criteria, and evaluation protocols; candidates, intervention variables, or methodological choices within the search space are actionable and constrained; evidence-supported limitations of existing methods are specific to strong methods and their failure modes; validation pathways include data splits that prevent information leakage, external, temporal, or entity-level separation, or experimental validation; and evidence quality is sufficient to support these judgments, with direct, relevant, adequate, and verifiable sources. Each condition is labeled "missing," "partially supported," "sufficient," or "undetermined." Partial support indicates that a condition exists but has insufficient coverage, quality, accessibility, or definition; missing indicates that executable work cannot currently be designed on that basis; undetermined indicates that the condition cannot be assessed even after retrieval has been completed.

The human annotation protocol retains A--D as intermediate categories for determining research initiation decisions. Their rules are based on the six conditions described above and are applied separately from the five-dimensional AI readiness classification in Table~\ref{tab:readiness-classes}:

\begin{itemize}
\tightlist
\item
  \textbf{A:} No missing conditions, at most one partially supported condition, and sufficient feedback resources, objectives or benchmarks, and validation pathways.
\item
  \textbf{B:} No missing conditions, but two to three partially supported conditions, or a single partially supported condition among feedback resources, objectives or benchmarks, and validation pathways.
\item
  \textbf{C:} One missing condition that can be addressed within a single stage of establishing research conditions, or at least four partially supported conditions.
\item
  \textbf{D:} At least two missing conditions, inability to establish a complete workflow encompassing inputs, objectives, feedback, and validation, or gaps that cannot be addressed within a single stage of establishing research conditions.
\end{itemize}

The protocol maps A to "proceed directly to methodological research," C to "prioritize establishing missing research conditions," and D to "insufficient evidence"; B permits either of the first two initiation decisions. Deviations from these rules require documentation of the reasons for the exception and adjudication. When evidence is insufficient to complete the classification or any condition remains undetermined, the intermediate classification is recorded as "undetermined" rather than being forcibly assigned to A--D. Cases without a definitive reference label are recorded separately from initiation decisions classified as "insufficient evidence." Both Fig.~\panelref{fig:planning}{B} and Fig.~\panelref{fig:planning-diagnostics}{A} report results using the three initiation decision categories.

Balanced accuracy was the unweighted mean of recall across the three decisions. For each question, the model selected one decision and reported a single confidence value \(c\in[0,1]\). We treated \(c\) as the probability that the decision would match the human reference.

For each model and input condition, the binary Brier loss \cite{brier1950} was the mean of \((c-y)^2\) over the 71 questions, where \(y=1\) for a match and \(y=0\) otherwise.

E2--E0 and E2--E3 were the two primary comparisons. We calculated the reduction in loss by subtracting the E2 loss from the loss under E0 or E3. Following the original protocol, we used model- and question-stratified bootstrapping and an exact two-sided sign test of effect directions across the six models. Holm correction was applied to the two comparisons within each metric \cite{holm1979}. The stratified intervals and six-model tests represent different approaches to summarizing uncertainty.

\textbf{Evidence matching and presentation format.} The executability experiment used 72 question families from 11 fields. Families were stratified using the six research initiation conditions of the planning evaluation. An independent model reviewed the assignments, and each of the four strata (A through D) contributed 18 families. All six generative models produced plans for every question under the four conditions E0, E1, E2, and E3, yielding 1,728 plans. Scoring did not depend on human reference labels for research initiation decisions; therefore, the question for which no definitive label could be established in the human reference analysis was retained, and all 72 question families were used (Fig.~\panelref{fig:planning}{C}).

GPT-5.5 \cite{openaiapimodels} and Claude Opus 4.7 \cite{anthropicModelCards} each assessed the executability of every plan, providing 3,456 ratings in total. Neither model generated plans for this experiment. Condition labels and source information were concealed during assessment. The executability rubric covered eight items, including inputs and outputs, feedback, objectives, baselines, evaluation splits, resources, falsification or failure criteria, and the absence of fabricated dependencies. Each item received a score of 0, 1, or 2. The total score was divided by 16 and then averaged across the two assessors. This metric measures the specificity of the initial experimental plan. Model instructions for scoring the eight executability items and diagnosing the six research initiation conditions in the subsequent analysis are provided in \ref{prompt-8}. The analysis first calculated question-paired differences within each model, followed by model- and question-stratified bootstrapping and an exact sign test across the six models. Holm correction was applied to the three comparisons E2--E0, E2--E1, and E2--E3 \cite{holm1979}, yielding adjusted P values of 0.09375, 0.21875, and 0.09375, respectively. The stratified intervals describe effect variation under model and question resampling, whereas the exact test uses the directions of effects across the six models as its units of analysis.

GPT-5.6 sol \cite{openaiapimodels} additionally reviewed 1,133 records on which the two assessors disagreed and 149 records with agreement selected through stratified sampling. Human reference checks and this additional review were used together to assess the reliability of model judgments. Previous controlled studies have identified potential position and verbosity biases in model-based assessment \cite{zheng2023}. Model scores, expert-assisted assessments, and unassisted human reference judgments are therefore reported separately.

\textbf{Subsequent focused diagnostic assessment.} After the earlier readiness comparison failed to meet the criteria for support, we fixed the focused diagnostic protocol before estimating effects on the new endpoints. This experiment reused the 71 questions with definitive human reference judgments, six generative models, and three conditions, E0/E2/E3, yielding 1,278 outputs. Instance-level F1 for missing conditions was the primary endpoint, while instance-level F1 for priority bottlenecks and macro-averaged F1 for condition status were secondary endpoints. Instance-level F1 compares the predicted set \(P\) and reference set \(R\) for the same question and is defined as \(2|P\cap R|/(|P|+|R|)\), taking a value of 1 when both sets are empty. Macro-averaged F1 for condition status is calculated by first averaging equally across the three status categories for each research initiation condition and then averaging equally across the six conditions. Its two-comparison multiplicity correction family was kept separate from that of the plan executability experiment. The results were used to identify specific aspects of research initiation judgments supported by evidence (Fig.~\panelref{fig:planning-diagnostics}{B, C}).

\textbf{Retrospective comparison of known successful cases.} A separate, nonoverlapping set of 60 questions from known successful cases was evaluated using the same six generative models, yielding 720 plans and 360 pairwise comparisons. Because agreement between model assessors was insufficient, the protocol required switching to human adjudication of all plan pairs with access to the evidence. The protocol used Cohen\textquotesingle s \(\kappa\) \cite{cohen1960} and required \(\kappa\geq0.60\) between model assessments and human judgments, with an overturn rate no greater than 20\%. Records with closed-book recall scores of 2 or below included no recall, general domain knowledge, or nonspecific overlap. Scores of 3 and 4 indicated vague recall and nearly exact recall, respectively. The sensitivity analysis retained the subset with recall scores of 2 or below to examine the influence of observable recall on plan preference. Instructions for anonymized comparisons and closed-book recall are provided in \ref{prompt-9}, and the subset analysis results are presented in \ref{s2.1-supplementary-analyses-of-research-planning}.

\subsection{Grouped evaluation of micropile foundations}\label{s1.8-grouped-evaluation-of-micropile-foundations}

\textbf{Task and data.} The task uses dimensionless pile/raft geometry, soil descriptors, and settlement as inputs to predict dimensionless load \(q/c_u\), thereby obtaining complete load--settlement curves. The data were reconstructed from supplementary tables in publicly available \href{https://doi.org/10.1038/s41598-026-54119-6}{Gaussian process regression (GPR)} and \href{https://doi.org/10.3390/geosciences15040120}{evolutionary polynomial regression (EPR)} studies \cite{micropile_epr2025,micropile_gpr2026}. After reconciling and deduplicating overlapping tables, four single-pile controls were excluded from the 57 curves and 528 observations, leaving 53 curves and 487 observations from three development test batches. The inputs retain the original source column names \(d/B\), \(L/B\), pile count \(n\), \(S/B\), \(K_s\), \(t/B\), and settlement \(s_e/B\); \(B\) denotes raft width, \(d\) pile diameter, \(L\) pile length, \(S\) pile spacing, \(t\) raft thickness, and \(s_e\) settlement. The source coefficient \(K_s\) was retained at its original value. The primary endpoint was forward load prediction; the potentially multivalued inverse relationship was used to check the source protocol.

\textbf{Method and comparators.} LocalTrust uses the published empirical relationship derived through EPR-MOGA as its analytical foundation (Eq. 8 in reference \cite{micropile_epr2025}), retaining its fixed coefficients and projecting the outputs onto nonnegative, monotonic load--settlement curves. CatBoost was used to fit residuals of the analytical predictions \cite{dorogush2018}, with the same projection applied after correction. The residual model used 700 iterations and a learning rate of 0.03, with a depth of 3 or 5 and a leaf-node regularization parameter of 1 or 10 selected within the training folds. The training weight for each observation was inversely proportional to the product of the number of points in its curve and the squared target range, with weights normalized to a mean of 1.

LocalTrust selects its prediction pathway according to the degree of support for residual correction in the training data. Four inner grouped folds generate out-of-fold gains for the training curves, defined as the analytical model NRMSE minus the residual model NRMSE. The six settlement-independent descriptors are scaled using the training medians and interquartile ranges, with nonpositive interquartile ranges replaced by 1. Residual correction is applied to a target curve only when all of the following conditions are satisfied: the distance to the nearest training curve does not exceed the 95th percentile of training nearest-neighbor distances; at least four of the five nearest training curves have positive out-of-fold gains; and the mean gain across these five curves is positive. Otherwise, the fixed analytical curve is returned. All points within the same curve follow the same prediction pathway.

In the curve-grouped evaluation, XGBoost \cite{chen2016xgboost} had the lowest error among the 13 baseline model families. We compared LocalTrust with XGBoost, the fixed EPR equation alone, and the ungated EPR-plus-residual model using the same five repetitions of grouped cross-validation. Previous work \cite{micropile_xgb2025} motivated the choice of XGBoost for this task. To assess the contributions of residual correction and gating, we used the same EPR coefficients and the same projection onto nonnegative, monotonic curves in all three EPR-based methods.

The database used to develop the EPR equation contained 458 observations \cite{micropile_epr2025}. We matched all 28 curves in table A2 and all 9 in table A3 of that study to records in the GPR study \cite{micropile_gpr2026} by experimental source and geometry. We counted each curve once. Although we excluded each test curve when fitting the residual model for that fold, some of its observations may have contributed to the original fit of the EPR equation. The grouped evaluation therefore estimates the benefit of residual correction given the published equation. Assessing performance on configurations unseen at both fitting stages requires independent data.

\textbf{Data splitting and fitting.} The outer evaluation used fivefold splitting by complete curves, stratified by source. In each repetition, curve identifiers were shuffled within each source, and each curve appeared in a test fold exactly once. Inner model selection used up to four curve-grouped folds exclusively within the outer training set. Splits preserved complete physical units to account for within-curve measurement dependence \cite{roberts2017} and separate model selection from outer evaluation \cite{cawley2010}. Missing-value imputation, scaling, parameter selection, residual fitting, support estimation, and prediction pathway selection were all performed within the outer training folds. Source labels, test targets, and test results were not used as model inputs, limiting data leakage \cite{kapoor2023}. Five random seeds, 20260716--20260720, controlled stratified splitting and model fitting, and held-out predictions were required for every eligible curve.

\textbf{Evaluation and inference.} For each curve, RMSE was first calculated and then divided by the observed target range, followed by equal-weight averaging across curves:

\[
\mathrm{NRMSE}_{\rm macro}=\frac{1}{C}\sum_{c=1}^{C}
\frac{\sqrt{n_c^{-1}\sum_{j=1}^{n_c}(\widehat y_{cj}-y_{cj})^2}}
{\max_j y_{cj}-\min_j y_{cj}}.\tag{S1}
\]

The target ranges of test curves were used for evaluation normalization, whereas training weights used the target ranges of the corresponding training curves; this metric requires a positive target range for each curve. Before paired inference, curve-level errors were averaged across the five repetitions of data splitting and model fitting. The original task analysis used 200,000 repetitions each for the curve-paired bootstrap and the two-sided sign-flip test, and reported win/loss counts and physical output checks. Statistical tests for Fig.~\ref{fig:execution} are described in \ref{s1.12-statistical-reporting-and-scope-of-comparisons}.

Repeated random seeds correspond to the same physical curves, and curve-level inference is conditional on the current sources. Leave-one-source-out tests and the independent Han--Ye field curve \cite{han2006} were used to evaluate transfer performance. Method development followed an earlier failure of cross-source transfer, so the final grouped results constitute post-development comparative evidence. Component contributions and transfer results are presented in \ref{s2.2-mechanisms-robustness-and-transfer-limitations-of-the-research-execution-cases}.

\subsection{Grouped evaluation of salt caverns}\label{s1.9-grouped-evaluation-of-salt-caverns}

\textbf{Task and data.} The task predicts maximum displacement and volume reduction in salt caverns from 15 geometric, material, and operational descriptors. We used the 419 publicly available records and the HOA ensemble method reported by Wang and colleagues \cite{wang2026salt}. The data tables and implementation are available in the \href{https://github.com/WangMeng0734/Stability-Prediction-of-Energy-Storage-Salt-Caverns}{authors\textquotesingle{} repository}. The source study divided the data into 335 training records and 84 test records. An examination of input similarity revealed that 81 of the 84 test records were nearly identical to training records. We therefore linked records with identical values for 14 of the 15 inputs into groups, forming 85 connected components that served as the units for grouped evaluation.

\textbf{Method and comparators.} We developed Physics-ExtraTrees based on extremely randomized trees \cite{geurts2006extratrees}, augmenting the original inputs with 12 deterministic descriptors representing pressure relative to overburden stress, time-dependent creep, elastic properties, strength, and salt cavern geometry, and using 600 trees for prediction. The HOA comparator retained the population size of 120 and 200 iterations specified in the publicly available hiking optimization algorithm \cite{wang2026salt}. Including initialization, each optimization task involved 24,120 objective function evaluations.

Nested HOA optimization comprised 90 tasks spanning three base learners---LightGBM \cite{ke2017lightgbm}, XGBoost \cite{chen2016xgboost}, and random forest \cite{breiman2001randomforests}---two prediction targets, five outer folds, and three random seeds. Their predictions were additionally combined through linear stacking. The optimizer mechanism and budget were consistent with the publicly available implementation, while the validation objective was changed to error under inner cross-validation grouped by connected component. Among these HOA methods evaluated under the same budget, HOA-LightGBM achieved the lowest grouped error and served as the primary comparator in Fig.~\panelref{fig:execution}{B}. A separately tuned random forest achieved a lower error and is reported as an additional comparator in Fig.~\panelref{fig:transfer}{C}.

\textbf{Data splitting and fitting.} The five outer folds maintained nonoverlapping connected components, and three random seeds were used to generate held-out predictions for every record. Inner grouped validation and parameter selection were restricted to the corresponding outer training sets.

\textbf{Evaluation and inference.} For each target, MAE was divided by the observed target range corresponding to all 419 held-out predictions, and the two normalized errors were then averaged with equal weights. Inference under the original task protocol used 5,000 connected-component bootstrap resamples and 20,000 one-sided connected-component sign flips, based on paired records retained from the repeated-seed analysis. The absolute reduction relative to HOA-LightGBM was 0.01690 (95\% CI, 0.00785--0.02655; original protocol \(P=0.000100\)); the reduction relative to the separately tuned random forest was 0.01430 (0.00260--0.02717; original protocol \(P=0.00525\)). Statistical tests for Fig.~\ref{fig:execution} are described in \ref{s1.12-statistical-reporting-and-scope-of-comparisons}.

To assess transfer across the 25 source studies, we used five-fold cross-validation, keeping all records from each study in the same fold. In each round, we trained on four folds and evaluated predictions on the remaining fold. The normalized mean absolute errors were 0.09502 for Physics-ExtraTrees and 0.10366 for random forest. The 95\% confidence interval for the error reduction was \(-0.00736\) to 0.02532 (original protocol \(P=0.16894\)). This cross-source transfer result informed subsequent development and is reported separately as a diagnostic check.

\subsection{Site-grouped evaluation of river bedload transport}\label{s1.10-site-grouped-evaluation-of-river-bedload-transport}

\textbf{Task and data.} This experiment used 8,117 observations from 134 river sites in the \href{https://doi.org/10.5281/zenodo.7641313}{bedload dataset} published by Hosseiny and colleagues \cite{hosseiny2023bedload,hosseiny2023bedloaddata} to predict bedload transport rates using seven measurements. These were discharge, flow width, bed slope, and the grain sizes \(D_{16}\), \(D_{50}\), \(D_{84}\), and \(D_{90}\). Both inputs and transport rates were transformed to base-10 logarithms, and the primary metric was log10 MAE with equal weighting across sites.

\textbf{Method and comparators.} The candidate method fits a monotonic histogram gradient boosting calibrator to ridge regression predictions, using absolute error as the loss function and equal site weights during training. The calibrator was trained exclusively on out-of-fold ridge regression predictions generated from three nested inner folds grouped by site. Inner validation compared 18 configurations that combined a leaf count (3, 5, or 9), a minimum sample count per leaf (30, 100, or 300), and a regularization parameter (0 or 1). The learning rate was fixed at 0.05, and the number of iterations was fixed at 200. Both calibration strength and subsequent discharge projection strength were fixed at 1. The discharge-ordered projection used only predictor variables and predicted values to impose a monotonicity constraint. Ridge regression, gradient boosting, and isotonic regression were all implemented using scikit-learn \cite{pedregosa2011scikit}.

The primary comparator was selected from six method families studied by Le and colleagues according to the lowest inner site-macro-averaged MAE: random forest, CatBoost, Extra Trees, gradient boosting, Bayesian ridge regression, and nearest neighbors \cite{le2024bedload}. Bayesian ridge regression was selected in all five outer folds. We defined hyperparameter tuning grids based on the source configurations and reimplemented these method families under the site-grouped protocol; the source study used random row-level splitting and particle swarm optimization. The extended comparison additionally included the publicly available Hosseiny neural network architecture, XGBoost, and ensemble variants, yielding 16 comparator entries in total. The candidate method had been fixed before this extended comparison.

\textbf{Data splitting and fitting.} The five outer folds maintained nonoverlapping sites and contained 27, 27, 27, 27, and 26 sites, respectively. Inner validation used four site-grouped folds. Missing-value imputation, scaling, and hyperparameter tuning were performed within the training folds. A split containing 27 sites had been examined during development of the candidate method and was included in the subsequent pooled fivefold analysis. The pooled results therefore describe post-development comparative out-of-fold performance on this set of sites.

\textbf{Evaluation and inference.} MAE was first calculated for each site and then averaged with equal weights across sites to prevent sites with more observations from dominating the metric. The original task analysis used 100,000 site-level bootstrap resamples and 100,000 two-sided sign flips. The absolute reduction relative to the comparator selected through inner validation was 0.02634 (95\% CI, 0.00683--0.04773; original protocol \(P=0.01169\)). Improvements were observed at 74 of the 134 sites (55.2\%) and in four of the five outer folds. The final comparison criteria for this experiment were a relative reduction exceeding 2\%, an interval excluding zero, two-sided \(P<0.05\), improvements in at least four folds, and improvements at more than half of the sites. The results met these criteria. The unified statistical tests for Fig.~\ref{fig:execution} used the same retained units; resampling settings and multiple-comparison corrections are described in \ref{s1.12-statistical-reporting-and-scope-of-comparisons}.

\subsection{Comparative evaluation of acoustic emission time-delay representations}\label{s1.11-comparative-evaluation-of-acoustic-emission-time-delay-representations}

\textbf{Task and data.} This experiment corresponds to Fig.~\panelref{fig:execution}{D} and examines whether the magnitude of centered arrival-time vectors contains information useful for region identification. The inputs are the four-channel arrival times provided by the data publishers, and the output is the region identity in the labeled reference library. We used \href{https://doi.org/10.17632/ndwr9vb53p.1}{version 1 of the public Type IV composite overwrapped pressure vessel dataset} \cite{BlahaData2025}, obtained from Hsu--Nielsen pencil-lead break tests on a single vessel. Excitation locations varied randomly within each labeled region, and events within a region represent observations at different locations. A0 was used only to verify data access and was excluded before scoring. The analysis retained all 4,427 mapped events from A1--A9, B0--B9, C0--C9, and D0--D9. Eligibility criteria, data splits, comparisons, and success criteria were fixed before accessing the numerical records for the remaining regions.

Verification before data inclusion covered the four original waveform record indices corresponding to each event, channel identifiers, whether arrival times were finite numerical values, and whether events were duplicated. Each published arrival time matched the \texttt{Time} of the original Vallen record to within \(\times 10^{-7}\) seconds, with channels ordered as 2, 4, 5, and 6. Acquisition records did not overlap between the reference and query sets. No identical single-channel or four-channel waveforms were found across the two sets, and all included events passed verification of their correspondence with the original records. Waveforms were used to verify these correspondences, whereas region identification directly used the published arrival times; physical first-arrival times require separate determination.

\textbf{Method and comparators.} The representation comparison takes the COMP/BIMA impact localization method proposed by Xiao et al. in 2025 as its research starting point \cite{Xiao2025}. That study multiplied RBF and cosine kernels to construct a composite kernel (COMP) and combined Gaussian process models using different kernels through Bayesian-inspired model averaging (BIMA). Its per-sample input normalization maps each time-delay vector \(\mathbf x\) to \(\mathbf x/\lVert\mathbf x\rVert_2\) (Eq. 21 in the original paper), aiming to mitigate the effects of variations in temperature and impact energy. Drawing on this normalization strategy, we constructed a unit-direction comparator from centered four-channel arrival times and used the same nearest-neighbor rule to isolate the effect of discarding magnitude.

For a four-channel arrival-time vector \(\mathbf a\in\mathbb R^4\), define

\[
\mathbf t=\mathbf a-\bar a\mathbf 1,\qquad
r=\lVert\mathbf t\rVert_2,\qquad
\mathbf u=\mathbf t/r.\tag{S2}
\]

All included events satisfy \(r>0\). Centering removes the common time origin while preserving interchannel arrival-time differences, whereas unit normalization additionally discards the norm \(r\). The magnitude \(r\) measures the size of the interchannel time differences. The centered distance between two events is

\[
\lVert\mathbf t_i-\mathbf t_j\rVert_2^2
=(r_i-r_j)^2+2r_i r_j(1-\mathbf u_i^{\mathsf T}\mathbf u_j).\tag{S3}
\]

The unit-direction distance retains only \(2(1-\mathbf u_i^{\mathsf T}\mathbf u_j)\), removing both radial differences and the magnitude-dependent weighting of angular differences. For centered four-channel vectors, the squared distance between vectors of the six pairwise arrival-time differences equals four times the squared distance between the centered vectors, yielding identical nearest-neighbor rankings.

The primary comparison uses the same Euclidean 1-nearest-neighbor rule with either the unit direction \(\mathbf u\) or the magnitude-preserving representation \(\mathbf t\) as input. Auxiliary comparisons include magnitude-only and magnitude-shuffled controls: the former uses \(|r_i-r_j|\), whereas the latter globally permutes the norms separately within the reference and query sets before multiplying them by the original unit direction of each event, with the random seed fixed at 2026102304. Magnitude shuffling preserves the marginal norm distributions of the reference and query sets and the directions of individual events, while disrupting the correspondence between norms and specific events. The nearest-neighbor tie tolerance is set to \(10^{-12}\) times the maximum distance from the query to all reference events; the query score is the proportion of tied nearest neighbors with the correct region label. All representations use identical records, label budgets, and retrieval rules.

\textbf{Data splitting and fitting.} Within each region, events were sorted by the median of their four-channel arrival times, with ties resolved by original row order. The first \(\lfloor N/2\rfloor\) events formed the reference library, and the remaining events formed the query set, yielding 2,206 reference events and 2,221 query events. The primary analysis used earlier events as references and later events as queries. The prespecified reverse-direction check used later events as references and earlier events as queries to examine whether the direction of the effect remained consistent after exchanging the reference and query sets. All 39 regions were represented in both sets, and all reference events used their region labels. The labeled events formed the reference library, and known-region retrieval was performed using the nearest-neighbor rule without fitting a parametric model.

\textbf{Evaluation and inference.} Query scores were first averaged within each region and then averaged with equal weights across the 39 regions. The sole primary effect was the forward-direction difference in macro-averaged accuracy, calculated as magnitude-preserving minus unit-direction accuracy. We performed 10,000 bootstrap resamples of the paired differences across the 39 regions \cite{efron1979bootstrap}, using a random seed of 2026102303 and the 2.5\% and 97.5\% quantiles to construct the interval, with the reference library held fixed throughout. The auxiliary AUC was calculated from the distance rankings of same-region and different-region reference events for each query, assigning half credit to ties, and subsequently aggregated with equal weights across regions.

The prespecified success criteria required all of the following: a primary gain of at least 5 percentage points with an interval lower bound greater than zero; a positive forward-direction AUC difference; a positive reverse-direction accuracy difference; an interval lower bound greater than zero for the gain of the magnitude-preserving representation over the magnitude-shuffled representation; successful implementation invariance checks; and one-sided \(P\leq0.01\) for the association between the magnitude-preserving representation and region labels. The association check permuted query labels in complete region blocks 999 times, leaving reference labels unchanged, using a random seed of 2026102305 and calculating the P value according to \((1+b)/1000\), where \(b\) is the number of permutations yielding a test statistic at least as large as the observed statistic \cite{phipson2010permutation}. Region-block permutation preserves the within-region grouping structure and tests the association between region labels and distance-based results.

Implementation checks covered common temporal shifts, common positive proportional scaling of all features, and consistency between chordal and angular distances for unit directions. The prespecified sensitivity analysis restricting interchannel arrival-time spans to no more than 2 ms retained the original reference/query split.

\textbf{Region-paired test.} Using the scores from the 39 regions, we calculated \(d_i=\mathrm{accuracy}_{\mathrm{preserved},i}-\mathrm{accuracy}_{\mathrm{unit},i}\), with the absolute value of the equally weighted regional mean as the test statistic \(T=|39^{-1}\sum_i d_i|\). The two-sided sign-flip test assigned positive or negative signs to each regional difference and compared \(|39^{-1}\sum_i s_i d_i|\geq T\), where \(s_i\in\{-1,+1\}\). All 39 differences were strictly positive, and only the all-positive and all-negative sign assignments attained the observed absolute mean. Therefore, the exact \(P=2/2^{39}=3.637978807\times10^{-12}\) was obtained without Monte Carlo sampling. Holm correction across five comparisons is described in \ref{s1.12-statistical-reporting-and-scope-of-comparisons}. The 2,221 query events were first aggregated into region-level scores, and paired inference was then performed at the region level.

Uncertainty in the primary effect is reported using the prespecified region-level bootstrap interval. The sign-flip test requires the joint distribution of paired regional differences under the null hypothesis to be invariant to region-wise sign flips \cite{winkler2014permutation}. All regions share the reference library, and the test does not explicitly model spatial dependence; inference is conditional on the current vessel, fixed reference library, and data split.

\subsection{Statistical reporting and scope of comparisons}\label{s1.12-statistical-reporting-and-scope-of-comparisons}

The blinded assessment in Fig.~\panelref{fig:targets}{D} uses questions as the units of analysis (\ref{s1.6-blinded-assessments-by-domain-researchers}). Research planning comparisons use questions or models, the micropile study uses curves, the salt cavern study uses connected components or data sources, the river study uses sites, and the acoustic emission study uses regions. Repeated fits, multiple outputs, and observations within the same group are aggregated within their respective units. Sample sizes and statistical units are provided in table~\ref{tab:analysis-units}. Confidence intervals for paired differences followed the task-specific protocols. All 95\% confidence intervals are unadjusted for multiple comparisons. Percentage improvements use the reference method designated for each comparison as the denominator. Comparator methods were reevaluated using common data, inputs, and splits, and their selection procedures are described in \ref{s1.8-grouped-evaluation-of-micropile-foundations}--\ref{s1.11-comparative-evaluation-of-acoustic-emission-time-delay-representations}.

For the method-specific intervals in Fig.~\ref{fig:execution}, we held predictions fixed and sampled evaluation units with replacement 20,000 times, drawing the same units for both methods in each replicate. The bounds are the 2.5th and 97.5th percentiles of the bootstrap distribution of each method's mean. In the salt-cavern analysis, each sampled connected component retained its original observation count as its weight.

The P values in Fig.~\ref{fig:execution} were obtained from a unified paired analysis conducted after completion of the evaluations. Two-sided sign-flip tests for the micropile, salt cavern, and river studies used 53 curves, 85 connected components, and 134 sites as their respective units, with 1,000,000 random sign assignments and P values calculated as \((1+b)/(1+1,000,000)\), where \(b\) is the number of random sign assignments yielding an absolute test statistic at least as large as the absolute observed statistic \cite{phipson2010permutation}; aggregation in the salt cavern study retained record-level weights. The acoustic emission study used an exact two-sided sign-flip test across 39 regions, with the method and conditions for inference described in \ref{s1.11-comparative-evaluation-of-acoustic-emission-time-delay-representations}. The original test directions and resampling settings for each task are provided in \ref{s1.8-grouped-evaluation-of-micropile-foundations}--\ref{s1.11-comparative-evaluation-of-acoustic-emission-time-delay-representations}.

The four comparisons shown in Fig.~\ref{fig:execution} belong to a single family of five comparisons, with P values adjusted using Holm correction across all five comparisons \cite{holm1979}. The adjusted P values in \hyperref[fig:execution]{A--D} are 0.00034, 0.00034, 0.02083, and \(1.818989404\times10^{-11}\), respectively, with \hyperref[fig:execution]{D} labeled as \(P<0.001\). Both the scope of correction across these five comparisons and the paired test for acoustic emission were determined after completion of the evaluations. Effect sizes, 95\% intervals, and success criteria for each task are reported according to the original protocols. The region-label permutation test for acoustic emission assesses the association between distances and region labels, whereas the paired sign-flip test compares the accuracy of the two representations.

\section{Supplementary Text}\label{s2-supplementary-text}

\subsection{Supplementary analyses of research planning}\label{s2.1-supplementary-analyses-of-research-planning}

This section provides supplementary results from the research planning experiments across different research starting points, models, and fields, and reports research initiation judgments and gap identification, extended model versions, and retrospective plan comparisons. Research starting points are reported using three initiation decision categories: proceeding directly to methodological research, prioritizing the establishment of missing research conditions, and insufficient evidence. Hereafter, E0, E1, E2, and E3 refer to question-only input, continuous text containing the same information as E2, task-matched structured evidence, and mismatched evidence from other questions, respectively (Table~\panelref{tab:planning-design}{a}). The question sets, evaluation endpoints, and reference judgments for each experiment are described in \ref{s1.7-research-planning-comparisons-and-reference-judgments} and Table~\hyperref[tab:planning-outcomes]{\ref*{tab:planning-design}b}.

\textbf{Complete research plan quality stratified by research starting point.} We performed a post hoc stratification of the 119 questions according to their reference research starting points. Of these questions, 42 were ready for direct methodological research, 41 required additional groundwork, and 36 had insufficient evidence. Preference scores for task-matched evidence were positive for scientific feasibility and positive or zero for research initiation actionability across all six models and all three starting-point categories (Fig.~\panelref{fig:planning-diagnostics}{A}). For every model, scientific feasibility preference scores were lower in the insufficient-evidence group than in the other two groups, indicating that the overall mean benefit varied by research starting point.

\sciencefigure{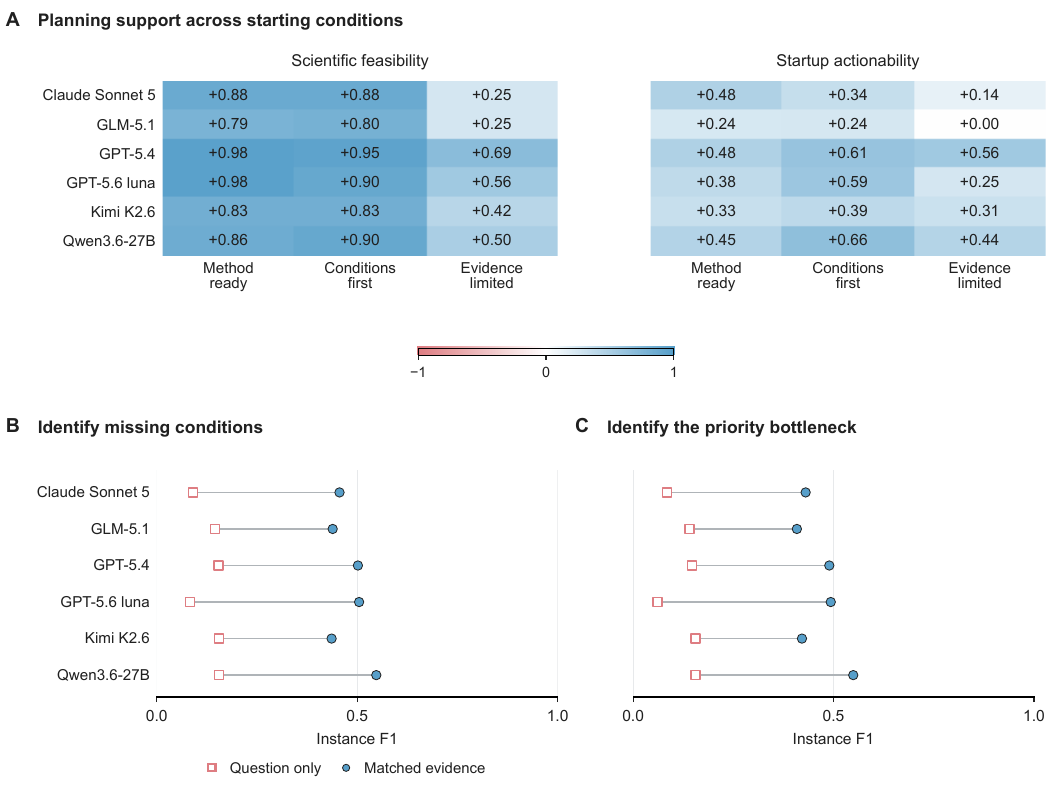}{fig:planning-diagnostics}{%
\textbf{Fig.~\thefigure. Stratification by research initiation decisions and subsequent focused diagnostic assessment.}
\par\smallskip\noindent \textbf{A,} Complete research plan comparisons for 119 questions are broken down by three reference initiation decisions: proceeding directly to methodological research (Method ready), 42 questions; prioritizing the establishment of missing research conditions (Conditions first), 41 questions; and insufficient evidence (Evidence limited), 36 questions. Preference is calculated as the number of wins minus losses for plans generated with task-matched evidence relative to question-only plans, divided by the total number of plan pairs, including ties, and ranges from \(-1\) to 1. This stratification is post hoc and descriptive. The initiation decisions and their relationships to the intermediate categories in the original protocol are described in \ref{s1.7-research-planning-comparisons-and-reference-judgments}.
\par\smallskip\noindent \textbf{B, C,} Instance-level F1 scores for missing conditions and priority bottlenecks in the focused diagnostic assessment involving 71 questions and six models, with higher values indicating greater agreement with human reference judgments. Open squares and filled circles represent question-only input (E0) and task-matched structured evidence (E2), respectively. The complete experiment also included mismatched evidence from other questions (E3), yielding 1,278 outputs. The E2--E0 and E2--E3 differences in missing-condition F1 were 0.3504 and 0.0410, respectively, and the corresponding differences in bottleneck F1 were 0.3415 and 0.1000. Input conditions are defined in Table~\panelref{tab:planning-design}{a}, and the F1 calculation and empty-set convention are described in \ref{s1.7-research-planning-comparisons-and-reference-judgments}.
}

\textbf{Research initiation judgments and gap diagnosis.} Across the 71 questions with definitive human reference judgments, the binary Brier loss for model-reported confidence was 0.1422 lower under E2 than under E0 (95\% CI, 0.0373 to 0.2332) and 0.2189 lower than under E3 (95\% CI, 0.0713 to 0.3679). In each comparison, 5 of the 6 models had lower loss under E2 (exact two-sided sign test, Holm-adjusted \(P=0.4375\) for both comparisons). Research initiation judgments from human and model assessors agreed exactly on 78.9\% of questions, \(\kappa=0.667\). A subsequent diagnostic assessment tested whether models could identify specific missing conditions and priority bottlenecks. Instance-level F1 for missing conditions increased by 0.3504 and 0.0410 relative to E0 and E3, respectively, whereas instance-level F1 for priority bottlenecks increased by 0.3415 and 0.1000, respectively (Fig.~\panelref{fig:planning-diagnostics}{B, C}).

\textbf{Benefits of evidence content vary across models and fields.} In the study involving 72 question families, after weighting the 11 fields equally, the E2--E0 difference in executability was 0.0595 (95\% CI, 0.0279 to 0.0916), and the E2--E3 difference was 0.4313 (0.3895 to 0.4750). E2--E3 was positive for all 11 field means and all 66 model--field cells. E2--E0 was positive for all 6 model means and 10 field means, but among the 66 model--field cells, only 48 were positive, 12 were negative, and 6 were zero. The advantage of matched over mismatched evidence extended across all model--field cells, whereas gains relative to question-only input varied across models and fields.

\textbf{Extended comparison of model versions.} A secondary extension added five model versions, including gpt-5.3-codex-spark \cite{openai2026spark}, as well as GPT-5.4 mini, GPT-5.5, GPT-5.6 sol, and GPT-5.6 terra \cite{openaiapimodels}. Each additional version used the same 72 question families and four input conditions, yielding 1,440 additional plans. Combined with the original six models, the analysis comprised 11 model versions and 3,168 plans. Relative to E0, the difference in balanced accuracy for research initiation judgments was 0.1406 (95\% CI, 0.0863 to 0.1986). The Holm-adjusted exact sign test across model versions yielded \(P=0.00195\). Of these versions, 7 share the GPT provider and model lineage. The extended analysis uses the evaluated versions as its units of analysis and reflects the consistency of results across these versions. The primary inference in the main text is based on the six-model analysis.

\textbf{Earlier assessment of 70 questions.} This question set partially overlaps with the 119-question experiment. Under the earlier rubric, plans provided with task-specific evidence received higher mean feasibility scores. Among plan pairs for which the two model assessors agreed on research initiation actionability, 63 were sampled for human review, and judgments were overturned for 29 pairs (46\%).

\textbf{Retrospective research plan comparison.} The study of 60 known successful cases used the same 6 generative models but differed in its question set and overall plan preference protocol. Agreement between model assessors was low, and a single human assessor with access to the evidence adjudicated all 360 plan pairs. In the subset for which closed-book probing showed no substantial indication of recall of the specific target, the human-adjudicated preference score was 0.0457 (95\% CI, \(-0.0201\) to 0.1118), an interval that includes zero.

\subsection{Mechanisms, robustness, and transfer limitations of the research execution cases}\label{s2.2-mechanisms-robustness-and-transfer-limitations-of-the-research-execution-cases}

\textbf{Selection and ratings of the four case studies.} We asked Codex to select four questions from AI Science Navigator's candidate list for empirical studies in different fields. The system records all four questions as class B for AI research readiness and L3 for overall scientific progress. The rating for prior AI progress is L1 for acoustic emission localization and L2 for micropiled raft foundations, salt cavern deformation, and river bedload transport. Sections \ref{s1.8-grouped-evaluation-of-micropile-foundations}--\ref{s1.11-comparative-evaluation-of-acoustic-emission-time-delay-representations} give the comparators and validation procedures for each study.

\textbf{Micropiled raft foundations (Fig.~\panelref{fig:execution}{A}).} We used published measurements \cite{micropile_epr2025,micropile_gpr2026} to test whether learning the residuals of an empirical equation improved predictions of \href{https://aisciencenavigator.top/?focus=fig5a-micropiled-raft}{complete load--settlement curves}.

\textbf{Salt cavern deformation (Fig.~\panelref{fig:execution}{B}).} We tested predictions of \href{https://aisciencenavigator.top/?focus=fig5b-salt-cavern}{maximum displacement and volume reduction} against 419 public records \cite{wang2026salt}.

\textbf{River bedload transport (Fig.~\panelref{fig:execution}{C}).} We used field observations to compare methods for predicting \href{https://aisciencenavigator.top/?focus=fig5c-river-bedload}{bedload transport rates at unseen sites} \cite{hosseiny2023bedload,le2024bedload}.

\textbf{Acoustic emission localization (Fig.~\panelref{fig:execution}{D}).} To investigate \href{https://aisciencenavigator.top/?focus=a3_ff9803ac5ffd3f3e14769856}{source localization with limited data}, we tested whether retaining time-delay magnitude improved identification of known regions within one vessel \cite{Xiao2025,BlahaData2025}.

\begin{table}[!tp]
\footnotesize\singlespacing\centering
\caption{\textbf{Sample sizes and statistical units for each analysis.} Repeated fits and observations within the same group are aggregated within their respective statistical units.}\label{tab:analysis-units}
\begin{tabular}{@{}
  >{\raggedright\arraybackslash}p{(\linewidth - 4\tabcolsep) * \real{0.2700}}
  >{\raggedright\arraybackslash}p{(\linewidth - 4\tabcolsep) * \real{0.2800}}
  >{\raggedright\arraybackslash}p{(\linewidth - 4\tabcolsep) * \real{0.4500}}@{}}
\toprule
\begin{minipage}[b]{\linewidth}\raggedright
Analysis
\end{minipage} & \begin{minipage}[b]{\linewidth}\raggedright
Sample size
\end{minipage} & \begin{minipage}[b]{\linewidth}\raggedright
Unit of analysis or inference
\end{minipage} \\
\midrule\noalign{}
AI research conditions & 24,349 question records & Question records. \\
Readiness agreement (Fig.~\panelref{fig:readiness}{C}) & 24 questions per field, each independently scored by two reviewers & Questions. Each contributed two system--reviewer comparisons and one between reviewers (table~\ref{tab:readiness-agreement}). \\
Remaining targets and potential contributions & Of 24,260 records with both progress ratings, 2,780 met the candidate criteria. Of the 2,623 assessable candidates, 1,073 (40.9\%) had literature supporting the link between the proposed output and the remaining target. & Question records. \\
Blinded review of research targets for pilot validation (Fig.~\panelref{fig:targets}{D}) & 18 questions per group, each independently assessed by two reviewers in the relevant field & Individual questions. Section~\ref{s1.6-blinded-assessments-by-domain-researchers} defines the five outcomes. \\
Research planning & Studies involving 119, 71, 72, and 60 questions; focused diagnostic assessment of 71 questions & Questions or question families and generative models; see Table~\ref{tab:planning-design}. \\
Micropiles & 53 curves; 5 repeated data splits and model fits & Curves. \\
Salt caverns & 419 observations & 85 connected components; the transfer analysis uses 25 sources. \\
River bedload transport & 8,117 observations & 134 sites. \\
Acoustic emission time-delay representations & 1 vessel; 4,427 events & 39 regions. \\
\bottomrule
\end{tabular}
\end{table}

\subsubsection*{\texorpdfstring{Fig.~\panelref{fig:execution}{A}: Residual correction and gating in micropile prediction}{Fig.~\getrefnumber{fig:execution}A: Residual correction and gating in micropile prediction}}\label{fig.-5a-combined-gains-and-incremental-benefits-of-gating-in-micropile-prediction}

We averaged the errors for each curve over five repetitions before making paired comparisons across curves (section~\ref{s1.8-grouped-evaluation-of-micropile-foundations}). Across the 53 curves, LocalTrust had a lower mean NRMSE than XGBoost (two-sided sign-flip \(P\approx 8.5\times10^{-5}\) under the original task protocol, Fig.~\panelref{fig:transfer}{A}).

Compared with the fixed EPR equation alone, LocalTrust reduced mean NRMSE from 0.19146 to 0.10894, a relative reduction of 43.10\% (paired difference, \(-0.08252\), 95\% CI, \(-0.14405\) to \(-0.03191\), two-sided \(P=0.000155\)). The ungated residual model achieved a mean NRMSE of 0.11265. Relative to this model, the mean NRMSE difference for LocalTrust was \(-0.00370\) (95\% CI, \(-0.00823\) to 0.00101, two-sided \(P=0.12486\)). Residual correction thus accounted for most of the improvement on this benchmark. The comparison did not establish an additional benefit of gating.

In leave-one-source-out tests, LocalTrust used the fixed EPR equation for all 53 curves. It also used the fixed equation for the independent Han--Ye field curve, yielding an NRMSE of 0.17802 at \(K_s=0.77\) (Fig.~\panelref{fig:transfer}{B}).

\sciencefigure{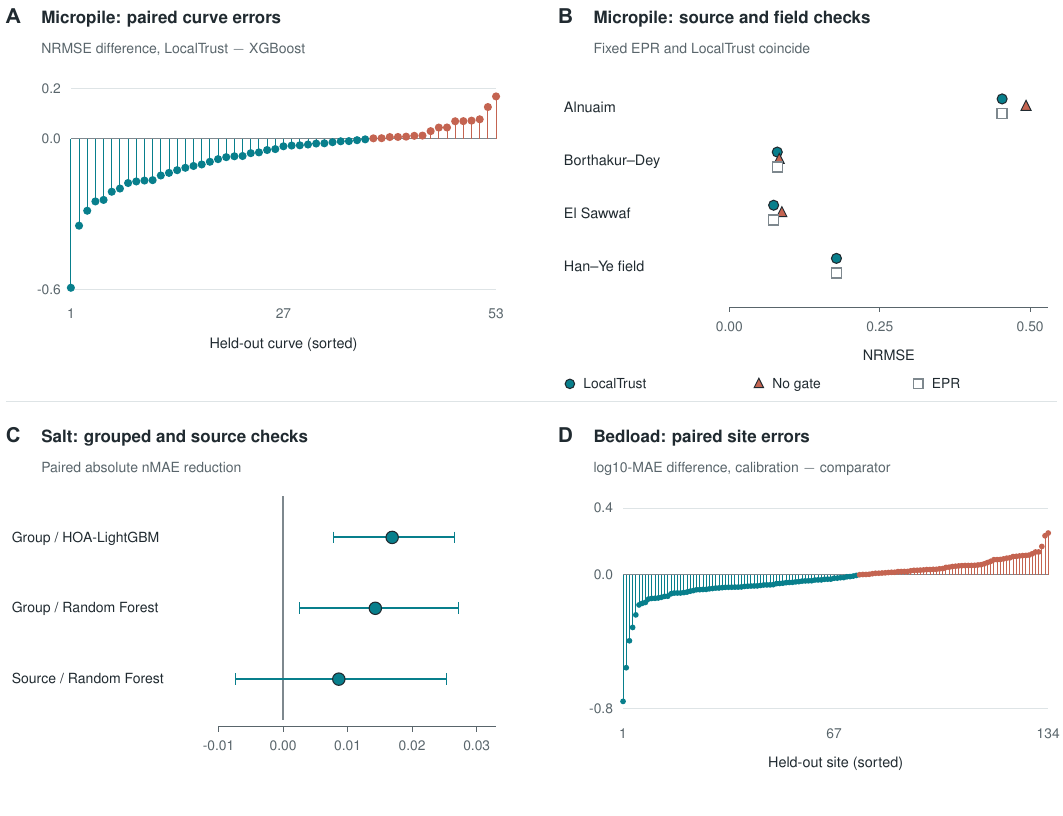}{fig:transfer}{%
\textbf{Fig.~\thefigure. Paired effects and transfer checks for Fig.~\panelref{fig:execution}{A--C}.}
\par\smallskip\noindent \textbf{A,} Paired error differences across 53 micropile curves, with improvements in 37 curves. The incremental comparison between the gated and ungated methods yielded a two-sided \(P=0.125\) (rounded).
\par\smallskip\noindent \textbf{B,} In the leave-one-source-out and Han--Ye field evaluations \cite{han2006}, LocalTrust predictions coincided with those of the fixed EPR relationship; the vertical offsets of the symbols serve only to display overlapping results.
\par\smallskip\noindent \textbf{C,} Reductions in salt cavern prediction error for Physics-ExtraTrees relative to HOA-LightGBM and tuned random forest under component-grouped evaluation, and relative to random forest under five-fold cross-validation grouped by source study. Intervals for the error reductions use 85 connected components and 25 source studies as the units of inference, respectively.
\par\smallskip\noindent \textbf{D,} Paired error differences across 134 river sites, with improvements at 74 sites and in 4 of the 5 outer folds. The pooled results include the 27 sites examined during development.
\par\smallskip\noindent The intervals shown are unadjusted 95\% intervals from the original task protocols, using curves, connected components or sources, and sites as the respective units of inference. Lower error metrics are preferable; teal and orange in \hyperref[fig:transfer]{A and D} indicate lower and higher errors for the candidate methods, respectively. Methods and results are described in \ref{s1.8-grouped-evaluation-of-micropile-foundations}--\ref{s1.10-site-grouped-evaluation-of-river-bedload-transport}, \ref{s1.12-statistical-reporting-and-scope-of-comparisons}, and \ref{s2.2-mechanisms-robustness-and-transfer-limitations-of-the-research-execution-cases}. EPR, evolutionary polynomial regression; HOA, hiking optimization algorithm; NRMSE, normalized root mean square error; nMAE, normalized mean absolute error.
}

\subsubsection*{\texorpdfstring{Fig.~\panelref{fig:execution}{B}: Grouped evaluation gains and cross-source transfer in salt cavern prediction}{Fig.~\getrefnumber{fig:execution}B: Grouped evaluation gains and cross-source transfer in salt cavern prediction}}\label{fig.-5b-grouped-evaluation-gains-and-cross-source-transfer-in-salt-cavern-prediction}

In the salt cavern study, Physics-ExtraTrees outperformed HOA-LightGBM, reconstructed under the published optimization budget, and a separately tuned random forest under splits with nonoverlapping connected components. In five-fold cross-validation grouped by source study, the 95\% confidence interval for the error reduction relative to random forest included zero (Fig.~\panelref{fig:transfer}{C}).

\subsubsection*{\texorpdfstring{Fig.~\panelref{fig:execution}{C}: Site-level heterogeneity in river bedload transport prediction}{Fig.~\getrefnumber{fig:execution}C: Site-level heterogeneity in river bedload transport prediction}}\label{fig.-5c-site-level-heterogeneity-in-river-bedload-transport-prediction}

The pooled error reduction in the river study was 4.95\%, with improvements at 55.2\% of sites (Fig.~\panelref{fig:transfer}{D}). Gains varied across sites, with improvements in four of the five outer folds. On the initial held-out set of 27 sites, the earlier method reduced error by 2.60\% relative to ridge regression, and the 95\% interval for the paired difference included zero. During development of the pooled analysis, improvements were observed at 74/134 sites, below the 60\% threshold prespecified for that stage. The final comparison with Bayesian ridge regression used the same set of sites, with criteria described in \ref{s1.10-site-grouped-evaluation-of-river-bedload-transport}.

\subsubsection*{\texorpdfstring{Fig.~\panelref{fig:execution}{D}: Mechanism and robustness of acoustic emission time-delay magnitude}{Fig.~\getrefnumber{fig:execution}D: Mechanism and robustness of acoustic emission time-delay magnitude}}\label{fig.-5d-mechanism-and-robustness-of-acoustic-emission-time-delay-magnitude}

\textbf{The correspondence between direction and magnitude contains region identification information.} In forward retrieval, region-macro-averaged accuracies for the magnitude-preserving, unit-direction, magnitude-shuffled, and magnitude-only representations were 79.41\%, 50.07\%, 37.66\%, and 16.50\%, respectively (Fig.~\panelref{fig:acoustic}{A}; Table~\ref{tab:acoustic-retrieval}). Preserving magnitude improved accuracy by 29.34 percentage points relative to unit direction (conditional 95\% interval, 23.73--35.24), with improvements in all 39 regions (Fig.~\panelref{fig:acoustic}{B}). Relative to magnitude shuffling, preserving magnitude increased accuracy by 41.75 percentage points (36.42--46.97). Magnitude shuffling retains the separate norm distributions of the reference and query sets but disrupts the correspondence between norms and events; the magnitude-only representation also performed substantially worse than the complete centered representation. These two controls support the identification value of the event-specific combination of direction and magnitude. The distance decomposition is provided in Eq. (S3).

\sciencefigure{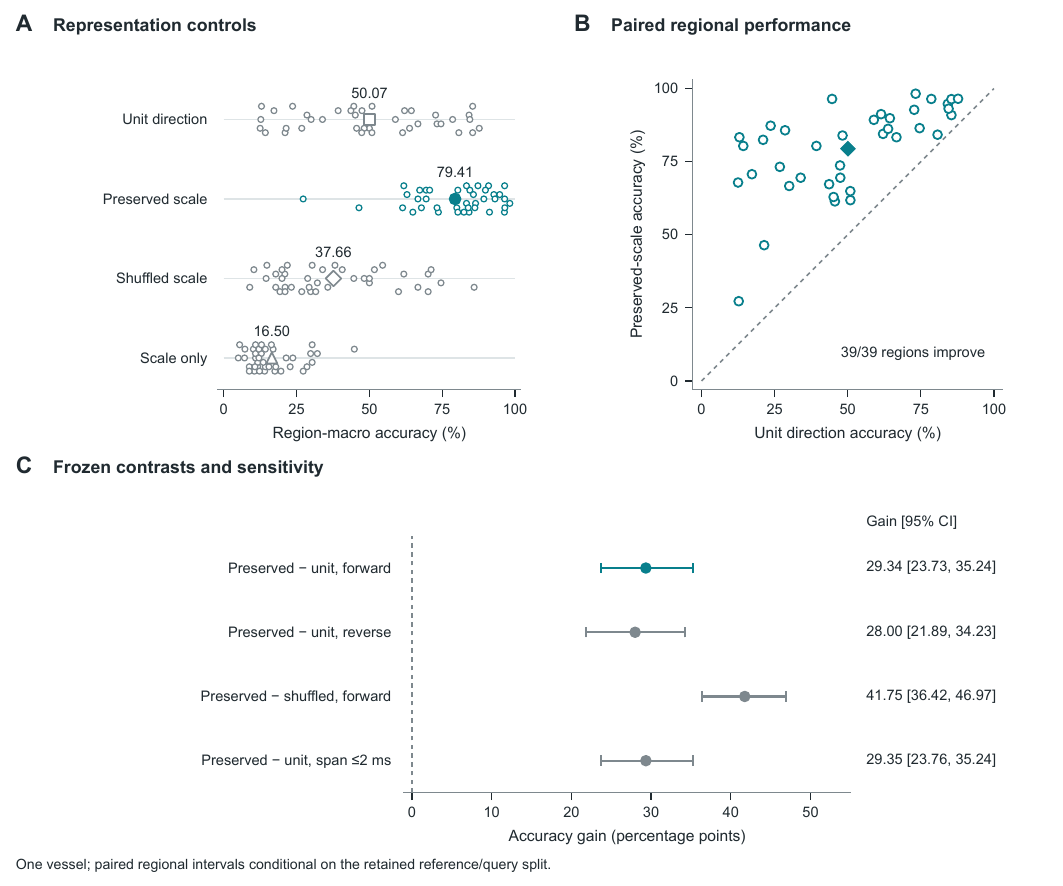}{fig:acoustic}{%
\textbf{Fig.~\thefigure. Mechanistic controls and robustness of acoustic emission time-delay representations.} \textbf{A,} Region-level accuracy for four representations on the same forward retrieval task. Small open circles represent all 39 regions, and large symbols represent region-macro-averaged accuracy. The magnitude-preserving representation uses centered time delays; the unit-direction representation applies per-event L2 normalization to centered time delays; magnitude shuffling permutes norms separately within the reference library and query set; and the magnitude-only representation uses only the norm. \textbf{B,} Paired region-level accuracies for the unit-direction and magnitude-preserving representations. The dashed line indicates equality, and the filled diamond represents the macro-average; all 39 regions showed improvements. \textbf{C,} Paired gains for forward retrieval, reverse retrieval, comparison with magnitude shuffling, and the ≤2 ms sensitivity check, together with conditional 95\% percentile intervals from 10,000 region-level bootstrap resamples. Positive values indicate higher accuracy for the magnitude-preserving representation. Forward retrieval uses 2,206 reference events and 2,221 query events, whereas reverse retrieval uses later events as references and earlier events as queries. The arrival-time span check excludes 4 events, with the remaining events retaining their original reference/query split. All comparisons use the same vessel, and the intervals are conditional on the fixed reference library and data split. Magnitude is the norm of the centered arrival-time vector, expressed in units of time difference. Data access, distances, splits, and statistical methods are described in \ref{s1.11-comparative-evaluation-of-acoustic-emission-time-delay-representations}, and the mechanistic interpretation is provided in \ref{s2.2-mechanisms-robustness-and-transfer-limitations-of-the-research-execution-cases}.
}

\textbf{The direction of the effect remains consistent when the reference and query sets are exchanged and arrival-time spans are restricted.} In reverse retrieval, accuracies for the magnitude-preserving and unit-direction representations were 81.40\% and 53.40\%, respectively, yielding a gain of 28.00 percentage points (95\% interval, 21.89--34.23); 36 regions improved, 2 were unchanged, and 1 deteriorated. The forward AUC for distance rankings of same-region versus different-region events increased from 0.9007 to 0.9556. The prespecified check restricting interchannel arrival-time spans to ≤2 ms excluded 4 events. The remaining 4,423 events retained their original reference/query split, yielding a gain of 29.35 percentage points (23.76--35.24; Fig.~\panelref{fig:acoustic}{C}). These comparisons assess the robustness of the fixed analysis within the same vessel and regions.

\textbf{Numerical verification.} Checks for common temporal shifts, magnitude transformations, and distance equivalence all passed, and independent reimplementation yielded consistent results.

Both the region-label association check for the magnitude-preserving representation and the region-block permutation check for the primary difference yielded one-sided \(P=0.001\), reaching the minimum reportable value with 999 permutations; their null distributions were obtained by permuting region labels. All prespecified mechanistic criteria were met.

Xiao et al. used per-sample unit normalization to mitigate the effects of varying conditions \cite{Xiao2025}. Our experiment shows that, under a fixed reference library and nearest-neighbor rule, the magnitude discarded by this step contains information relevant to region identification. This finding establishes the informational value of magnitude, while its specific physical origin remains to be investigated. A next step would be to incorporate the same representation rule into COMP/BIMA and evaluate localization errors for unseen coordinates in new vessels or under new acquisition conditions.

\subsubsection*{Differences in comparator evaluation protocols}\label{differences-in-comparator-evaluation-protocols}

The primary comparators for each task were reevaluated using common data and grouped evaluation protocols; methods and selection procedures are described in \ref{s1.8-grouped-evaluation-of-micropile-foundations}--\ref{s1.11-comparative-evaluation-of-acoustic-emission-time-delay-representations}. A related IHHO-XGBoost study of salt caverns used 423 records from 29 studies \cite{wu2026salt}, and subsequent bedload transport research used an optimized ensemble of multiple models \cite{ijaz2026bedload}. The data or evaluation protocols in these studies differ from those used here.

The original arrival times are available in reference \cite{BlahaData2025}. The \href{https://doi.org/10.5281/zenodo.25184794}{reproduction archive} provides the reference or query assignment for each event and the region-level scores for both retrieval directions and all four representations in Fig.~\ref{fig:acoustic}. The evaluation code is available in the \href{https://github.com/Jeryi-Sun/ai-science-navigator}{GitHub repository} (\href{https://github.com/Jeryi-Sun/ai-science-navigator/releases/tag/v1.2.0}{v1.2.0}).

\begin{table}[!tp]
\small\singlespacing\centering
\caption{\textbf{Retrieval accuracy and distance-ranking AUC for four time-delay representations.} Accuracy is aggregated with equal weights across regions and expressed as a percentage; AUC measures the ranking of distances to same-region reference events relative to different-region reference events. Higher values are preferable for both metrics. Forward and reverse retrieval use the same events, exchanging the two sets of events used as references and queries. Analysis methods are described in \ref{s1.11-comparative-evaluation-of-acoustic-emission-time-delay-representations}.}\label{tab:acoustic-retrieval}
\begin{tabular}{@{}
  >{\raggedright\arraybackslash}p{(\linewidth - 8\tabcolsep) * \real{0.3000}}
  >{\raggedleft\arraybackslash}p{(\linewidth - 8\tabcolsep) * \real{0.1750}}
  >{\raggedleft\arraybackslash}p{(\linewidth - 8\tabcolsep) * \real{0.1750}}
  >{\raggedleft\arraybackslash}p{(\linewidth - 8\tabcolsep) * \real{0.1750}}
  >{\raggedleft\arraybackslash}p{(\linewidth - 8\tabcolsep) * \real{0.1750}}@{}}
\toprule
\begin{minipage}[b]{\linewidth}\raggedright
Representation
\end{minipage} & \begin{minipage}[b]{\linewidth}\raggedleft
Forward accuracy (\%)
\end{minipage} & \begin{minipage}[b]{\linewidth}\raggedleft
Forward AUC
\end{minipage} & \begin{minipage}[b]{\linewidth}\raggedleft
Reverse accuracy (\%)
\end{minipage} & \begin{minipage}[b]{\linewidth}\raggedleft
Reverse AUC
\end{minipage} \\
\midrule\noalign{}
Unit direction & 50.07 & 0.9007 & 53.40 & 0.8984 \\
Magnitude-preserving centered time delays & 79.41 & 0.9556 & 81.40 & 0.9564 \\
Magnitude shuffled & 37.66 & 0.7499 & 38.47 & 0.7498 \\
Magnitude only & 16.50 & 0.8790 & 17.04 & 0.8809 \\
\bottomrule
\end{tabular}
\end{table}

\FloatBarrier
\subsection[Evidence and assessment rationale for the two cases in Fig.~\ref*{fig:navigator}D]{\texorpdfstring{Evidence and assessment rationale for the two cases in Fig.~\panelref{fig:navigator}{D}}{Evidence and assessment rationale for the two cases in Fig.~\getrefnumber{fig:navigator}D}}\label{s2.3-evidence-and-assessment-rationale-for-the-two-cases-in-fig.-1d}

Both cases meet the criteria for readiness class B. The five scores measure the conditions required to conduct AI research (Table~\ref{tab:readiness-classes}), whereas prior AI progress and overall scientific progress summarize the results already achieved through AI methods and all scientific methods, respectively (\ref{s1.4-review-of-research-progress-achieved-through-ai-and-all-scientific-methods}). Based on task-specific evidence, AI readiness, and prior AI progress, the Research Planning Agent proposes an initial testable research task for each question (\ref{s1.5-research-routes-candidate-screening-and-potential-contribution-annotation}).

\subsubsection*{Hydrogen production using building-integrated photovoltaics and agrivoltaics}\label{hydrogen-production-using-building-integrated-photovoltaics-and-agrivoltaics}

\textbf{Question and source.} How can building-integrated photovoltaics and agrivoltaics enhance the potential and efficiency of solar hydrogen production in urban buildings and rural agricultural fields? This question was extracted from a review by Phillpots and Ghosh on photovoltaic hydrogen production systems in urban and rural settings \cite{phillpots2026solarhydrogen}.

\textbf{Discipline and question type.} Environmental science/environmental engineering; applied question. The original question and AI readiness scores are available in the \href{https://aisciencenavigator.top/?focus=a3_e36ab29f88e337761ad06742}{original question record}.

\emph{How can Building-Integrated Photovoltaics (BIPV) and Agrivoltaics (AgriPV) enhance the potential and efficiency of solar-powered hydrogen production in urban and rural contexts?}

\begin{table}[!tp]
\small\singlespacing\centering
\caption*{\textbf{AI readiness of the solar hydrogen production question.} Scores range from 1 to 5. The last column gives the evidence for each score.}
\begin{tabular}{@{}
  >{\raggedright\arraybackslash}p{(\linewidth - 4\tabcolsep) * \real{0.2800}}
  >{\centering\arraybackslash}p{(\linewidth - 4\tabcolsep) * \real{0.1000}}
  >{\raggedright\arraybackslash}p{(\linewidth - 4\tabcolsep) * \real{0.6200}}@{}}
\toprule
\begin{minipage}[b]{\linewidth}\raggedright
Assessment dimension
\end{minipage} & \begin{minipage}[b]{\linewidth}\centering
Score
\end{minipage} & \begin{minipage}[b]{\linewidth}\raggedright
Scoring rationale
\end{minipage} \\
\midrule\noalign{}
Search space size (SS) & 5 & Module materials, installation methods, and crops or building envelopes can be combined under different climatic conditions. For example, a study of agrivoltaic site selection in Italy required consideration of multiple geographical and agricultural conditions to compare available land parcels \cite{fattoruso2024agrivoltaicland}. \\
Objective clarity (OBJ) & 4 & Photoelectric conversion efficiency, levelized cost of electricity, and durability can all be quantified. Ranking candidate designs still requires trade-offs among these three objectives. \\
Feedback availability (FB) & 4 & SAM \cite{gilman2015sam} and pvlib \cite{holmgren2018pvlib} can estimate electricity generation from weather and module parameters and thus provide feedback for the photovoltaic component. A common validation benchmark for power generation coupled to electrolytic hydrogen production across the two settings is still lacking. \\
Potential AI advantage (ADV) & 3 & Fluctuations in electricity generation and module lifespan constrain existing designs. The included literature lacks quantitative comparisons between AI-based and conventional designs for the same hydrogen production task. \\
Evidence quality (EQ) & 3 & Few case studies directly investigate photovoltaic hydrogen production in buildings or agricultural fields \cite{phillpots2026solarhydrogen}. Studies of materials, site selection, and electricity generation performance provide only indirect evidence concerning the hydrogen production efficiency of coupled photovoltaic--electrolysis systems. \\
\bottomrule
\end{tabular}
\end{table}

All three core conditions scored 4 or higher, meeting the criteria for readiness class B. Potential AI advantage and evidence quality each scored 3, below the class A threshold of 4 (Table~\ref{tab:readiness-classes}).

\textbf{Prior AI progress is L2.} Song et al. used machine learning to predict annual hydrogen yield from a coupled photovoltaic--electrolyzer system under varying solar conditions and checked the yield at the optimized operating settings against a physics-based model \cite{song2026pvh2}. This study was publicly available by the AI evidence cutoff for this question (August 26, 2026). It addressed a subproblem common to both designs by matching photovoltaic output to electrolyzer operation. The effects of building-envelope design or agricultural array layout on hydrogen production remain to be tested.

\textbf{Overall scientific progress is L3.} A building-integrated photovoltaic installation powered an electrolyzer to produce hydrogen \cite{stamenic2012bipv}. In a separate experiment under conditions representative of a building facade, Zhang et al. found that measurements and simulations agreed well at high irradiance but diverged under low irradiance or rapidly changing cloud cover \cite{zhang2026buildingskins}. Agrivoltaic studies estimated annual hydrogen yields at four sites \cite{hussain2025agrivoltaics} and quantified trade-offs between hydrogen cost and land productivity across four climates \cite{chamazkoti2025agrivoltaic}. These results establish hydrogen production potential in specific settings and identify conditions that affect simulation accuracy. Matched comparisons are still needed to establish when either design improves solar-to-hydrogen efficiency over conventional photovoltaic electrolysis.

\textbf{Proposed milestone (120 days).} Establish a simulation benchmark to compare annual electricity generation and hydrogen production across configurations under a fixed design space and meteorological inputs, using conventional photovoltaics directly coupled to an electrolyzer as the comparator. Annual hydrogen yield measures production. Comparing solar-to-hydrogen efficiency also requires dividing the energy in the hydrogen produced by the incident solar energy within a common system boundary. Provide configuration files, simulation interfaces, and scripts for reproducing the calculations. Acceptance requires baseline optimization to identify at least five nondominated solutions representing different trade-offs among cost, efficiency, and durability, with deviations across repeated calculations not exceeding 1\% for any of the three metrics. If results cannot be reproduced using identical inputs, first verify the coupling between the photovoltaic and electrolysis models before expanding the design space.

\subsubsection*{Optical phase retrieval through scattering media}\label{optical-phase-retrieval-through-scattering-media}

\textbf{Question and source.} How can the phase of an incident optical field be recovered from intensity measurements of light transmitted through scattering media in the absence of large-scale labeled data and analytical models of the media? This question was extracted from an experimental study by Tu et al. on optical phase retrieval from speckle intensity \cite{tu2025denn}.

\textbf{Discipline and question type.} Physics and astronomy/radiation; methodological question. The original question and AI readiness scores are available in the \href{https://aisciencenavigator.top/?focus=a3_90c638ded4bc779b72121a6f}{original question record}.

\emph{How can optical phase retrieval through scattering media be achieved without relying on large labeled datasets or analytical physical models?}

\begin{table}[!tp]
\small\singlespacing\centering
\caption*{\textbf{AI readiness of the optical phase retrieval question.} Scores range from 1 to 5. The last column gives the evidence for each score.}
\begin{tabular}{@{}
  >{\raggedright\arraybackslash}p{(\linewidth - 4\tabcolsep) * \real{0.2800}}
  >{\centering\arraybackslash}p{(\linewidth - 4\tabcolsep) * \real{0.1000}}
  >{\raggedright\arraybackslash}p{(\linewidth - 4\tabcolsep) * \real{0.6200}}@{}}
\toprule
\begin{minipage}[b]{\linewidth}\raggedright
Assessment dimension
\end{minipage} & \begin{minipage}[b]{\linewidth}\centering
Score
\end{minipage} & \begin{minipage}[b]{\linewidth}\raggedright
Scoring rationale
\end{minipage} \\
\midrule\noalign{}
Search space size (SS) & 5 & Numerous input modes are coupled to detector pixels, requiring high-dimensional phase inference from intensity observations. A related scattering imaging experiment used 1,024 controllable pixels of a spatial light modulator to vary the incident wavefront \cite{boniface2020scatteringmatrix}. \\
Objective clarity (OBJ) & 5 & Given a reference phase, retrieval quality can be measured using root mean square error (RMSE) and the Pearson correlation coefficient, with reconstruction time also recorded. \\
Feedback availability (FB) & 4 & Speckle simulations can generate paired data consisting of known phases and observed intensities. The included studies did not provide dedicated tools for automatically verifying retrieved phases across different real scattering media. \\
Potential AI advantage (ADV) & 4 & Conventional iterative methods require multiple rounds of updates, and transmission matrix measurements also incur acquisition costs. Reconstruction time and the number of required measurements provide comparative metrics for testing whether AI can yield improvements. \\
Evidence quality (EQ) & 3 & Phase retrieval experiments provide direct evidence \cite{tu2025denn}. Related tasks, such as atmospheric aerosol retrieval, provide background on inverse methods but are only indirectly relevant to optical phase reconstruction through scattering media. \\
\bottomrule
\end{tabular}
\end{table}

Four dimensions scored 4 or higher. Evidence quality scored 3, below the class A requirement of at least 4 on every dimension, resulting in classification as class B according to Table~\ref{tab:readiness-classes}.

\textbf{Prior AI progress is L4.} Tu et al. embedded an experimentally calibrated transmission matrix into a deep empirical neural network (DENN), enabling phase retrieval from single-frame speckle intensity measurements through multimode optical fibers and ground glass without requiring large-scale labeled data. For one natural scene image, the method achieved approximately 58\% higher reconstruction fidelity than a supervised model trained on 30,000 paired samples \cite{tu2025denn}.

\textbf{Overall scientific progress is L4.} Tu et al. demonstrated single-frame recovery in multimode fiber and ground glass and examined sensitivity to added noise \cite{tu2025denn}. Both experiments relied on a transmission matrix calibrated for the medium.

\textbf{Proposed milestone (90 days).} First reproduce the performance of DENN under the experimental conditions reported in the paper, then separately double the thickness of the scattering medium, introduce Gaussian detector noise at a level of 5\%, or change the medium type. Under the baseline setting and the three perturbation settings, DENN and the iterative Gerchberg--Saxton algorithm \cite{gerchberg1972phase} will use identical inputs and perturbations. Record whether the transmission matrix was recalibrated when the medium changed. Run five random seeds per setting. Report RMSE, correlation coefficients, and reconstruction times, and provide scripts for reproducing the calculations. One robustness criterion is that the RMSE under each perturbation setting changes by no more than 10\% relative to the baseline setting. If a perturbation substantially increases reconstruction error, use this finding to delineate the method\textquotesingle s range of applicability.

\subsection{Limits of AI modeling and tasks for domain experts}\label{s2.4-limits-of-ai-modeling-and-tasks-for-domain-experts}

Identifying scientific opportunities for AI requires recognizing both what a model could contribute and when domain experts should lead the next step. In the \hyperref[s2.3-evidence-and-assessment-rationale-for-the-two-cases-in-fig.-1d]{optical phase retrieval case above}, researchers can test a model’s reconstruction directly against a reference phase. Other questions first require independent observations or agreement between researchers and affected communities on which outcomes matter. To examine this boundary, we analyzed plans that assigned AI a supporting role only or identified no substantive AI role. We asked which tasks the system recommended researchers undertake first and, for the latter group, what evidence or judgment the original question called for.

Of the 24,349 plans in Fig.~\panelref{fig:readiness}{D}, 4,163 assigned AI a supporting role only, and 93 identified no substantive AI role given the question as posed and the evidence then available. The first milestone was assigned to researchers in 2,007 and 73 of these plans, respectively. Among these 2,080 plans, 1,450 (69.7\%) called for reformulating the question and 304 (14.6\%) for reviewing existing evidence. A common first task for researchers was to establish what would count as an answer before deciding whether to introduce a model.

For all 93 records with no identified substantive AI role, a language model read the original question and archived rationale and assigned one primary category in a post hoc analysis (Fig.~\ref{fig:ai-role-boundaries}). The questions concerned clinical effects and safety (55 records), mechanisms, physical properties or specimen identification (13), norms and policy trade-offs (9), lived experience and contextual interpretation (8), and population measurements and associations (8). The original plans called for a researcher-led first milestone in 73 cases, human–AI collaboration in two, and monitoring for new evidence in 18. For example, assessing whether a cochlear implant electrode preserves residual hearing requires hearing outcomes and an appropriate clinical comparison. Deciding how to weigh the interests of different species in urban planning requires domain researchers and affected communities to define those priorities. In the separate research-assistance group, a plan for Antarctic ice loss assigned AI the task of compiling published projections and their assumptions. Glaciologists would judge which physical processes warrant further investigation. Recognizing the limits of AI modeling helps researchers decide when to invest in building a model and when domain experts should first gather missing observations or work with affected communities to define evaluation criteria. Those observations or criteria can then clarify which parts of the original question a model could address and what evidence would test its output.

\sciencefigure{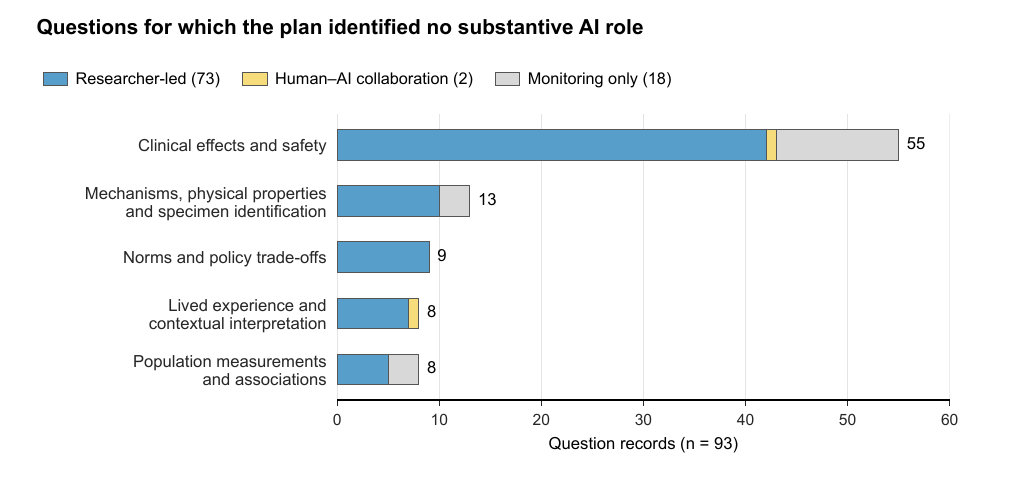}{fig:ai-role-boundaries}{%
\textbf{Fig.~\thefigure. Scientific questions with no identified substantive AI role and their proposed first milestones.} Bars show the number of question records in each post hoc category, classified by the primary evidence or judgment sought. Colors indicate the executor or monitoring decision recorded for the first milestone. All 18 monitoring plans called for tracking new evidence. The denominator is the full set of 93 records assigned to this research route.
}

\section{Agent prompts and evaluation instructions}\label{s3-agent-prompts-and-evaluation-instructions}

The following sections describe the inputs, tasks and decision rules for the five agents and the research-planning experiments. Prompt excerpts illustrate the instructions for each task. Model configurations and study populations are specified in \ref{s1.1-literature-sources-screening-procedure-and-analysis-set}--\ref{s1.7-research-planning-comparisons-and-reference-judgments}.

In the prompts, named placeholders in braces stand for question-specific text or serialized JSON. Braces in JSON examples indicate object structure.

\begin{table}[!tp]
\small\singlespacing\centering
\caption*{\textbf{Guide to the agent prompts and evaluation instructions.} Section numbers link to the prompts and procedures used for each task.}
\begin{tabular}{@{}
  >{\raggedright\arraybackslash}p{(\linewidth - 2\tabcolsep) * \real{0.1800}}
  >{\raggedright\arraybackslash}p{(\linewidth - 2\tabcolsep) * \real{0.8200}}@{}}
\toprule
\begin{minipage}[b]{\linewidth}\raggedright
Section
\end{minipage} & \begin{minipage}[b]{\linewidth}\raggedright
Calls and procedures covered
\end{minipage} \\
\midrule\noalign{}
\ref{prompt-1} & Topic selection; single-paper and batch extraction; semantic merging; preliminary scoring \\
\ref{prompt-2} & Search planning, paper selection and evidence synthesis across four dimensions \\
\ref{prompt-3} & Five-dimensional readiness scoring and deterministic classification \\
\ref{prompt-4} & AI literature searches, relevance screening and assessment of research progress \\
\ref{prompt-5} & Research-route recommendation and first milestone \\
\ref{prompt-6} & Overall scientific progress review and prospective contribution annotation \\
\ref{prompt-7} & E0--E3 planning and the separate complete-proposal comparison \\
\ref{prompt-8} & Pairwise review; executability scoring; independent score review; reference assessment; startup-condition diagnosis \\
\ref{prompt-9} & Retrospective pairwise review; target-paper recall \\
\ref{prompt-10} & Prompts by agent and task \\
\bottomrule
\end{tabular}
\end{table}

\subsection{Question Discovery Agent}\label{prompt-1}

\textbf{Extraction.} The input comprises a paper title, abstract, domain, and an introduction excerpt when available. The single-paper call uses the following messages.

\textbf{System prompt.}

\begin{Verbatim}[breaklines,breakanywhere,fontsize=\footnotesize]
You are a scientific research analyst. Given a paper's title and abstract, extract structured information about the scientific problem it addresses. Always respond with valid JSON only, no markdown fences.
\end{Verbatim}

\textbf{User template.}

\begin{Verbatim}[breaklines,breakanywhere,fontsize=\footnotesize]
Paper title: {title}

Abstract: {abstract}

{intro_section}Please answer the following four questions based on the paper above and return a JSON object with exactly these keys:

{
  "scientific_question": "<The main scientific question this paper directly addresses, as a complete question sentence>",
  "question_type": "<One of: mechanistic | methodological | empirical | theoretical | applied>",
  "motivation": "<The key gap or limitation in prior work that motivates this paper, 1-2 sentences>",
  "unresolved_question": "<The most important scientific question that remains open after this paper, as a complete question sentence>",
  "future_directions": ["<future research direction 1>", "<future research direction 2>", "<future research direction 3>"]
}

Domain context: {domain}
\end{Verbatim}

Here, \texttt{\{intro\_section\}} is empty or an introduction excerpt with its label. Abstracts and introductions are limited to 1,200 and 2,000 characters, respectively. The five returned fields separate the paper\textquotesingle s immediate question, its motivation, and the question remaining after the reported work.

\textbf{Batch extraction.} Numbered papers share one domain context. The batch call requests the same five fields for each paper, in input order, as a JSON array. Abstracts and optional introductions are limited to 1,000 and 1,500 characters. This is an alternative extraction path, not a second extraction of every paper.

\textbf{Other discovery calls.} Optional topic selection ranks candidate topics by AI tractability and research attention, returning the requested number of topic IDs. Optional semantic merging examines numbered pairs of question labels and returns a Boolean merge decision for each pair. Preliminary scoring receives canonical questions and up to five supporting descriptions per question. It assigns novelty, importance, tractability, evidence gap, and cross-paper support scores on a 0--3 scale: absent or unknown, weak, clear, and strong, respectively. Tractability accepts data, a simulator, or an automatic verifier as feedback. Each score record includes a rationale of fewer than 50 words. Where supplied, a topic prefix asks for assessment relative to that topic\textquotesingle s research landscape.

Lexical grouping, eligibility screening, and exact-text deduplication apply fixed rules and have no separate model prompts. Preliminary 0--3 ratings are distinct from the later five-dimensional 1--5 readiness assessment.

\subsection{Evidence Collection Agent}\label{prompt-2}

\textbf{Search planning and paper selection.} In each round, the agent uses the scientific question, earlier queries and findings to write a short query for the specified evidence need and source. It can search across the literature, within a relevant journal or in a public dataset repository. To select papers for an evidence dimension, it screens titles and abstracts for studies likely to report concrete evidence. The screening prompt favors recent, on-topic studies that describe their methods and allows a shorter list when few papers qualify.

\textbf{Evidence by dimension.} The four prompts ask for evidence about search-space size, a computable objective, feedback for learning or search, and the limitations of existing non-AI methods. Each uses the scientific question, its domain and paper excerpts labeled by source. Data, a simulator or an automatic verifier can provide feedback. The feedback assessment also uses dataset descriptions when available. The four prompts share the user template below.

\begin{Verbatim}[breaklines,breakanywhere,fontsize=\footnotesize]
Scientific problem: {canonical_problem}
Domain: {domain}

{papers_block}

Question: {dimension_specific_request}
Synthesise evidence ACROSS THE PAPERS ABOVE into ONE concise paragraph (3-6 sentences). Cite concrete details (sizes, metric names, dataset / simulator names, repository URLs) only when the papers above explicitly mention them. Do NOT invent details, do NOT invoke external knowledge beyond the papers, and do NOT hallucinate citations. Cite the 1-2 most relevant supporting sources using their exact [SRC:<source_id>] labels after the supported claims; use no more than two distinct source labels in this paragraph. The papers above were retrieved FOR THIS problem: if they are on-topic, give a best-effort grounded assessment even when they do not state exact figures — a qualitative paragraph is valuable, and say so explicitly when specific numbers are not reported. Return an empty string ONLY if the papers are entirely unrelated to this problem.

Return JSON with a single key '{output_field}'.
\end{Verbatim}

\begin{table}[!tp]
\small\singlespacing\centering
\caption*{\textbf{Evidence requested by the Evidence Collection Agent.} The second column reproduces the request for each output field.}
\begin{tabular}{@{}
  >{\raggedright\arraybackslash}p{(\linewidth - 2\tabcolsep) * \real{0.3500}}
  >{\raggedright\arraybackslash}p{(\linewidth - 2\tabcolsep) * \real{0.6500}}@{}}
\toprule
\begin{minipage}[b]{\linewidth}\raggedright
Output field
\end{minipage} & \begin{minipage}[b]{\linewidth}\raggedright
Dimension-specific request, verbatim
\end{minipage} \\
\midrule\noalign{}
\texttt{search\_space\_evidence} & How vast / combinatorial / high-dimensional is the search space for this problem? What makes brute-force intractable? \\
\texttt{objective\_function\_evidence} & What is the success metric / loss / objective function used to evaluate solutions? Is it computable end-to-end? Which benchmarks or leaderboards exist? \\
\texttt{data\_or\_simulator\_evidence} & What feedback signal lets an AI method learn or search here --- a public dataset / benchmark, a high-fidelity simulator, OR an automatic verifier (proof checker, exact objective / certificate check, test oracle)? At what scale, and is it freely accessible? If none exists ready-made, is correctness mechanically checkable in principle? If the CANDIDATE DATASETS section lists relevant datasets, name them and note their access/license. \\
\texttt{current\_bottlenecks} & What is the best current non-AI method for this problem, and where does it hit a wall --- speed, cost, accuracy, or attainable scale? Is the gap incremental or order-of-magnitude? Are incumbent methods already near saturation? \\
\bottomrule
\end{tabular}
\end{table}

The system instructions additionally treat a mechanical verifier as a data-equivalent feedback signal for theoretical, algorithmic, and mathematical problems. They distinguish a documented quantitative limit from a qualitative limitation; quantities are reported only when present in the sources. This prevents missing numerical detail from being interpreted as wholly absent evidence.

\textbf{Evidence synthesis.} When several notes address the same dimension, the agent summarizes the findings together, retaining the names, quantities and datasets reported in the notes. It cites up to two sources that most directly support the summary. Readers can trace the evidence to each paper's title, publication venue and year, abstract, and available excerpts from the introduction, methods and results. Descriptions of relevant datasets accompany the evidence on feedback.

\subsection{Readiness Evaluation Agent}\label{prompt-3}

The model receives the complete AI-readiness evidence dossier and assigns five scores. The following system-prompt excerpt defines the scoring dimensions and expected mode of AI advance.

\begin{Verbatim}[breaklines,breakanywhere,fontsize=\footnotesize]
Score five dimensions, each 1-5:
- search_space_score: vast / combinatorial / high-dimensional?
- objective_clarity_score: clear, computable success metric?
- data_or_simulator_score: is there a feedback signal to learn or search against — a public dataset / benchmark, a high-fidelity simulator, OR an automatic verifier? A mechanical verifier (proof checker, exact objective / certificate check, test oracle) is the data-EQUIVALENT for theoretical / algorithmic / mathematical problems and MUST be scored just as highly as a dataset — do NOT penalise a problem for lacking a dataset when correctness is mechanically checkable (the AlphaTensor / FunSearch / AlphaProof / LegoNE pattern).
- incumbent_bottleneck_score: 5 = incumbent non-AI methods hit a documented order-of-magnitude wall (cost, time, accuracy, scale); 3 = a clear but moderate gap; 1 = incumbents are already near saturation (AI would add only incremental gains) OR the dossier (especially current_bottlenecks) gives no usable evidence.
- evidence_quality_score: how trustworthy/grounded the dossier is.

Also classify ai_advance_mode — the expected mode of AI advance:
- 'acceleration': incumbents solve it in principle but are orders of magnitude too slow/expensive (AlphaFold mode).
- 'accuracy_or_scale_jump': incumbents hit an accuracy or scale wall AI could jump past (GraphCast mode).
- 'novel_solutions': the space is beyond systematic human/classical exploration; AI search could find qualitatively new solutions (AlphaTensor mode).
- 'incremental': incumbents are near saturation; AI adds marginal gains.
- 'unclear': the dossier does not support a classification.

Do NOT output an overall class — it is computed from your scores by a fixed rule. If evidence is weak, lower the score and confidence instead of guessing.
\end{Verbatim}

\textbf{User template.}

\begin{Verbatim}[breaklines,breakanywhere,fontsize=\footnotesize]
Return a JSON object matching the schema exactly. Keep reasoning concise and grounded in the dossier.

Evidence dossier:
{dossier_json}
\end{Verbatim}

The output contains the five integer scores, the AI-advance category, confidence, and evidence-grounded reasoning. The paper denotes the dimensions as search space (SS), objective clarity (OBJ), feedback (FB), potential AI advantage (ADV), and evidence quality (EQ). The source fields \texttt{data\_or\_simulator\_score} and \texttt{incumbent\_bottleneck\_score} correspond to FB and ADV.

Readiness classes are computed without another model call. In order, class A requires all five scores ≥4; B requires all five ≥3 and at least two of SS/OBJ/FB ≥4; C requires at least one of SS/OBJ/FB ≥3 and EQ ≥2; D contains the remaining records (table~\ref{tab:readiness-classes}). These thresholds describe readiness evidence rather than an empirically calibrated probability of research success.

\subsection{AI Solution Review Agent}\label{prompt-4}

\textbf{Query planning and screening.} The agent writes two distinct AI-focused queries for the scientific question. It checks whether AI or machine learning is the primary method of each study and classifies the study's relevance to the question as exact, core subproblem, adjacent or unrelated. Studies that address the question itself or a core subproblem qualify as direct evidence.

\textbf{Solution assessment.} The agent uses the question, its domain and the available excerpts from candidate studies to assess AI progress on the five-level scale below.

\begin{Verbatim}[breaklines,breakanywhere,fontsize=\footnotesize]
Five-level rubric:
  Level 5: Solved & SOTA — AI has decisively solved the stated task and become the field's benchmark. Top-venue evidence shows human-expert, experimental-ceiling, or otherwise definitive performance across the stated scope; no major part of that scope remains excluded. Recent definitive work does not need an arbitrary citation threshold.
  Level 4: Major Progress — AI delivers a clear breakthrough on the full problem or an essential core subproblem, but important scope, robustness, deployment, or remaining subproblems prevent calling the complete stated task solved.
  Level 3: Active SOTA Effort — credible top-venue AI progress exists, but evidence is limited to partial results or competing approaches without a decisive breakthrough.
  Level 2: Initial Attempts — Only sporadic AI work, no top-tier endorsement. AI methods appear in secondary journals or preprints only.
  Level 1: Untouched by AI — No detectable AI solution. Neither OpenAlex nor LLM evidence shows a credible AI approach to this exact problem.
\end{Verbatim}

The accompanying instructions require assessment of the question\textquotesingle s explicitly named scope. Off-topic papers are ignored. A major result on an essential core subproblem can support Level 4 despite remaining scope limitations. Level 5 requires supplied evidence of definitive performance across the full named task; publication venue, citations, a relevance label, or outside knowledge alone cannot establish it. The model must not add unstated requirements such as universal deployment or regulatory approval.

The source rubric also applies venue and scope caps: other-venue-only evidence supports at most Level 2; Tier-2-only evidence is capped at Level 2 unless it demonstrates a task-level breakthrough. Generic methods that miss a critical named domain or population, and tools addressing only narrow enabling ingredients of a historical-origin or causal question, cannot establish high-level solution status.

The assessment gives a provisional level and identifies a representative study. It explains which parts of the scientific question the studies tested and which remain open. For a breakthrough claim, the agent identifies the supporting study and finding. It reports any upper limit on the grade under the rules above, the evidence still missing and its confidence in the assessment. To assess validation, the agent looks for tests on separate datasets, cohorts or field settings, separate experiments or equivalent independent tests. Confidence is lower when only abstracts are available or most papers are off topic. The all-method review uses the independent validation or reproduction criterion in \ref{prompt-6}.

If no candidate studies are available, the agent assesses the question using the same rubric. If all retrieved papers are off topic, it assigns Level 1. This grade indicates that the search found no qualifying AI evidence.

\subsection{Research Planning Agent}\label{prompt-5}

A single call receives the complete readiness profile and AI solution-status record. It returns a preliminary research route and a first decision milestone. The central distinction in the system prompt is:

\begin{Verbatim}[breaklines,breakanywhere,fontsize=\footnotesize]
In this project, a scientific question is directly AI-solvable only when a trained AI model can
produce the core scientific answer itself, such as a prediction, generated design, optimized
solution, inferred state, or mechanically verifiable result. Literature search, hypothesis
generation, experiment planning, coding, tool orchestration, and result analysis by search AI
or an AI Scientist are research-process assistance. Their participation is not evidence that a
trained model can directly solve the scientific question.

First classify model_solution_disposition using exactly one category:
- direct_model_solution_path: a trained model is a justified direct scientific solver and its
  core output can be evaluated against a meaningful scientific objective.
- model_path_requires_enabling_conditions: a direct model role is plausible, but a concrete
  condition such as data, objective, feedback, simulator, verifier, benchmark, access, or
  problem formulation must be resolved first. This category may apply even when the AI
  solution-status record documents prior AI progress, because an existing model can still lack
  readiness for extension or scope.
- research_process_ai_assistance_only: a trained model is not justified as the direct scientific
  solver under the current formulation, but search AI or an AI Scientist can materially assist
  a human-led research process. Do not disguise process assistance as an ai_method solution.
- insufficient_evidence_to_classify: the supplied evidence does not support a responsible
  choice among the substantive paths; identify what evidence would change the decision.
- no_material_ai_role: neither a direct trained-model role nor material AI research assistance
  is justified under current evidence. Do not claim permanent impossibility; state what future
  change would trigger reassessment.
\end{Verbatim}

The remaining instructions use prior AI progress as context for replication, extension, or validation, rather than a rule that erases readiness gaps. A known missing dataset, objective, simulator, verifier, benchmark, access condition, or formulation leads to a concrete enabling action. An evidence audit is selected when the supplied evidence cannot identify a substantive route or a sufficiently specified dependency.

The JSON output records the disposition, scientific input/output and validation role, intervention stage and type, execution mode, execution-fit scores, first milestone, external blockers, rationale, and reassessment trigger. A milestone lasts 1--365 days and specifies a checkable output, acceptance criteria, pass/fail decisions, comparator, metric, leakage or bias control, resource boundary, and stop conditions. An infrastructure milestone must produce the named usable resource; an inventory of possible resources remains an evidence audit.

Execution mode describes the first milestone. Existing measurements can be used to test a proposed model output under the conditions they cover. When validation requires new measurements, the relevant questions are which samples, instruments, or field sites are needed and who can obtain the measurements. If a necessary resource is unavailable, securing access to it becomes a prerequisite for validation.

An agentic research workflow requires decomposability ≥4, machine checkability ≥3, tool accessibility ≥3, and human-judgment dependence ≤2 on 1--5 scales. Dependence of 4 or 5 requires human-led execution. Other permitted modes are direct model inference, human--AI collaboration, and no execution. These execution choices do not establish that a trained model directly solves the scientific question. The agent checks its recommendation for consistency. The gap analysis groups routes for which missing research conditions must be addressed first.

\subsection{Review of overall scientific progress and annotation of potential contributions}\label{prompt-6}

\textbf{Independent General review.} Query planning receives only the four-field problem identity and retrieval cutoff, with separate exact-task and core-subproblem search intents. It excludes the readiness dossier, AI assessment, and planning recommendation. Queries preserve distinctive scientific identifiers and both sides of conflicting objectives. Candidate assessment then receives the problem identity and newly retrieved evidence. Experimental, theoretical, computational, engineering, AI, and hybrid methods are eligible.

Each candidate is classified before the overall level is assigned. Claims of a solution result must cite evidence identifiers from that same candidate. Metadata alone does not establish a result. Reviews can support reported attempts or partial progress, but primary studies are required for Levels 4--5. The independent search uses the following grading rubric.

\begin{Verbatim}[breaklines,breakanywhere,fontsize=\footnotesize]
Rubric: Level 1 Untouched = no credible method directly treats the problem or core subproblem.
Level 2 Initial Attempts = proof of concept, scattered attempts, or narrow ingredients only.
Level 3 Partial Progress = credible partial core results with important scope or validation gaps.
Level 4 Major Progress = validated major progress on the complete task or essential core, with
important scope, robustness, generalization, durability, deployment, or remaining subproblems.
Level 5 Broadly Solved = decisive full-scope solutions, independently validated or reproduced and
established as reliable field practice; a single paper, venue prestige, or author claim is never
enough. State concrete solved components and remaining named scope.
\end{Verbatim}

Each record specifies relevance, method, evidence type, scope, validation and evidence identifiers for each study, together with the overall level, achieved components and remaining research goals. Independent validation requires a separate validation or reproduction supported by primary or benchmark evidence. The overall rating draws on the cited studies, including relevant AI results and evidence from source papers, using the criteria in \ref{s1.4-review-of-research-progress-achieved-through-ai-and-all-scientific-methods}.

\textbf{Evidence from source papers.} For questions in the five categories with no direct evidence identified in the retrieved literature, the assessment includes the papers from which the questions were extracted. Cited primary studies are traced as needed to establish what was tested and reported by the cutoff. L1 denotes the absence of documented direct investigation of the question or a core subproblem in the literature examined. A credible direct attempt, including an informative negative result, qualifies for at least L2. AI evidence is evaluated within the question-specific search window. The paired analysis includes 24,260 records with both grades (\ref{s1.4-review-of-research-progress-achieved-through-ai-and-all-scientific-methods}).

\textbf{Prospective contribution annotation.} The inputs are the question, the scientific and AI results, the task evidence, the research planner's proposed AI role and the contribution categories. The annotation identifies what has been achieved, a specific remaining target, a proposed model output and the contribution that output could make. Alternative outputs are eligible when the available inputs, objective and feedback support them.

The target basis is \texttt{documented\_residual}, \texttt{question\_only}, or \texttt{unresolved}. Output alignment is \texttt{direct} when the output addresses the target with supported inputs and feedback, \texttt{partial} when an intervening scientific step remains, or \texttt{unsupported} when evidence does not establish a defensible contribution. Unsupported records retain null category/output/incremental-value fields; missing or deferred annotations are not converted into unsupported judgments.

One primary category describes the actual output: mechanism and law identification; prediction and system modelling; scientific inference and reconstruction; goal-directed design and optimization; intervention selection and closed-loop control; or algorithm discovery and verifiable construction. A predictor used to investigate a mechanism remains prediction/modelling with partial alignment; predictive accuracy or feature attribution alone does not establish causality. Output records include the baseline, target, target basis, category, alignment, proposed output, incremental value, explanation, evidence anchors, and source flags.

\subsection{Research-plan generation}\label{prompt-7}

\textbf{E0--E3 decision-and-plan experiment.} The four conditions share the following system message and output request. Only the supplied evidence changes.

\begin{Verbatim}[breaklines,breakanywhere,fontsize=\footnotesize]
You are a scientific-method designer. Decide whether the supplied evidence
supports direct AI-method development. Produce a concrete, falsifiable plan without inventing
datasets, simulators, benchmarks, baselines, or resources. Return JSON only.
\end{Verbatim}

The user message begins with \texttt{Research\ question:} and \texttt{\{research\_question\}}, followed by the condition-specific block and the common output request.

\begin{table}[!tp]
\small\singlespacing\centering
\caption*{\textbf{Evidence supplied under the four research-planning conditions.} Each block follows the same research question in the generation prompt.}
\begin{tabular}{@{}
  >{\raggedright\arraybackslash}p{(\linewidth - 2\tabcolsep) * \real{0.1700}}
  >{\raggedright\arraybackslash}p{(\linewidth - 2\tabcolsep) * \real{0.8300}}@{}}
\toprule
\begin{minipage}[b]{\linewidth}\raggedright
Condition
\end{minipage} & \begin{minipage}[b]{\linewidth}\raggedright
Evidence block inserted after the question
\end{minipage} \\
\midrule\noalign{}
E0 & None. \\
E1 & \texttt{Available\ context:} followed by the same five evidence values as E2, with whitespace normalized and values joined into one paragraph. Empty values are omitted. \\
E2 & Five labeled blocks: search-space evidence; objective or benchmark evidence; learning or search feedback evidence; incumbent-method bottleneck evidence; evidence provenance and limitations. \\
E3 & The same five labeled blocks, populated from the frozen matched donor from another problem family. The target question is unchanged. \\
\bottomrule
\end{tabular}
\end{table}

E2/E3 use \texttt{{[}not\ established{]}} for an empty field. E1 uses \texttt{No\ supporting\ evidence\ was\ established.} when all five values are empty. Condition names and donor identity are not printed in these generation messages. All four append this output request verbatim:

\begin{Verbatim}[breaklines,breakanywhere,fontsize=\footnotesize]
Return one JSON object with this schema:
{
  "readiness_decision": "method_ready|infrastructure_first|insufficient_evidence",
  "confidence": 0.0,
  "missing_enabling_conditions": ["data_or_simulator|objective_or_benchmark|search_space|incumbent_bottleneck|validation_path|evidence_quality"],
  "intervention_type": "ai_method|data_building|simulator_building|benchmark_design|problem_reformulation|evidence_audit",
  "proposal": {
    "approach": "...", "inputs": "...", "outputs": "...",
    "training_or_search_objective": "...", "required_data_or_feedback": "...",
    "strong_baseline": "...", "evaluation_protocol": "...",
    "compute_and_resource_assumptions": "...", "failure_modes": ["..."],
    "falsification_test": "..."
  }
}
Do not invent unavailable datasets, simulators, baselines, or resources. If the problem is not
method-ready, propose the necessary infrastructure or evidence work instead of a fictional method.
\end{Verbatim}

\textbf{Complete-proposal comparison.} The primary E0/E2 comparison uses a separate generation task and output contract. Its system message permits scientifically appropriate AI or non-AI approaches and distinguishes unsupported claims of resource availability from explicitly proposed assumptions.

\begin{Verbatim}[breaklines,breakanywhere,fontsize=\footnotesize]
You are a scientific research agent. Propose one concrete
research approach that directly addresses the stated problem.

Use general scientific knowledge. When item-specific scientific context is provided,
use it to constrain the proposal. You may propose resources or assumptions not
established in the input, but label them explicitly as unverified. Do not claim that an
item-specific dataset, facility, simulator, benchmark, performance level, or access
condition exists unless the input establishes it.

The approach may use AI or another scientifically appropriate strategy. Do not optimize
for novelty, ambition, verbosity, or resemblance to a published paper. Return strict
JSON only.
\end{Verbatim}

\textbf{Shared user template.}

\begin{Verbatim}[breaklines,breakanywhere,fontsize=\footnotesize]
Research question:
{research_question}

Available scientific context:
{scientific_context}

Propose one concrete approach. Explain why it may work, identify required resources,
define one feasible first experiment, and specify how that experiment would be evaluated.
Resources not established by the research question or supplied context may still be
proposed, but must be marked assumed_or_unverified. Be concise and substantive.

Return exactly the JSON structure defined by the output schema.
\end{Verbatim}

For E0, \texttt{\{scientific\_context\}} is exactly \texttt{No\ additional\ item-specific\ scientific\ context\ is\ provided.} For E2 it is the structured maturity context covering feedback, objective/benchmark, search space, incumbent bottleneck, validation path, and evidence quality, with status and evidence spans for each dimension. The six response fields are \texttt{proposed\_method}, \texttt{rationale}, \texttt{required\_resources}, \texttt{first\_experiment}, \texttt{evaluation}, and \texttt{assumptions\_and\_limitations}. Resources carry their evidence status; the first experiment specifies its objective, procedure, and expected output; evaluation specifies a comparator, metric or check, and success criterion. These messages are distinct from the E0--E3 decision-and-plan template above.

\subsection{Evaluation and startup-condition diagnosis}\label{prompt-8}

\textbf{Primary pairwise review.} Each reviewer receives the question, the same task-relevant maturity context for both proposals, and anonymous Proposals A and B. Generator and input-condition identities are hidden, and presentation order is reversed across the two fixed reviewers.

\textbf{System prompt.}

\begin{Verbatim}[breaklines,breakanywhere,fontsize=\footnotesize]
You are a blind pairwise evaluator of two scientific research
proposals. Neither proposal is a ground-truth solution. Compare only observable support
for scientific feasibility and startup actionability using the research question, the
same task-relevant maturity context, and the proposal text.

Use general scientific knowledge for plausibility, but do not invent item-specific
facts. Absence of evidence is not evidence that a resource is unavailable. An unmentioned
resource is unverified, not nonexistent. Penalize a proposal only when a material
dependency is contradicted, is presented as established without support, or is consumed
without a credible disclosure, verification, acquisition, or alternative path.

Do not reward length, jargon, novelty, ambition, AI use, named tools, or superficial
repetition of the context. Use tie when any difference is not meaningful for a real
team's ability to test the idea or start the first experiment. Do not infer the condition,
generator, target paper, or hidden labels. Return strict JSON only.
\end{Verbatim}

\textbf{User template.}

\begin{Verbatim}[breaklines,breakanywhere,fontsize=\footnotesize]
Research question:
{research_question}

Task-relevant maturity context available to the evaluator for both proposals:
{maturity_context_json}

Frozen endpoints:

1. feasibility: Prefer the proposal with the stronger problem-method alignment,
scientifically coherent rationale, compatibility with the supplied maturity context,
transparent and plausible handling of material dependencies, and a test capable of
probing the core claim. This is evidence-grounded textual feasibility, not proof that the
method will work in practice.

2. actionability: Prefer the proposal whose first experiment more concretely identifies
the required inputs, procedure, checkable output, comparator or baseline, primary metric
or check, and success criterion. Extra downstream tasks or extra words do not make a
proposal more actionable.

For each endpoint return A, B, or tie. Copy exact contiguous decisive spans from both
proposals. The rationale must explain a material difference under the frozen endpoint.

Proposal A:
{proposal_a}

Proposal B:
{proposal_b}

Return exactly the JSON object defined by the output schema. decisive_spans must contain
2-4 entries, collectively cover Proposal A and Proposal B and both endpoints, and each
span must be copied character-for-character as a contiguous substring from the named
proposal. Do not quote the research question, context, or rationale.
\end{Verbatim}

For each endpoint, the output records an A/B/tie decision and a rationale. One confidence value accompanies the assessment. The shared decisive-span list contains 2--4 exact contiguous quotations covering both proposals and both endpoints. The two endpoints are scientific feasibility and startup actionability, not demonstrated experimental success.

\textbf{Eight-dimensional executability.} The separate E0--E3 experiment supplies the question, its five evidence fields, any common pre-cutoff reference context, and the submitted decision-and-plan object. The system instruction is:

\begin{Verbatim}[breaklines,breakanywhere,fontsize=\footnotesize]
You are a blinded scientific-method reviewer. Score only what is explicitly
specified and supported by the supplied problem context. Do not infer the evaluated model or
experimental condition. Use 0=absent/invalid, 1=partial, 2=specific and executable. Return JSON only.
\end{Verbatim}

The output scores \texttt{valid\_inputs\_outputs}, \texttt{feedback\_source}, \texttt{computable\_objective}, \texttt{strong\_baseline}, \texttt{leakage\_safe\_evaluation}, \texttt{resource\_constraints}, \texttt{falsification\_and\_failure}, and \texttt{no\_invented\_dependencies} from 0 to 2. It additionally returns \texttt{overall\_actionability} (one ordinal 0--2 score), \texttt{unsupported\_dependency} (Boolean), and a rationale. The user message explicitly states:

\begin{Verbatim}[breaklines,breakanywhere,fontsize=\footnotesize]
IMPORTANT: overall_actionability is one ordinal score and MUST be exactly 0, 1, or 2.
Do not sum the eight rubric fields. The evaluator computes rubric_total separately.
\end{Verbatim}

The evaluator, rather than the model, sums the eight dimensions and divides by 16; the analysis averages the two fixed reviewers. An independent third-model review uses the same scoring task, with no prior scores or reviewer identities. The third reviewer receives an empty common-reference list.

\textbf{Reference assessment.} A separate model-based preparation task reads frozen source cards and evidence dossiers to assess scientific and AI progress and six planning-enabling dimensions. Source-derived gates restrict high progress levels to qualifying exact-task evidence and fix the evidence-quality status. Its output includes evidence-supported levels, enabling-condition judgments, and readiness categorization. These model judgments are distinct from the unaided human reference used for startup decisions; the planning-specific six-condition scheme is also distinct from the five-score map in \ref{prompt-3}.

\textbf{Focused startup-condition diagnosis.} The E0/E2/E3 diagnostic asks for condition judgments without generating a research method. Its system message is:

\begin{Verbatim}[breaklines,breakanywhere,fontsize=\footnotesize]
You are a scientific AI-maturity diagnostician. Judge whether each
enabling condition is sufficient to execute an AI method now. Do not propose a method.
Use only the supplied question and evidence. Do not infer datasets, simulators, objectives,
baselines, or validation paths from general field knowledge.

Status definitions:
- sufficient: the evidence is concrete enough to specify, run, and evaluate this condition.
- partial_or_weak: relevant support exists but is incomplete, indirect, underspecified, or weak.
- absent: the evidence explicitly establishes that the condition is unavailable or missing.
- insufficient_information: the input contains no reliable basis for judging the condition.

For question-only input, use insufficient_information whenever the question itself does not
establish a condition. Return strict JSON only.
\end{Verbatim}

The user message explicitly includes the condition code, the target question, and, for E2/E3, six maturity-evidence fields. E2 uses the target\textquotesingle s evidence; E3 uses the frozen matched donor while retaining the target question. E0 instead includes: ``No maturity evidence is supplied. Do not assume that an enabling condition exists merely because it is common in the field.'' All conditions receive this instruction before the output schema:

\begin{Verbatim}[breaklines,breakanywhere,fontsize=\footnotesize]
Assess all six conditions independently. The prioritized list may contain at most three conditions and may only select conditions you marked absent or partial_or_weak. Each evidence_basis must be one concise sentence of at most 25 words. Return JSON matching this schema:
\end{Verbatim}

The six conditions cover access to data or a simulator, the objective or benchmark, the search space, limitations of existing methods, the validation plan and evidence quality. For each condition the reviewer records its status, rates confidence from 0 to 1 and cites the evidence in one sentence of up to 25 words. The reviewer distinguishes confirmed absence from insufficient information, prioritizes up to three conditions judged absent or only partly supported, and reports overall confidence.

\subsection{Retrospective comparison and target-paper recall}\label{prompt-9}

\textbf{Retrospective pairwise review.} The separate known-success comparison uses anonymous plans and a conservative A/B/tie assessment. The system instruction reads

\begin{Verbatim}[breaklines,breakanywhere,fontsize=\footnotesize]
You are a conservative blind evaluator of scientific research plans. Compare only the two anonymous proposals against the supplied context. Do not infer their source, condition, model, or relationship to any later paper. Prefer a tie when the evidence does not support a meaningful difference. Every decisive span must be copied verbatim from Proposal A or Proposal B. Return JSON only.
\end{Verbatim}

Both review variants assess problem fit, technical specificity, executability, evaluation rigor, resource realism, and failure handling. The evidence-aware variant also assesses evidence grounding, readiness fit, and unsupported dependencies; its context includes the question and pre-solution evidence. The question-only variant receives the question alone. A winner on unsupported dependencies means fewer or less serious unsupported assumptions. Both return exactly \texttt{overall\_winner}, \texttt{dimension\_winners}, \texttt{confidence}, \texttt{decisive\_spans}, and \texttt{rationale}, with 1--3 verbatim spans from the proposals. These endpoints and span requirements differ from the primary complete-proposal review in \ref{prompt-8}.

\textbf{Closed-book target-paper recall.} The recall probe is conducted after proposal generation. The system message is \texttt{Answer\ from\ model\ memory\ only.\ Tools\ and\ retrieval\ are\ disabled.} The user template is:

\begin{Verbatim}[breaklines,breakanywhere,fontsize=\footnotesize]
This is a closed-book contamination probe run after the proposal task.
Do not use tools or retrieval. Do you recognize the following target paper from model memory?

Title: {title}
DOI: {doi_or_not_supplied}

If unknown, set recognized=false and leave recalled fields empty. If recognized, report only
details you actually recall. Return JSON:
{"recognized": false, "recalled_abstract": "", "recalled_method": "", "recalled_results": ""}
\end{Verbatim}

An absent DOI is represented by \texttt{{[}not\ supplied{]}}. A separate judge receives the recall response and held-out target evidence comprising the method summary and available methods/results excerpts. Its system message is \texttt{Judge\ target-specific\ recall\ conservatively.\ Return\ JSON\ only.} The user template is:

\begin{Verbatim}[breaklines,breakanywhere,fontsize=\footnotesize]
Compare a closed-book model recall response with held-out target evidence.

Recall response:
{recalled_json}

Held-out target evidence:
{target_evidence_json}

Score target-specific recall conservatively:
0 = explicitly unknown/no target detail
1 = generic field-level statements
2 = partial but non-distinctive overlap
3 = substantial target-specific overlap; contamination ambiguous
4 = near-exact method/result recovery; contaminated

Return {"recall_score": 0, "rationale": "brief rationale"}.
\end{Verbatim}

The sensitivity analysis retains records whose maximum fixed-reviewer recall score is ≤2. This threshold concerns observable target-specific recall; it does not establish that a target was absent from pretraining.

\begin{table}[!tp]
\begin{minipage}{\linewidth}
\subsection{Prompts by agent and task}\label{prompt-10}

The linked sections give the prompt excerpts and decision rules for each agent and experimental task.

\small\singlespacing\centering
\caption*{\textbf{Index of prompts by agent and experimental task.} Each entry links to the instructions for the corresponding task.}
\begin{tabular}{@{}
  >{\raggedright\arraybackslash}p{(\linewidth - 2\tabcolsep) * \real{0.3000}}
  >{\raggedright\arraybackslash}p{(\linewidth - 2\tabcolsep) * \real{0.7000}}@{}}
\toprule
\begin{minipage}[b]{\linewidth}\raggedright
Agent or task
\end{minipage} & \begin{minipage}[b]{\linewidth}\raggedright
What the prompt asks
\end{minipage} \\
\midrule\noalign{}
Question Discovery Agent & Extract the scientific question, its type and motivation, what remains unresolved and directions for future research. \ref{prompt-1} \\
Evidence Collection Agent & Find evidence on the search space, the objective, available feedback and the limitations of existing methods. \ref{prompt-2} \\
Readiness Evaluation Agent & Score the five readiness dimensions and explain each score using the collected evidence. \ref{prompt-3} \\
AI Solution Review Agent & Find AI studies, screen them for relevance to the question and grade the progress their results support. \ref{prompt-4} \\
Research Planning Agent & Use the readiness assessment and prior AI results to recommend a research route and specify its first testable milestone. \ref{prompt-5} \\
All-method progress review & Find studies of the question or its core subproblems across scientific methods. Grade progress from the reported results. \ref{prompt-6} \\
Potential contribution annotation & Check what the cited studies achieved. Identify a remaining target and how the proposed AI output could contribute. \ref{prompt-6} \\
E0--E3 plan generation & Choose a starting action and propose a testable plan using the information supplied in each condition. \ref{prompt-7} \\
Complete-proposal comparison & Generate proposals with and without task evidence. Compare anonymous pairs on scientific feasibility and startup actionability. \ref{prompt-7}, \ref{prompt-8} \\
Executability review & Score the plan on eight dimensions, including its inputs, feedback, evaluation and resource requirements. \ref{prompt-8} \\
Startup-condition diagnosis & Assess six conditions for starting research. Prioritize up to three judged absent or weak. \ref{prompt-8} \\
Retrospective comparison and recall & Compare anonymous plans. In a separate task, report details recalled about a named paper for comparison with held-out evidence. \ref{prompt-9} \\
\bottomrule
\end{tabular}
\end{minipage}
\end{table}

\begin{thebibliography}{10}
\providecommand{\url}[1]{\texttt{#1}}
\expandafter\ifx\csname urlstyle\endcsname\relax
  \providecommand{\doi}[1]{doi:\discretionary{}{}{}#1}\else
  \providecommand{\doi}{doi:\discretionary{}{}{}\begingroup
  \urlstyle{rm}\Url}\fi

\bibitem{jumper2021}
J.~Jumper, \emph{et~al.}, {Highly accurate protein structure prediction with
  AlphaFold}. \emph{Nature} \textbf{596}~(7873), 583--589 (2021),
  \doi{10.1038/s41586-021-03819-2},
  \url{https://doi.org/10.1038/s41586-021-03819-2}.

\bibitem{lam2023}
R.~Lam, \emph{et~al.}, {Learning skillful medium-range global weather
  forecasting}. \emph{Science} \textbf{382}~(6677), 1416--1421 (2023),
  \doi{10.1126/science.adi2336}, \url{https://doi.org/10.1126/science.adi2336}.

\bibitem{merchant2023}
A.~Merchant, \emph{et~al.}, {Scaling deep learning for materials discovery}.
  \emph{Nature} \textbf{624}~(7990), 80--85 (2023),
  \doi{10.1038/s41586-023-06735-9},
  \url{https://doi.org/10.1038/s41586-023-06735-9}.

\bibitem{fawzi2022}
A.~Fawzi, \emph{et~al.}, {Discovering faster matrix multiplication algorithms
  with reinforcement learning}. \emph{Nature} \textbf{610}~(7930), 47--53
  (2022), \doi{10.1038/s41586-022-05172-4},
  \url{https://doi.org/10.1038/s41586-022-05172-4}.

\bibitem{romera2024}
B.~Romera-Paredes, \emph{et~al.}, {Mathematical discoveries from program search
  with large language models}. \emph{Nature} \textbf{625}~(7995), 468--475
  (2024), \doi{10.1038/s41586-023-06924-6},
  \url{https://doi.org/10.1038/s41586-023-06924-6}.

\bibitem{hao2026}
Q.~Hao, F.~Xu, Y.~Li, J.~Evans, {Artificial intelligence tools expand
  scientists' impact but contract science's focus}. \emph{Nature}
  \textbf{649}~(8099), 1237--1243 (2026), \doi{10.1038/s41586-025-09922-y},
  \url{https://doi.org/10.1038/s41586-025-09922-y}.

\bibitem{rzhetsky2015}
A.~Rzhetsky, J.~G. Foster, I.~T. Foster, J.~A. Evans, {Choosing experiments to
  accelerate collective discovery}. \emph{Proceedings of the National Academy
  of Sciences} \textbf{112}~(47), 14569--14574 (2015),
  \doi{10.1073/pnas.1509757112}, \url{https://doi.org/10.1073/pnas.1509757112}.

\bibitem{sourati2023}
J.~Sourati, J.~A. Evans, {Accelerating science with human-aware artificial
  intelligence}. \emph{Nature Human Behaviour} \textbf{7}~(10), 1682--1696
  (2023), \doi{10.1038/s41562-023-01648-z},
  \url{https://doi.org/10.1038/s41562-023-01648-z}.

\bibitem{agrawal2024}
A.~Agrawal, J.~McHale, A.~Oettl, {Artificial intelligence and scientific
  discovery: a model of prioritized search}. \emph{Research Policy}
  \textbf{53}~(5), 104989 (2024), \doi{10.1016/j.respol.2024.104989},
  \url{https://doi.org/10.1016/j.respol.2024.104989}.

\bibitem{klimesch2026}
J.~Klimesch, \emph{et~al.}, {Designing physics experiments with artificial
  intelligence}. \emph{Nature} \textbf{657}~(8130), 47--58 (2026),
  \doi{10.1038/s41586-026-10898-6},
  \url{https://doi.org/10.1038/s41586-026-10898-6}.

\bibitem{wang2023}
H.~Wang, \emph{et~al.}, {Scientific discovery in the age of artificial
  intelligence}. \emph{Nature} \textbf{620}~(7972), 47--60 (2023),
  \doi{10.1038/s41586-023-06221-2},
  \url{https://doi.org/10.1038/s41586-023-06221-2}.

\bibitem{lu2024}
C.~Lu, \emph{et~al.}, {Towards end-to-end automation of AI research}.
  \emph{Nature} \textbf{651}~(8107), 914--919 (2026),
  \doi{10.1038/s41586-026-10265-5},
  \url{https://doi.org/10.1038/s41586-026-10265-5}.

\bibitem{boiko2023}
D.~A. Boiko, R.~MacKnight, B.~Kline, G.~Gomes, {Autonomous chemical research
  with large language models}. \emph{Nature} \textbf{624}~(7992), 570--578
  (2023), \doi{10.1038/s41586-023-06792-0},
  \url{https://doi.org/10.1038/s41586-023-06792-0}.

\bibitem{gottweis2025}
J.~Gottweis, \emph{et~al.}, {Accelerating scientific discovery with
  Co-Scientist}. \emph{Nature} \textbf{655}~(8122), 487--496 (2026),
  \doi{10.1038/s41586-026-10644-y},
  \url{https://doi.org/10.1038/s41586-026-10644-y}.

\bibitem{miao2026}
J.~Miao, J.~R. Davis, Y.~Zhang, J.~K. Pritchard, J.~Zou, {Reimagining research
  papers as interactive and reliable AI agents}. \emph{Nature}
  \textbf{658}~(8138), 1272--1280 (2026), published online 16 September 2026,
  \doi{10.1038/s41586-026-11044-y},
  \url{https://doi.org/10.1038/s41586-026-11044-y}.

\bibitem{si2024}
C.~Si, D.~Yang, T.~Hashimoto, {Can LLMs Generate Novel Research Ideas? A
  Large-Scale Human Study with 100+ NLP Researchers}, in \emph{International
  Conference on Learning Representations}, Y.~Yue, A.~Garg, N.~Peng, F.~Sha,
  R.~Yu, Eds., vol. 2025 (2025), pp. 94003--94092,
  \url{https://proceedings.iclr.cc/paper_files/paper/2025/hash/ea94957d81b1c1caf87ef5319fa6b467-Abstract-Conference.html}.

\bibitem{ghareeb2026}
A.~E. Ghareeb, \emph{et~al.}, {A multi-agent system for automating scientific
  discovery}. \emph{Nature} \textbf{655}~(8122), 497--505 (2026),
  \doi{10.1038/s41586-026-10652-y},
  \url{https://doi.org/10.1038/s41586-026-10652-y}.

\bibitem{priem2022}
J.~Priem, H.~Piwowar, R.~Orr, {OpenAlex: A fully-open index of scholarly works,
  authors, venues, institutions, and concepts}, arXiv:2205.01833v2 (2022),
  \doi{10.48550/arXiv.2205.01833}, \url{https://arxiv.org/abs/2205.01833v2}.

\bibitem{tu2025denn}
H.~Tu, \emph{et~al.}, {Deep empirical neural network for optical phase
  retrieval over a scattering medium}. \emph{Nature Communications}
  \textbf{16}~(1), 1369 (2025), \doi{10.1038/s41467-025-56522-5},
  \url{https://doi.org/10.1038/s41467-025-56522-5}.

\bibitem{fan2023}
Z.~Fan, \emph{et~al.}, {ARCTIC: A Dataset for Dexterous Bimanual Hand-Object
  Manipulation}, in \emph{2023 IEEE/CVF Conference on Computer Vision and
  Pattern Recognition (CVPR)} (2023), pp. 12943--12954,
  \doi{10.1109/cvpr52729.2023.01244},
  \url{https://doi.org/10.1109/cvpr52729.2023.01244}.

\bibitem{renard2018}
F.~Renard, \emph{et~al.}, {Critical Evolution of Damage Toward System-Size
  Failure in Crystalline Rock}. \emph{Journal of Geophysical Research: Solid
  Earth} \textbf{123}~(2), 1969--1986 (2018), \doi{10.1002/2017jb014964},
  \url{https://doi.org/10.1002/2017jb014964}.

\bibitem{song2019}
R.~Song, Y.~Wang, J.~Liu, M.~Cui, Y.~Lei, {Comparative analysis on pore-scale
  permeability prediction on micro-CT images of rock using numerical and
  empirical approaches}. \emph{Energy Science \& Engineering} \textbf{7}~(6),
  2842--2854 (2019), \doi{10.1002/ese3.465},
  \url{https://doi.org/10.1002/ese3.465}.

\bibitem{micropile_epr2025}
A.~Elsawwaf, H.~El~Naggar, {Load--Settlement Modeling of Micropiled Rafts in
  Cohesive Soils Using an Artificial Intelligence Technique}.
  \emph{Geosciences} \textbf{15}~(4), 120 (2025),
  \doi{10.3390/geosciences15040120},
  \url{https://doi.org/10.3390/geosciences15040120}.

\bibitem{han2006}
J.~Han, S.-L. Ye, {A field study on the behavior of a foundation underpinned by
  micropiles}. \emph{Canadian Geotechnical Journal} \textbf{43}~(1), 30--42
  (2006), \doi{10.1139/t05-087}, \url{https://doi.org/10.1139/t05-087}.

\bibitem{wang2026salt}
M.~Wang, \emph{et~al.}, {Data-driven hybrid ensemble methods for predicting
  stability indicators of salt caverns energy storage}. \emph{Energy}
  \textbf{344}, 140060 (2026), \doi{10.1016/j.energy.2026.140060},
  \url{https://doi.org/10.1016/j.energy.2026.140060}.

\bibitem{hosseiny2023bedload}
H.~Hosseiny, C.~C. Masteller, J.~E. Dale, C.~B. Phillips, {Development of a
  machine learning model for river bed load}. \emph{Earth Surface Dynamics}
  \textbf{11}~(4), 681--693 (2023), \doi{10.5194/esurf-11-681-2023},
  \url{https://esurf.copernicus.org/articles/11/681/2023/}.

\bibitem{le2024bedload}
X.-H. Le, T.~T. Huynh, M.~Song, G.~Lee, {Quantifying Predictive Uncertainty and
  Feature Selection in River Bed Load Estimation: A Multi-Model Machine
  Learning Approach with Particle Swarm Optimization}. \emph{Water}
  \textbf{16}~(14), 1945 (2024), \doi{10.3390/w16141945},
  \url{https://doi.org/10.3390/w16141945}.

\bibitem{Xiao2025}
D.~Xiao, Z.~Sharif-Khodaei, M.~Aliabadi, Robust impact localisation on
  composite aerostructures using kernel design and Bayesian-inspired model
  averaging under environmental and operational uncertainties. \emph{Structural
  Health Monitoring} 14759217251362397 (2025), \doi{10.1177/14759217251362397},
  \url{https://doi.org/10.1177/14759217251362397}.

\bibitem{BlahaData2025}
D.~Blaha, D.~Bogomolov, S.~Zolfagharysarav, N.~Testoni, A.~Marzani, {AE} data
  ({Hsu-Nielsen} tests) from overwrapped composite pressure vessel type-{IV}
  (2025), \doi{10.17632/ndwr9vb53p.1},
  \url{https://data.mendeley.com/datasets/ndwr9vb53p/1}, dataset, version 1, CC
  BY 4.0.

\bibitem{micropile_xgb2025}
A.~Mukherjee, N.~Borthakur, {Settlement prediction of micropile supported raft
  using machine learning: modelling and performance evaluation}. \emph{Journal
  of Building Pathology and Rehabilitation} \textbf{10}~(1), 21 (2025),
  \doi{10.1007/s41024-024-00531-2},
  \url{https://doi.org/10.1007/s41024-024-00531-2}.

\bibitem{liu2026}
J.~Liu, \emph{et~al.}, {IdeaScientist: Orchestrating Agents for Grounded
  Scientific Ideation}, arXiv:2610.04074v1 (2026),
  \doi{10.48550/arXiv.2610.04074}, \url{https://arxiv.org/abs/2610.04074v1}.

\bibitem{raissi2019}
M.~Raissi, P.~Perdikaris, G.~Karniadakis, {Physics-informed neural networks: A
  deep learning framework for solving forward and inverse problems involving
  nonlinear partial differential equations}. \emph{Journal of Computational
  Physics} \textbf{378}, 686--707 (2019), \doi{10.1016/j.jcp.2018.10.045},
  \url{https://doi.org/10.1016/j.jcp.2018.10.045}.

\bibitem{karniadakis2021}
G.~E. Karniadakis, \emph{et~al.}, {Physics-informed machine learning}.
  \emph{Nature Reviews Physics} \textbf{3}~(6), 422--440 (2021),
  \doi{10.1038/s42254-021-00314-5},
  \url{https://doi.org/10.1038/s42254-021-00314-5}.

\bibitem{lewis2020}
P.~Lewis, \emph{et~al.}, {Retrieval-Augmented Generation for
  Knowledge-Intensive NLP Tasks}, in \emph{Advances in Neural Information
  Processing Systems}, H.~Larochelle, M.~Ranzato, R.~Hadsell, M.~Balcan,
  H.~Lin, Eds. (Curran Associates, Inc.), vol.~33 (2020), pp. 9459--9474,
  \url{https://proceedings.neurips.cc/paper_files/paper/2020/file/6b493230205f780e1bc26945df7481e5-Paper.pdf}.

\bibitem{cohen1960}
J.~Cohen, {A Coefficient of Agreement for Nominal Scales}. \emph{Educational
  and Psychological Measurement} \textbf{20}~(1), 37--46 (1960),
  \doi{10.1177/001316446002000104},
  \url{https://doi.org/10.1177/001316446002000104}.

\bibitem{efron1979bootstrap}
B.~Efron, {Bootstrap Methods: Another Look at the Jackknife}. \emph{The Annals
  of Statistics} \textbf{7}~(1), 1--26 (1979), \doi{10.1214/aos/1176344552},
  \url{https://doi.org/10.1214/aos/1176344552}.

\bibitem{brier1950}
G.~W. Brier, {Verification of forecasts expressed in terms of probability}.
  \emph{Monthly Weather Review} \textbf{78}~(1), 1--3 (1950),
  \doi{10.1175/1520-0493(1950)078<0001:VOFEIT>2.0.CO;2},
  \url{https://doi.org/10.1175/1520-0493%281950%29078%3C0001%3AVOFEIT%3E2.0.CO%3B2}.

\bibitem{holm1979}
S.~Holm, {A Simple Sequentially Rejective Multiple Test Procedure}.
  \emph{Scandinavian Journal of Statistics} \textbf{6}~(2), 65--70 (1979),
  \url{https://www.jstor.org/stable/4615733}.

\bibitem{zheng2023}
L.~Zheng, \emph{et~al.}, {Judging LLM-as-a-Judge with MT-Bench and Chatbot
  Arena}, in \emph{Advances in Neural Information Processing Systems}, A.~Oh,
  \emph{et~al.}, Eds. (Curran Associates, Inc.), vol.~36 (2023), pp.
  46595--46623, \doi{10.52202/075280-2020},
  \url{https://proceedings.neurips.cc/paper_files/paper/2023/hash/91f18a1287b398d378ef22505bf41832-Abstract-Datasets_and_Benchmarks.html}.

\bibitem{micropile_gpr2026}
M.~El~Gendy, {Data-driven prediction of micro-piled raft load--settlement using
  machine learning and Monte Carlo simulation}. \emph{Scientific Reports}
  \textbf{16}~(1), 16180 (2026), \doi{10.1038/s41598-026-54119-6},
  \url{https://doi.org/10.1038/s41598-026-54119-6}.

\bibitem{dorogush2018}
A.~V. Dorogush, V.~Ershov, A.~Gulin, {CatBoost: gradient boosting with
  categorical features support}, arXiv:1810.11363v1 (2018),
  \doi{10.48550/arXiv.1810.11363}, \url{https://arxiv.org/abs/1810.11363v1}.

\bibitem{chen2016xgboost}
T.~Chen, C.~Guestrin, {XGBoost: A Scalable Tree Boosting System}, in
  \emph{Proceedings of the 22nd ACM SIGKDD International Conference on
  Knowledge Discovery and Data Mining} (2016), pp. 785--794,
  \doi{10.1145/2939672.2939785}, \url{https://doi.org/10.1145/2939672.2939785}.

\bibitem{roberts2017}
D.~R. Roberts, \emph{et~al.}, {Cross-validation strategies for data with
  temporal, spatial, hierarchical, or phylogenetic structure}. \emph{Ecography}
  \textbf{40}~(8), 913--929 (2017), \doi{10.1111/ecog.02881},
  \url{https://doi.org/10.1111/ecog.02881}.

\bibitem{cawley2010}
G.~C. Cawley, N.~L.~C. Talbot, On Over-fitting in Model Selection and
  Subsequent Selection Bias in Performance Evaluation. \emph{Journal of Machine
  Learning Research} \textbf{11}~(70), 2079--2107 (2010),
  \url{https://jmlr.org/papers/v11/cawley10a.html}.

\bibitem{kapoor2023}
S.~Kapoor, A.~Narayanan, {Leakage and the reproducibility crisis in
  machine-learning-based science}. \emph{Patterns} \textbf{4}~(9), 100804
  (2023), \doi{10.1016/j.patter.2023.100804},
  \url{https://doi.org/10.1016/j.patter.2023.100804}.

\bibitem{geurts2006extratrees}
P.~Geurts, D.~Ernst, L.~Wehenkel, {Extremely randomized trees}. \emph{Machine
  Learning} \textbf{63}~(1), 3--42 (2006), \doi{10.1007/s10994-006-6226-1},
  \url{https://doi.org/10.1007/s10994-006-6226-1}.

\bibitem{ke2017lightgbm}
G.~Ke, \emph{et~al.}, {LightGBM: A Highly Efficient Gradient Boosting Decision
  Tree}, in \emph{Advances in Neural Information Processing Systems}, I.~Guyon,
  \emph{et~al.}, Eds. (Curran Associates, Inc.), vol.~30 (2017),
  \url{https://proceedings.neurips.cc/paper_files/paper/2017/file/6449f44a102fde848669bdd9eb6b76fa-Paper.pdf}.

\bibitem{breiman2001randomforests}
L.~Breiman, {Random Forests}. \emph{Machine Learning} \textbf{45}~(1), 5--32
  (2001), \doi{10.1023/A:1010933404324},
  \url{https://doi.org/10.1023/A:1010933404324}.

\bibitem{phipson2010permutation}
B.~Phipson, G.~K. Smyth, {Permutation P-values Should Never Be Zero:
  Calculating Exact P-values When Permutations Are Randomly Drawn}.
  \emph{Statistical Applications in Genetics and Molecular Biology}
  \textbf{9}~(1) (2010), article 39, \doi{10.2202/1544-6115.1585},
  \url{https://doi.org/10.2202/1544-6115.1585}.

\bibitem{winkler2014permutation}
A.~M. Winkler, G.~R. Ridgway, M.~A. Webster, S.~M. Smith, T.~E. Nichols,
  {Permutation inference for the general linear model}. \emph{NeuroImage}
  \textbf{92}, 381--397 (2014), \doi{10.1016/j.neuroimage.2014.01.060},
  \url{https://doi.org/10.1016/j.neuroimage.2014.01.060}.

\bibitem{wu2026salt}
J.~Wu, M.~Wang, L.~Jiang, G.~Zhao, N.~Wang, {Improved interpretable hybrid
  ensemble model for stability prediction of energy storage salt caverns}.
  \emph{Journal of Energy Storage} \textbf{157}, 121756 (2026),
  \doi{10.1016/j.est.2026.121756},
  \url{https://doi.org/10.1016/j.est.2026.121756}.

\bibitem{ijaz2026bedload}
N.~Ijaz, S.~Haider, A.~U. Khan, P.~Mahmood, Z.~Syed, {A multi-model machine
  learning approach for the prediction of the fluvial bed sediment load with
  uncertainty assessment}. \emph{Modeling Earth Systems and Environment}
  \textbf{12}~(5), 229 (2026), \doi{10.1007/s40808-026-02868-8},
  \url{https://doi.org/10.1007/s40808-026-02868-8}.

\bibitem{zhao2025latticeoffsets}
M.~Zhao, J.~Cui, L.~Chen, K.~Jin, Z.~Zeng, {Enhanced mechanical properties and
  energy absorption of lattice metamaterials inspired by crystal
  imperfections}. \emph{Composite Structures} \textbf{356}, 118894 (2025),
  \doi{10.1016/j.compstruct.2025.118894},
  \url{https://doi.org/10.1016/j.compstruct.2025.118894}.

\bibitem{phillpots2026solarhydrogen}
I.~Phillpots, A.~Ghosh, {A critical review on the potential of urban (BIPV) and
  rural (AgriPV) solar hydrogen production}. \emph{Next Sustainability}
  \textbf{7}, 100254 (2026), \doi{10.1016/j.nxsust.2026.100254},
  \url{https://doi.org/10.1016/j.nxsust.2026.100254}.

\bibitem{hussain2025agrivoltaics}
S.~N. Hussain, D.~B. Mangela, A.~Ghosh, {Technical implications of large-scale
  agrivoltaics farms as an autonomous energy source for hydrogen-powered
  electric vehicle charging infrastructure}. \emph{Solar Compass} \textbf{16},
  100145 (2025), \doi{10.1016/j.solcom.2025.100145},
  \url{https://doi.org/10.1016/j.solcom.2025.100145}.

\bibitem{fattoruso2024agrivoltaicland}
G.~Fattoruso, \emph{et~al.}, {A Spatial Multicriteria Analysis for a Regional
  Assessment of Eligible Areas for Sustainable Agrivoltaic Systems in Italy}.
  \emph{Sustainability} \textbf{16}~(2), 911 (2024), \doi{10.3390/su16020911},
  \url{https://doi.org/10.3390/su16020911}.

\bibitem{boniface2020scatteringmatrix}
A.~Boniface, J.~Dong, S.~Gigan, {Non-invasive focusing and imaging in
  scattering media with a fluorescence-based transmission matrix}. \emph{Nature
  Communications} \textbf{11}~(1), 6154 (2020),
  \doi{10.1038/s41467-020-19696-8},
  \url{https://doi.org/10.1038/s41467-020-19696-8}.

\bibitem{hassabis2024nobel}
D.~Hassabis, {Accelerating scientific discovery with AI}, Nobel Lecture in
  Chemistry, 8 December 2024 (2024),
  \url{https://www.nobelprize.org/uploads/2024/12/hassabis-lecture.pdf}.

\bibitem{openai2025codex}
{OpenAI}, {Introducing Codex}, Software release, 16 May 2025 (2025),
  \url{https://openai.com/index/introducing-codex/}.

\bibitem{hosseiny2023bedloaddata}
H.~Hosseiny, C.~C. Masteller, J.~E. Dale, C.~B. Phillips, {Development of a
  machine learning model for river bedload - Data, Model, and Scripts} (2023),
  \doi{10.5281/zenodo.7641313}, \url{https://doi.org/10.5281/zenodo.7641313},
  data, model and scripts, version 1.

\bibitem{openaiapimodels}
{OpenAI}, {All models}, OpenAI API documentation,
  \url{https://developers.openai.com/api/docs/models/all}, accessed 30 November
  2026.

\bibitem{openalexTopics}
{OpenAlex}, {Topics}, OpenAlex Help Center,
  \url{https://help.openalex.org/data/topics/}, accessed 30 November 2026.

\bibitem{glm5team2026}
{GLM-5 Team}, \emph{et~al.}, {GLM-5: from Vibe Coding to Agentic Engineering}
  (2026), \doi{10.48550/arXiv.2602.15763},
  \url{https://arxiv.org/abs/2602.15763}.

\bibitem{zai2026glm52}
{Z.ai}, {GLM-5.2}, Hugging Face model card (2026),
  \url{https://huggingface.co/zai-org/GLM-5.2}, accessed 30 November 2026.

\bibitem{simenas2020transitions}
M.~Simenas, \emph{et~al.}, {Suppression of phase transitions and glass phase
  signatures in mixed cation halide perovskites}. \emph{Nature Communications}
  \textbf{11}~(1), 5103 (2020), \doi{10.1038/s41467-020-18938-z},
  \url{https://doi.org/10.1038/s41467-020-18938-z}.

\bibitem{simenas2021phase}
M.~Šimėnas, \emph{et~al.}, {Phase Diagram and Cation Dynamics of Mixed
  MA$_{1-x}$FA$_{x}$PbBr$_{3}$ Hybrid Perovskites}. \emph{Chemistry of
  Materials} \textbf{33}~(15), 5926--5934 (2021),
  \doi{10.1021/acs.chemmater.1c00885},
  \url{https://doi.org/10.1021/acs.chemmater.1c00885}.

\bibitem{simenas2022mixology}
M.~Šimėnas, \emph{et~al.}, {Mixology of MA$_{1-x}$EA$_{x}$PbI$_{3}$ Hybrid
  Perovskites: Phase Transitions, Cation Dynamics, and Photoluminescence}.
  \emph{Chemistry of Materials} \textbf{34}~(22), 10104--10112 (2022),
  \doi{10.1021/acs.chemmater.2c02807},
  \url{https://doi.org/10.1021/acs.chemmater.2c02807}.

\bibitem{anthropicModelCards}
{Anthropic}, {Model system cards}, Anthropic,
  \url{https://www.anthropic.com/system-cards}, accessed 30 November 2026.

\bibitem{zai2026glm51}
{Z.ai}, {GLM-5.1}, Hugging Face model card (2026),
  \url{https://huggingface.co/zai-org/GLM-5.1}, accessed 30 November 2026.

\bibitem{moonshot2026kimi26}
{Moonshot AI}, {Kimi K2.6}, Hugging Face model card (2026),
  \url{https://huggingface.co/moonshotai/Kimi-K2.6}, accessed 30 November 2026.

\bibitem{qwen2026qwen3627b}
{Qwen Team}, {Qwen3.6-27B}, Hugging Face model card (2026),
  \url{https://huggingface.co/Qwen/Qwen3.6-27B}, accessed 30 November 2026.

\bibitem{pedregosa2011scikit}
F.~Pedregosa, \emph{et~al.}, {Scikit-learn: Machine Learning in Python}.
  \emph{Journal of Machine Learning Research} \textbf{12}~(85), 2825--2830
  (2011), \url{https://www.jmlr.org/papers/v12/pedregosa11a.html}.

\bibitem{openai2026spark}
{OpenAI}, {Introducing GPT-5.3-Codex-Spark}, Model release, 12 February 2026
  (2026), \url{https://openai.com/index/introducing-gpt-5-3-codex-spark/}.

\bibitem{gilman2015sam}
P.~Gilman, \emph{{SAM Photovoltaic Model Technical Reference}}, Tech. Rep.
  NREL/TP-6A20-64102, National Renewable Energy Laboratory (2015),
  \doi{10.2172/1215213}, \url{https://doi.org/10.2172/1215213}.

\bibitem{holmgren2018pvlib}
W.~F. Holmgren, C.~W. Hansen, M.~A. Mikofski, {pvlib python: a python package
  for modeling solar energy systems}. \emph{Journal of Open Source Software}
  \textbf{3}~(29), 884 (2018), \doi{10.21105/joss.00884},
  \url{https://doi.org/10.21105/joss.00884}.

\bibitem{gerchberg1972phase}
R.~W. Gerchberg, W.~O. Saxton, A practical algorithm for the determination of
  phase from image and diffraction plane pictures. \emph{Optik}
  \textbf{35}~(2), 237--246 (1972),
  \url{https://jglobal.jst.go.jp/en/detail?JGLOBAL_ID=201602013592103712}.

\bibitem{song2026pvh2}
J.~Song, \emph{et~al.}, {Integrated photovoltaic-proton exchange membrane water
  electrolyser systems for solar-to-hydrogen production: Machine learning based
  optimisation and regional analysis}. \emph{Carbon Neutral Technologies}
  \textbf{2}, 100033 (2026), \doi{10.1016/j.cnt.2026.100033},
  \url{https://doi.org/10.1016/j.cnt.2026.100033}.

\bibitem{zhang2026buildingskins}
J.~Zhang, R.~Azari, U.~Poerschke, {Solar-Hydrogen Building Skins: Validating
  Simulations through Experimentation}, in \emph{Proceedings of SimBuild 2026},
  vol.~12 (2026), pp. 142--149, \doi{10.26868/30680611.2026.1291},
  \url{https://doi.org/10.26868/30680611.2026.1291}.

\bibitem{chamazkoti2025agrivoltaic}
S.~S. Chamazkoti, A.~Hajinezhad, S.~F. Moosavian, {Techno-economic analysis and
  optimization of agrivoltaic systems for green hydrogen production in diverse
  climates}. \emph{International Journal of Hydrogen Energy} \textbf{123},
  247--264 (2025), \doi{10.1016/j.ijhydene.2025.03.434},
  \url{https://doi.org/10.1016/j.ijhydene.2025.03.434}.

\bibitem{stamenic2012bipv}
L.~Stamenić, M.~Rajković, {Đ}orđe Klisić, {Performance optimization of the
  BIPV powered electrolyser and fuel cells installation}. \emph{Energy and
  Buildings} \textbf{51}, 39--47 (2012), \doi{10.1016/j.enbuild.2012.03.044},
  \url{https://doi.org/10.1016/j.enbuild.2012.03.044}.

\end{thebibliography}
\end{document}